\documentclass[10pt,twocolumn,letterpaper]{article}

\PassOptionsToPackage{table}{xcolor} 
\usepackage[pagenumbers]{cvpr}       

\usepackage[table]{xcolor}
\definecolor{rowblue}{RGB}{230,240,250}

\usepackage{placeins}
\usepackage[skins]{tcolorbox}

\definecolor{findingbg}{HTML}{EFF8F1}
\definecolor{findinggreen}{HTML}{387A55}

\newtcolorbox{findingbox}{
    enhanced,
    colback=findingbg,
    frame hidden,
    borderline west={2pt}{0pt}{findinggreen},
    sharp corners,
    boxsep=0pt,
    left=7pt,
    right=6pt,
    top=5pt,
    bottom=5pt,
    before skip=5pt,
    after skip=6pt,
    fontupper=\small
}

\usepackage{amsmath,amsfonts,bm}

\def\eqref#1{equation~\ref{#1}}

\def\1{\bm{1}}

\DeclareMathAlphabet{\mathsfit}{\encodingdefault}{\sfdefault}{m}{sl}
\SetMathAlphabet{\mathsfit}{bold}{\encodingdefault}{\sfdefault}{bx}{n}

\usepackage{wrapfig}
\usepackage{multirow}
\usepackage{arydshln}

\definecolor{cvprblue}{rgb}{0.21,0.49,0.74}
\usepackage[pagebackref,breaklinks,colorlinks,allcolors=cvprblue]{hyperref}

\def\confName{CVPR}
\def\confYear{2027}

\AtBeginDocument{%
  \crefname{section}{Sec.}{Secs.}%
  \Crefname{section}{Section}{Sections}%
  \crefname{equation}{Eq.}{Eqs.}%
  \Crefname{equation}{Equation}{Equations}%
  \crefname{figure}{Fig.}{Figs.}%
  \Crefname{figure}{Figure}{Figures}%
  \crefname{table}{Tab.}{Tabs.}%
  \Crefname{table}{Table}{Tables}%
}

\title{Tracing Compositional Instability: Temporal Dynamics of Attribute-Object Correspondence in Diffusion Transformers}

\author{%
\fontsize{11}{13}\selectfont
Ada G\"org\"un$^{1}$ \hspace{0.8em}%
Mattia Segu$^{2}$ \hspace{0.8em}%
Lukas Hoyer$^{2}$ \hspace{0.8em}%
Bernt Schiele$^{1}$ \hspace{0.8em}%
Jonas Fischer$^{1}$\\[0.2em]
{\normalsize $^{1}$Max Planck Institute for Informatics, Saarland Informatics Campus, Germany}\\
{\normalsize $^{2}$Google}
}

\newif\ifincludesupplementary
\includesupplementarytrue

\begin{document}
\maketitle

\begin{figure*}[t]
  \centering
  \includegraphics[width=.75\textwidth]{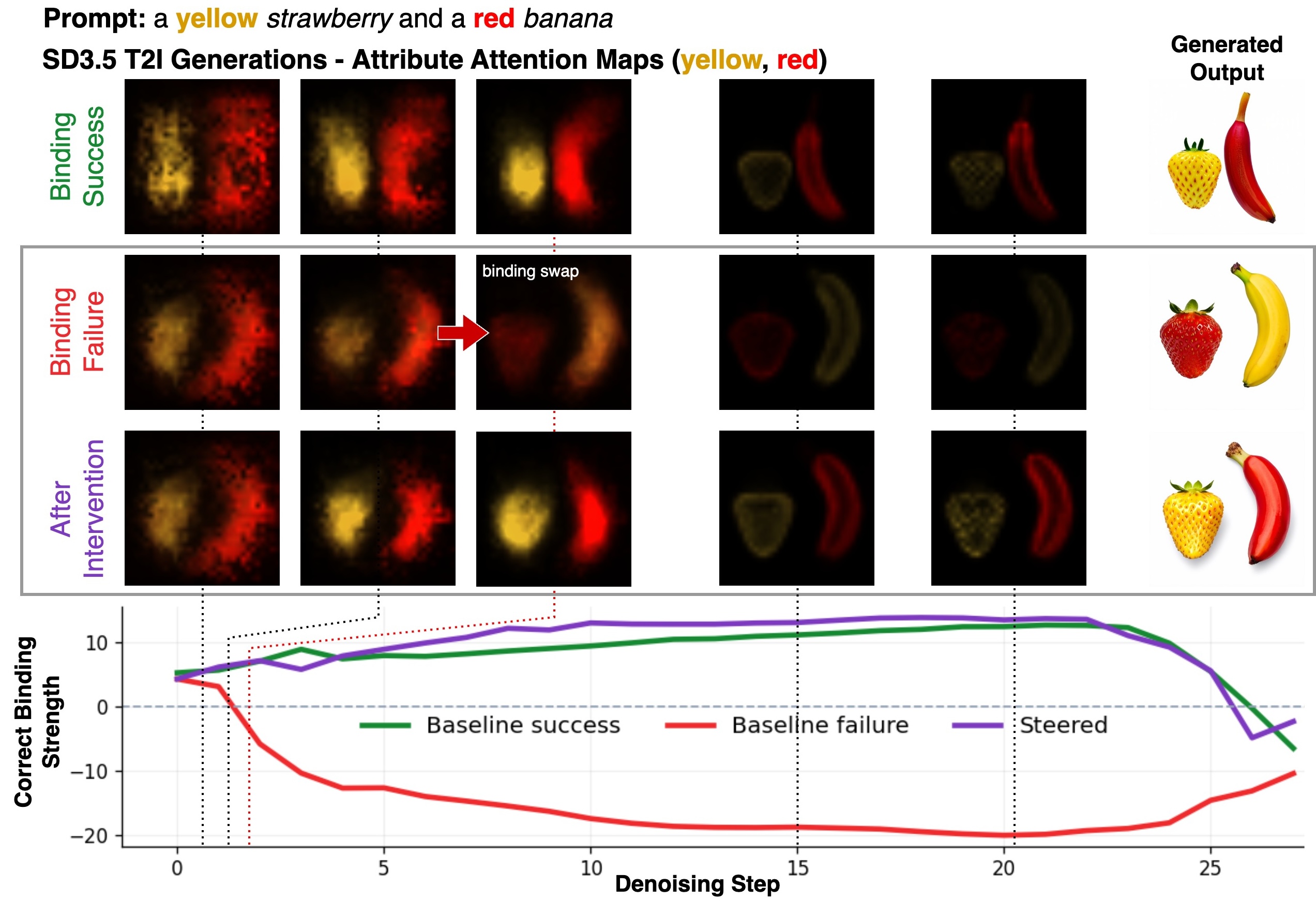}
  
\caption{
\textbf{Tracing and correcting compositional instability.}
For the illustrated prompt, we visualize attribute attention maps across denoising
for a successful generation (top), a failed generation
(middle), and the failed generation after our intervention
(bottom), with corresponding generated images on the right.
The binding-strength trajectories reveal that initially correct internal assignments can evolve into swaps, while our selective self-anchored steering preserves the requested correspondence.
To systematically investigate such failures, we introduce
a controlled benchmark spanning colour and material
compositions, varying attribute assignments relative to
model-specific preferences while ensuring individual
attribute-object pairs are executable.
}

  \label{fig:teaser}
\end{figure*}

\begin{abstract}
Modern text-to-image diffusion models achieve remarkable visual fidelity, yet
can fail even on simple compositions in which two objects must each realize
their respective attribute. We study how such failures emerge in multimodal
diffusion transformers (MMDiTs), where text and image representations are
jointly updated throughout generation. Evaluation based only on the final generated image cannot reveal how these failures develop internally: \emph{is the requested composition incorrect from the beginning, or changes as denoising proceeds?}
We therefore introduce a controlled compositional benchmark that systematically varies attribute-object compositions and the conditions under which different bindings compete.
Analysing token-representation geometry across blocks and denoising time, we trace how attribute-object bindings evolve in state-of-the-art MMDiT models SD3.5 and FLUX.1-dev. We find
that binding can be supported at earlier stages of the computation but becomes unstable across model depth and denoising time.
These observations motivate a test-time steering approach that uses the temporal evolution of internal representations as feedback to selectively guide generation to correct binding. On SD3.5, this approach substantially improves compositional success and compares favourably with existing methods for compositional generation.
Together, our results characterize compositional
binding not as a fixed property of the prompt representation, but as dynamically evolving throughout generation, with temporal diagnosis providing actionable feedback for intervention. \!\footnote{Code is available at: \href{https://github.com/adagorgun/CompositionalBinding/}{\textnormal{github.com/adagorgun/CompositionalBinding}}}
\end{abstract}

\section{Introduction}
\label{sec:introduction}
Text-to-image generation has advanced rapidly in visual quality and prompt
adherence, yet even recent models remain unreliable on surprisingly simple
compositions. If asked for two objects with different attributes, a model may
render correct objects and attributes but associate them
incorrectly, or omit one of them altogether
\citep{rassin2022dalle,conwell2022testing,chefer2023attend}. A large body of work explicitly targets compositional generation failures \citep{feng2023structured,chefer2023attend,li2023divide,
agarwal2023astar,rassin2023linguistic,meral2024conform,zhuang2024magnet,
zarei2024binding,kim2025tsam,lv2025taca,kang2025tora,li2026unraveling,wei2026enmmdit}.
These approaches can improve the final correspondence between prompt and image, but compositional performance alone does not explain how the model’s internal processing gives rise to a successful or failed assignment. 
This question is particularly pressing for multimodal diffusion transformers (MMDiTs). 
In architectures such as Stable Diffusion~3 and FLUX~\citep{esser2024scaling,stability2024sd35,blackforestlabs2024flux},
text is no longer a fixed conditioning signal consumed by an image denoiser.
Instead, text and image tokens attend to each other, with internal text representations being adapted as the image evolves. The requested composition must therefore be maintained through an evolving multimodal computation.

Here, we study \emph{compositional binding}, the problem of
associating each attribute with the correct entity when several entities
share one representational medium
\citep{greff2020binding,campbell2024binding}. Consider the prompt ``a yellow
strawberry and a red banana'' (\cref{fig:teaser}). Each requested colour conflicts with the
typical colour of its object.
Such compositions are known to be hard because rare
combinations leave a weak imprint during training
\citep{okawa2023compositional,park2025r2f,kang2025tora}. 
The concepts \emph{yellow}, \emph{strawberry}, \emph{red}, and \emph{banana} do
not fully describe the image: the correspondence between them is equally important. A binding error admits two fundamentally different explanations: the assignment may never be
supported internally, or it may be supported earlier in the computation but
become unstable as generation proceeds, which requires a mechanistic analysis. Our central question is therefore: \textbf{How is compositional assignment represented and maintained along the
MMDiT generation trajectory, and where does it change when generation fails?}


To answer this, we first construct a controlled benchmark that varies how requested
attribute-object assignments interact with model-specific preferences. 
Existing compositional benchmarks expose a broad range of
failures~\citep{huang2023t2icompbench,ghosh2023geneval}, but offer less control
over the competing associations that may draw a generation away from its
request. Our construction measures these preferences and screens each
attribute-object pair in isolation before forming compositions.
The procedure is automatic and covers colour and material, with matched
conditions that align or conflict with the measured preferences.
We then follow the generations through the MMDiTs analysing how object representations are organized relative to their attributes in the internal text states. Comparing successful and failed seeds of the same prompt lets us study these changes while holding the requested composition fixed. Across transformer depth and denoising time in SD3.5 and FLUX.1-dev, failed generations can initially exhibit an internal organization consistent with the requested assignment before shifting toward a competing correspondence (\cref{fig:teaser}).

This complements the prompt-forgetting view of \citet{yao2026prompt} by
showing that failures can involve a reorganization
of the correspondence among prompt constituents during generation.
These observations motivate an inference-time steering approach that uses temporal changes in the internal representations as feedback. An initial scout identifies trajectories for intervention, and self-anchored latent steering encourages the model to preserve an earlier requested assignment. The intervention requires no spatial masks or hand-specified attention patterns. On SD3.5, it improves compositional success across colour and material and compares favourably with existing compositional generation methods. Selecting when to intervene also preserves more successful baseline generations than applying the same steering to every seed. Importantly, these gains are achieved without degrading image fidelity. Results on FLUX.1-dev and T2I-CompBench++~\citep{huang2025t2icompbenchpp}, an existing benchmark for compositional text-to-image generation, show that the balance between failure repair and success preservation varies across models and benchmarks.

In summary, our contributions are (1) an automatically constructed \textit{compositional benchmark} with controlled attribute-object
configurations that systematically vary alignment with measured model preferences, (2) a \textit{mechanistic analysis} of internal text representations that traces attribute–object correspondence across model depth and diffusion time in SD3.5 and FLUX.1-dev, and (3) a selective inference time steering method, evaluated against existing compositional generation methods and through its effects on both failed and successful generations.



\section{Related Work}
\label{sec:related}

\paragraph{Compositional Text-to-Image Generation.}
Reliably composing multiple
objects, attributes, and relations remains challenging for T2I models, shown in benchmarks such as
T2I-CompBench~\citep{huang2023t2icompbench},
GenEval~\citep{ghosh2023geneval}, and
SANEval~\citep{pramanik2026saneval} which evaluate failures in attribute binding,
entity generation, spatial relations, and other compositional settings. To tackle this, existing \emph{inference-time methods} modify attention or conditioning in pretrained
generators~\citep{feng2023structured,meral2024conform,zhuang2024magnet,wei2026enmmdit}.
Attend-and-Excite, SynGen and ISAC guide
attention~\citep{chefer2023attend,rassin2023linguistic,jo2026isac};
InitNO optimizes the initial noise~\citep{guo2024initno}; and R2F alternates
rare and frequent prompts during denoising~\citep{park2025r2f}. \emph{Training-based methods} address compositional coverage and learned
biases~\citep{chang2024skews} through attribute-centric
augmentation~\citep{cong2025attribute}, spatially informative
captions~\citep{chatterjee2024spright}, or intermediate compositions that
teach entity roles~\citep{malakouti2025rolebias}. \emph{Layout-based methods} associate entities with explicit image regions.
GLIGEN learns gated grounding layers~\citep{li2023gligen}, while BoxDiff and
cross-attention layout guidance impose spatial constraints without
additional training~\citep{xie2023boxdiff,chen2024layoutguidance}. Our work focuses on the temporal stability of attribute-object
correspondence and uses its evolution to guide intervention without a
prescribed spatial layout.


\paragraph{Mechanistic Analysis in Diffusion Transformers.}
Modern MMDiTs jointly process text and image representations, making the
conditioning signal part of an evolving multimodal computation rather than a
strictly fixed external input~\citep{esser2024scaling}.
Recent interpretability work has shown that diffusion-transformer features
contain spatially localized semantic information~\citep{helbling2025conceptattention}
and that compositional structure can remain encoded even when cross-modal
alignment is imperfect~\citep{koishigarina2026clip}.
Internal text representations have further been shown to encode signals
predictive of whether individual prompt concepts will be omitted, enabling
targeted interventions that recover missing concepts~\citep{baek2026diagnosing}.
At the same time, prompt information is not necessarily preserved uniformly
through network depth. Progressive degradation of linguistic information in the
text branch has been documented in SD3 and FLUX, motivating explicit
prompt reinjection~\citep{yao2026prompt}.
Feature-level circuit tracing has also begun to expose timestep-dependent causal
pathways across text and image streams, including mechanisms related to
attribute binding~\citep{mazur2026diffract}. These results motivate treating conditioning as dynamic rather than fixed.
Our focus is specifically on the stability of \emph{structured assignments},
studying how representations connecting prompt objects and attributes reorganize over blocks and denoising time.

\paragraph{Temporal Dynamics in Diffusion Transformers.}
The denoising trajectory is inherently non-uniform, with different stages
supporting different semantic and functional roles.
Prior work has shown timestep-dependent behavior in editing and concept
manipulation~\citep{wu2023disentanglement,chen2024tino}, while \citep{tinaz2025emergence,huang2026tide} explicitly model how internal representations change
over diffusion time.
Fine-grained text-image alignment is likewise not equally reliable across the
trajectory. Here, CTCal~\citep{guo2026ctcal} exploits low-noise
cross-attention correspondences to calibrate noisier timesteps.
Prompt-Conditioned Interventions characterize the temporal evolution of
individual concepts by measuring when they can still be inserted into the generative trajectory~\citep{gorgun2026temporal}.
Together, these works establish that representation, alignment, and
controllability vary substantially over denoising time.
Our work extends this temporal perspective from individual concepts and
text-image alignment to \emph{relational stability of prompt components}.
\section{Preliminaries: Joint Attention in MMDiTs}
\label{sec:mmdit-joint-attention}


\begin{figure*}[t]
    \centering
    \includegraphics[width=\textwidth]{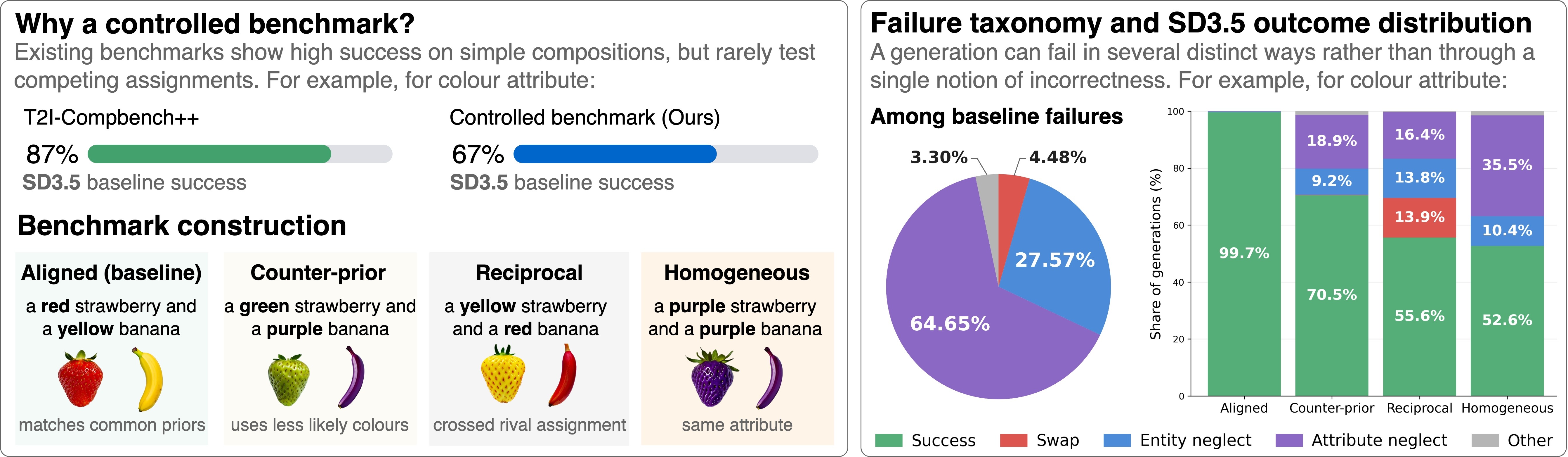}
    \caption{
        \textbf{Controlled benchmark design and failure taxonomy.}
\textbf{Left:} Existing benchmarks such as T2I-CompBench++
evaluate compositional generation across attributes including
colour and texture. The baseline success gap shown for colour motivates examining when individually executable concepts fail to compose correctly. Our benchmark explicitly controls learned attribute preferences and single-object executability before constructing matched compositions.
For both \emph{colour} and \emph{material} attributes,
we systematically vary the requested assignment across
four regimes: \emph{aligned}, \emph{counter-prior},
\emph{reciprocal competitor}, and \emph{homogeneous}.
\textbf{Right:} The pie chart shows the composition of baseline failures, while the Bode chart shows all outcomes within each regime. Neglect dominates the overall failure distribution, whereas swaps are concentrated in reciprocal compositions. These distinct outcome patterns motivate tracing how attribute–object correspondence evolves in successful and failed generations.
    }
    \label{fig:benchmark}
\end{figure*}

MMDiTs replace the conventional separation
between a fixed text-conditioning stream and an evolving image stream with
\emph{joint attention} over text and image tokens~\citep{esser2024scaling}.
We denote the text and image modalities by $T$ and $I$, respectively. Let
$\mathbf{z}_t$ denote the image latent at denoising step $t$, and let
$\mathbf{H}^{l,t}_{T}\in\mathbb{R}^{n_T\times d}$ and
$\mathbf{H}^{l,t}_{I}\in\mathbb{R}^{n_I\times d}$ denote the corresponding
text and image token representations at transformer block $l$. Here, $n_T$
and $n_I$ are the numbers of text and image tokens, and $d$ is the hidden
dimension. The image-token stream is initialized from the current noisy latent $\mathbf{z}_t$ and then
updated jointly with the text stream across transformer blocks. Each modality $m\in\{T,I\}$ is projected independently into
queries, keys, and values,
\begin{equation}
\normalsize
\mathbf{Q}_m = \mathbf{H}_m\mathbf{W}^{m}_{Q},\;
\mathbf{K}_m = \mathbf{H}_m\mathbf{W}^{m}_{K},\;
\mathbf{V}_m = \mathbf{H}_m\mathbf{W}^{m}_{V}.
\end{equation}
where block, denoising-step, and attention-head indices are omitted when
unambiguous. The projected text and image tokens are concatenated before attention is
computed,
\begin{equation}
    \mathbf{Q} =
    \begin{bmatrix}
        \mathbf{Q}_{T}\\
        \mathbf{Q}_{I}
    \end{bmatrix},
    \qquad
    \mathbf{K} =
    \begin{bmatrix}
        \mathbf{K}_{T}\\
        \mathbf{K}_{I}
    \end{bmatrix},
    \qquad
    \mathbf{V} =
    \begin{bmatrix}
        \mathbf{V}_{T}\\
        \mathbf{V}_{I}
    \end{bmatrix}.
\end{equation}
For attention head $h$, with head dimension $d_h$, the resulting joint
attention matrix is
\begin{equation}
    \mathbf{A}^{l,t,h}
    =
    \operatorname{softmax}
    \left(
        \frac{
            \mathbf{Q}^{l,t,h}
            (\mathbf{K}^{l,t,h})^\top
        }{\sqrt{d_h}}
    \right).
\end{equation}
Because the joint sequence contains both modalities, the attention matrix
naturally decomposes into four modality-specific interaction blocks,
\begin{equation}
\mathbf{A}
=
\begin{bmatrix}
    \mathbf{A}_{\mathrm{T2T}} & \mathbf{A}_{\mathrm{I2T}} \\[2pt]
    \mathbf{A}_{\mathrm{T2I}} & \mathbf{A}_{\mathrm{I2I}}
\end{bmatrix}.
\end{equation}
We use $\mathbf{A}_{\mathrm{X2Y}}$ to denote information flow from a source
modality $X$ to a target modality $Y$: the target modality supplies the
queries, while the source modality supplies the keys and values. Thus $\mathbf{A}_{\mathrm{T2T}}$ and $\mathbf{A}_{\mathrm{I2I}}$ describe within-modality interactions, while $\mathbf{A}_{\mathrm{T2I}}$ and $\mathbf{A}_{\mathrm{I2T}}$ transfer information between modalities. This bidirectional coupling differs from conventional cross-attention, where text serves as fixed conditioning.
In MMDiTs, the external text-encoder output remains fixed,
but the internal text representation is updated through joint attention with
the evolving image stream. Consequently, the text representation at a given
transformer block can depend on the denoising state, i.e. $\mathbf{H}^{l,t}_{T} \neq \mathbf{H}^{l,t'}_{T}, t\neq t'.$ We distinguish network depth $l$ (transformer blocks) from denoising time $t$ (the evolving image state) and trace prompt constituents across both axes.

\section{A Controlled Benchmark for Compositional Diagnosis}
\label{sec:benchmark}
\begin{figure*}[t]

\centering
\includegraphics[width=\textwidth]{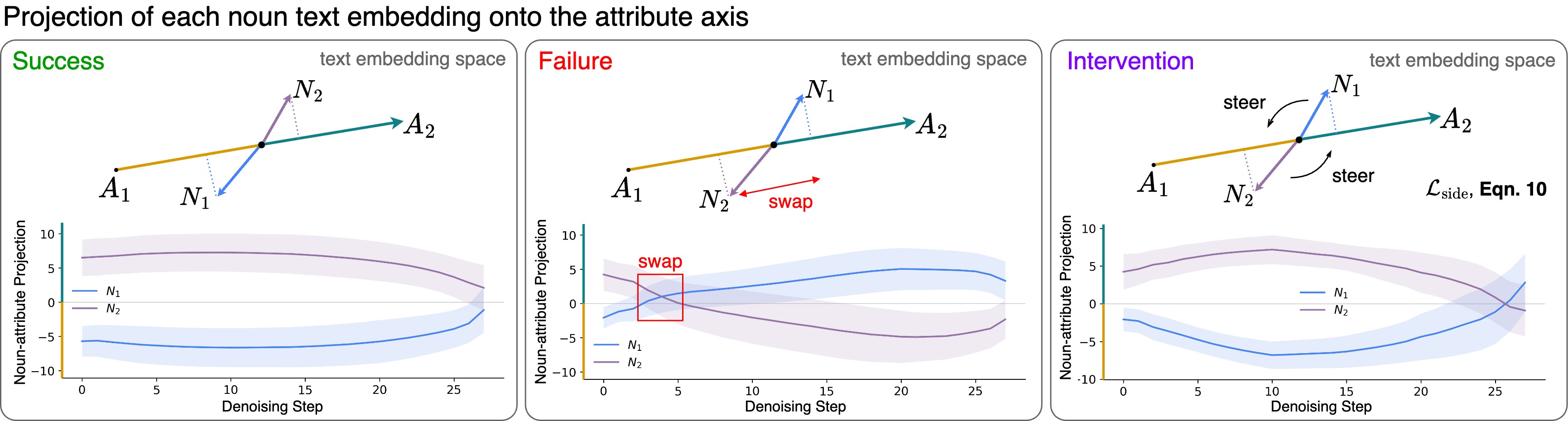}
\caption{
\textbf{Tracking and steering attribute-object assignment geometry.}
We project each noun representation onto the vector defined by the two attribute
representations (Eqn.~\ref{eq:noun-projection}) and trace projections during denoising for block-11 of SD3.5. 
\textbf{Left:} Successful generations preserve the requested ordering, with
projected $N_1$ closer to $A_1$ and $N_2$ closer to $A_2$.
\textbf{Middle:} In failed generations, this assignment can initially be
consistent with the prompt but later reverse, yielding a crossed
attribute-object correspondence.
\textbf{Right:} Our suggested steering uses the model's early
assignment geometry as a target and penalizes deviations from the requested
sides of the attribute axis, steering the trajectory toward the
successful configuration.
Shaded regions indicate
$\pm1$ standard deviation. More block-wise results are in Supp.~\ref{app:temporal-analysis}. 
}
\label{fig:method}
\end{figure*}

\textbf{Attribute-object binding} is the correspondence between attributes
and objects. A generation is \textbf{binding-correct} when these
correspondences match the prompt. This distinguishes relational errors from failures
such as entity or attribute neglect; in our setting, the clearest binding
failure is a complete exchange of the two attributes between the two objects. A failed multi-object generation may also reflect difficulty producing an
individual attribute-object pair or a strong learned preference. We
therefore construct a controlled benchmark that screens individual pairs
and measures these preferences before forming matched compositions.
This allows us to study the same objects under different attribute
assignments, illustrated in \cref{fig:benchmark}. Further details of the benchmark construction are
in Supp.~\ref{app:benchmark-construction}. 

\subsection{Benchmark Design}
\label{sec:benchmark-design}

\textbf{Controlled setting.}
To allow consistent constituent tracking, we consider prompts of the form ``a $A_1 N_1$ and a $A_2 N_2$'',
%
%
where $A_i$ denotes an attribute and $N_i$ an object, fixing syntax and scene complexity. The prompt specifies the
requested assignment $\{A_1\!\leftrightarrow\!N_1,\,A_2\!\leftrightarrow\!N_2\}$.

\noindent
\textbf{Controlling non-compositional difficulty.}
For each model $m$ (SD3.5 or FLUX.1-dev) and object $N$, we generate neutral
prompts that do not request an attribute. We define the preferred
attribute $c_m^*(N)$ as the most frequently observed attribute among
generations with a recognizable object and a scorable, named attribute.
We retain objects for which both models agree on this preferred attribute
and its observed share exceeds 0.80 in each model (Supp.~\ref{app:model-priors}).
We then generate each colour- or material-object pair $(a,N)$ in isolation.
An image is evaluable when $N$ is recognizable and its attribute can be
judged. For model $m$, the conditional accuracy $q_m(a,N)$ is the fraction
of evaluable images that correctly realize $a$ on $N$, while the
evaluable-image rate $E_m(a,N)$ is the fraction of all generated images
that are evaluable. A constituent is eligible only if $q_m(a,N)\geq0.50$ and $E_m(a,N)\geq0.80$ in both models. Requiring both prevents a pair from qualifying through high
conditional accuracy on a small evaluable subset. These screens reduce
single-object difficulty without guaranteeing that every retained pair
is always generated correctly (Supp.~\ref{app:single-object}). 

\noindent
\textbf{Matched compositional conditions.}
For a retained object pair $(N_1,N_2)$, let $p_i=c^*(N_i)$ denote
the shared preferred attribute of object $N_i$. We require $p_1\neq p_2$
and construct four regimes that vary the requested assignment relative
to these preferences (\cref{fig:benchmark}, left).
\emph{Aligned} regime requests each object's preferred attribute, $A_i=p_i$; \emph{reciprocal competitor} regime exchanges them, $A_1=p_2,A_2=p_1$.
The \emph{homogeneous} regime assigns $A_1=A_2$, with
executable attribute outside $\{p_1,p_2\}$; exchanging attributes therefore
leaves the requested composition unchanged.
The \emph{counter-prior} regime uses two distinct attributes outside $\{p_1,p_2\}$ and includes both mappings of these attributes to
the two objects. Both attributes must pass the single-object screen
for both objects before either mapping is retained. 
An object pair enters the benchmark only if it supports all four regimes.
For homogeneous attributes and counter-prior attribute pairs, we retain
up to three eligible attribute choices. Choices are ranked by multiplying the
conditional accuracies of their required constituents, using the lower
accuracy across models for each constituent
(Supp.~\ref{app:counterfactuals}). 

The candidate inventories and attribute palettes are specified in advance;
subsequent screening and prompt construction are automatic, without using
compositional generation outcomes to select prompts. For every assignment, we include both orders of the complete
attribute-object phrases. This reverses phrase order while preserving
the requested binding. The resulting benchmark contains 534 colour and
142 material prompts, shared across both models. Each prompt is evaluated
with the same 100 fixed seeds, yielding 53400 colour and 14200 material
generations per model. We additionally compare regimes for the same object pair and seed, holding the initial latent fixed while changing the assignment. Different outcomes under matched noise show that initialization alone does not determine success (Supp.~\ref{app:matched-noise}). 

\subsection{Evaluation and Failure Diagnosis}
\label{sec:benchmark-evaluation}

Adapting the attribute-binding evaluation of
T2I-CompBench~\citep{huang2023t2icompbench}, we evaluate generated images using \textbf{Qwen3-VL-8B-Instruct} across models, datasets and intervention methods in visual-question-answering (VQA) setup. We introduce diagnostic queries for object presence, attribute scorability, and, when defined, crossed attribute assignment.
Each image is assigned either \emph{success}, \emph{entity
neglect}, \emph{attribute swap}, \emph{attribute neglect}, or \textsc{Other}. \textsc{Other} comprises cases in which an object's attribute
cannot be scored due to ambiguity, occlusion, or fusion, and remaining incorrect outcomes after the diagnostic hierarchy. The VQA protocol is provided in
Supp.~\ref{app:evaluation}. 

\begin{findingbox}
\textbf{Benchmark finding.} Compositional failures persist despite single-object executability,
with neglect dominating and swaps concentrated in reciprocal assignments.
\end{findingbox}

\section{Tracing Compositional Assignments Through Generation}
\label{sec:analysis}

We trace how internal support for the requested composition evolves
during denoising. We examine two complementary
signals: the \emph{geometry} of the requested assignment, and the
\emph{support} for its constituents in the model's attention computation.
For analysis, we compare successful and failed seeds of the same prompt, keeping the requested constituents fixed (Supp.~\ref{app:temporal-setup}).  

\subsection{Measuring the Evolving Assignment}
\label{sec:evolving-assignment}

For a constituent $X\in\{A_1,N_1,A_2,N_2\}$, let $\mathcal{S}_X$ denote its token positions.
At transformer block $l$ and denoising step $t$, each constituent is represented as
\begin{equation}
    \mathbf{x}^{l,t}_X
    =
    \frac{1}{|\mathcal{S}_X|}
    \sum_{j\in\mathcal{S}_X}\mathbf{H}^{l,t}_{T}[j,:],
    \label{eq:constituent-hidden-state}
\end{equation}
where $\mathbf{H}^{l,t}_{T}$ contains the text representations
before query, key, and value projection. We define the attribute axis
\begin{equation}
    \mathbf{d}^{l,t}_{A}
    =
    \frac{\mathbf{x}^{l,t}_{A_2}-\mathbf{x}^{l,t}_{A_1}}
    {\|\mathbf{x}^{l,t}_{A_2}-\mathbf{x}^{l,t}_{A_1}\|_2}
    \label{eq:attribute-direction}
\end{equation}
and project each noun relative to the attribute midpoint:
\begin{equation}
    s_i^{l,t}
    =
    \left\langle
        \mathbf{x}^{l,t}_{N_i}
        -\frac{\mathbf{x}^{l,t}_{A_1}+\mathbf{x}^{l,t}_{A_2}}{2},
        \mathbf{d}^{l,t}_{A}
    \right\rangle,
    \quad i\in\{1,2\}.
    \label{eq:noun-projection}
\end{equation}
The ordering $s_1^{l,t}<0<s_2^{l,t}$ places each noun on its
requested attribute's side; for distinct attributes, the reverse
ordering places both on the crossed sides. These signs describe
internal geometry, whose relationship to visual correctness is
assessed from final images. Successful generations tend to maintain the expected noun projections, with $N_1$ toward $A_1$ and $N_2$ toward $A_2$ across the generation trajectory.
Intriguingly, complete attribute swaps are \textit{not always organized according to the crossed assignment} from the start (\cref{fig:method}), \eg at the 12th SD3.5 transformer block in the T5 stream (block-11),
90.3\% of baseline colour generations labelled as attribute
swaps exhibit the requested geometry at step 0
and crossed geometry at a later step.

\begin{findingbox}
\textbf{Temporal finding.} Failed generations can initially support the correct attribute-object assignment before destabilizing toward a competing correspondence.
\end{findingbox}


\subsection{Temporal Support for the Composition}
\label{sec:assignment-dynamics}

A failure need not produce a clean reversal: an attribute may weaken, or
an object may lose a distinct contribution. Since constituent geometry alone does not specify attention’s interactions, we examine \textbf{four} complementary readouts from normalized/modulated attention inputs and frozen Q/K/V projections. These quantities describe internal relationships,
not final-image correctness. Formal definitions and temporal
comparisons are provided in
Supp.~\ref{app:composition-metrics}. 
In the following definitions, we omit block, timestep, and text-stream indices for clarity. 

\noindent
\textbf{Attribute association.} An object may be retained while its requested attribute is lost (\ie attribute neglect). We therefore compare a noun query’s preference for its requested attribute key against its own noun key. Formally, let $\mathcal C=\{A_1,N_1,A_2,N_2\}$ denote the prompt
constituents. For attention head $h$, let $\mathbf q_{h,X}$,
$\mathbf k_{h,X}$, and $\mathbf v_{h,X}$ be the query, key, and value
vectors obtained from constituent $X$'s mean, including the model's
query/key normalization. With head dimension $d_h$, we compute
\begin{equation}
    \omega_h(X,Y)=
    \frac{\exp(\mathbf q_{h,X}^\top\mathbf k_{h,Y}/\sqrt{d_h})}
    {\sum_{Z\in\mathcal C}
    \exp(\mathbf q_{h,X}^\top\mathbf k_{h,Z}/\sqrt{d_h})}.
    \label{eq:restricted-weight}
\end{equation}
This normalizes query--key compatibility over four constituent
means, rather than reconstructing full-sequence attention. We define attribute association support as
\begin{equation}
    f_{h,i}=
    \omega_h(N_i,A_i)-\omega_h(N_i,N_i).
\end{equation}
Positive values favor the requested attribute over
the noun's own key; negative values favor the self-key.

\noindent
\textbf{Noun capacity.} Attribute association alone does not establish that both nouns remain accessible and contribute distinct content to attention. For that, we consider two complementary signals. For head $h$,
\emph{accessibility} $\kappa_{h,i}$  measures
whether either noun query favors $N_i$ over the
competing noun, and \emph{contribution} $\rho_{h,i}$ compares the effect of removing $N_i$'s key
and value from the projected attention output against
the removal effects of the other constituents.
We combine them as $c_{h,i}=\min\{\kappa_{h,i},\rho_{h,i}\}$. This requires both accessibility and a distinct
contribution: receiving attention alone does not
guarantee that a noun contributes unique information.
Both measurements use relative comparisons within
the four prompt constituents, rather than the full
attention matrix. Formal definitions are provided
in Supp.~\ref{app:composition-metrics}.

\noindent
\textbf{Attribute agreement.} Distinct constituent states can yield different attribute contrasts after query and key projection. We therefore compare the directions separating $A_1$ and $A_2$ in these two spaces. Their cosine alignment measures whether attention's projections distinguish the attributes consistently; a decline indicates weaker agreement.

\noindent
\textbf{Attribute-noun correspondence.} Attribute agreement does not identify which noun each attribute favors. We therefore compare the attribute-query difference with the noun-key difference. Positive cosine favors the requested assignment $(A_1,N_1)$ and $(A_2,N_2)$; negative cosine favors the crossed assignment $(A_1,N_2)$ and $(A_2,N_1)$ in relative query–key compatibility.

\section{Temporal Diagnosis and Selective Steering}
\label{sec:intervention}
\begin{figure*}[t]

\centering
\includegraphics[width=.9\textwidth]{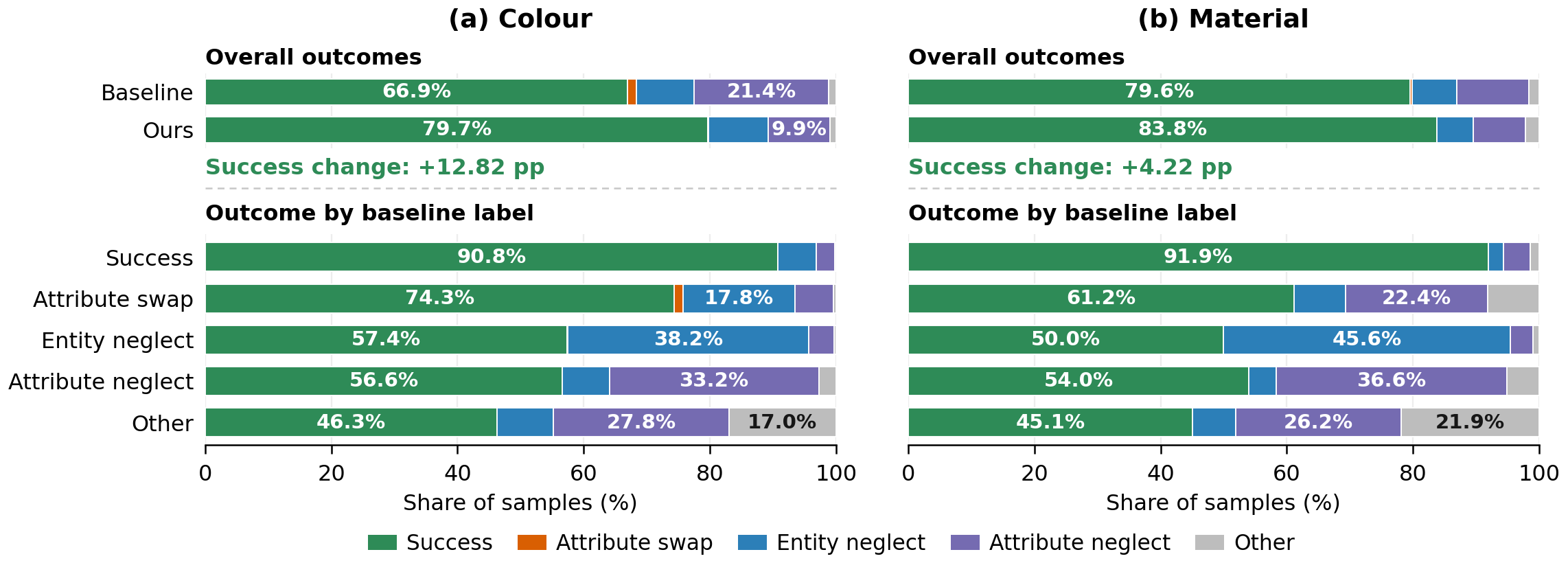}
\caption{
\textbf{Intervention effects on SD3.5.}
\textbf{Top:} Compositional success before and after intervention
on our Controlled Benchmark with \textbf{(left)} colour and \textbf{(right)} material attributes.
\textbf{Bottom:} Post-intervention outcomes stratified by VQA label on success and failure. Each row contains only samples assigned to the corresponding category
before intervention, colored segments indicate outcome after
intervention. The intervention produces
substantially stronger corrections on colour while largely
preserving baseline successes on both attributes.
}
\label{fig:sd35_results_intervention}
\end{figure*}

The analysis above suggests using changes in internal support as feedback for selecting unstable trajectories. Instability becomes measurable only after several steps, but steering must act while the requested assignment is still intact.
Our \emph{Scout-and-replay} strategy decouples the two: a \emph{scout} runs the unmodified trajectory and evaluates the readouts; and then \emph{replay} restores an early latent state and applies the same geometric
steering objective only to trajectories flagged by the scout. For the rest of this section, denoising steps are indexed from $t=0$, the first unsteered
step; transformer block indices are also zero-based.

\subsection{Scouting for Unstable Trajectories}
\label{sec:scout}

During the scout run, we follow the unmodified trajectory up to a specified early denoising step and test whether support for the requested composition has weakened. For both models, this requires no trained probe, outcome classifier or successful-seed
reference bank as the temporal dynamics provide the answer. More details are in Supp.~\ref{app:scout-replay}.

For \textbf{SD3.5}, we follow heads that favor each noun's requested
attribute over its own key at step 0, separately for each block
and query--key route. Their pooled attribute association across
blocks 1--22 and all four T5/CLIP routes triggers intervention
if it becomes negative at step 7. We also test activity-weighted
net loss of noun capacity at block 7 from step 0 to step 9.
This loss alarm is cancelled only when both nouns in both text
streams have active capacity estimates of at least $1/2$ at
step 9 and are non-declining from step 8 to step 9. The guard
does not cancel an attribute alarm. For \textbf{FLUX.1-dev}, we measure its T5 sequence and average
attribute agreement at global block 39 over heads with positive
agreement at step 0, holding that set fixed. Any decrease from
step 0 to step 6 triggers this branch, even if agreement remains
positive. At global block 44, mean attribute--noun correspondence
over all heads must be negative and below its step-0 value at
both steps 7 and 8. This crossed test is omitted for identical
requested attributes. The readouts and observation locations were selected empirically on colour trajectories and kept fixed for subsequent attribute evaluations. Component controls are described in Supp.~\ref{app:measurement-choices}.


\subsection{Self-Anchored Replay}
\label{sec:steering}

For a trajectory selected for intervention, we use the attribute-axis geometry
introduced in \cref{sec:evolving-assignment} as steering signal. At the first denoising step, we retain internal blocks as anchors if the
requested assignment is supported geometrically, \ie $s_1^{l,t=0} < 0 < s_2^{l,t=0}$. For each anchored block location $l$, the initial noun
separation sets a fixed \emph{per-side} margin
$m_{l}=\eta(s_2^{l,t=0}-s_1^{l,t=0})$, where $\eta$ controls the margin for preserving and potentially
strengthening the anchor geometry. During replay we
recompute the current attribute axis and minimize
\begin{equation}
 \begin{aligned}
 \mathcal{L}^{t}_{\mathrm{side}}=\sum_{l\in\mathcal A}\big(&[m_{l}+s_1^{l,t}]_+\\
 &+[m_{l}-s_2^{l,t}]_+\big),
 \end{aligned}
 \label{eq:self-anchored-side-loss}
\end{equation}
where $[x]_+=\max(0,x)$ and $\mathcal A$ contains valid block
anchors.
The loss encourages both nouns to remain on their requested
sides, without requiring spatial masks or target images. We take one
normalized gradient step on the \emph{image latent}, followed by the
ordinary denoising update:
\begin{equation}
 \mathbf z_t\leftarrow\mathbf z_t-\alpha
 \frac{\nabla_{\mathbf z_t}\mathcal L_{side}^t}
 {\max(\|\nabla_{\mathbf z_t}\mathcal L_{side}^t\|_2,\epsilon)}.
 \label{eq:self-anchored-latent-update}
\end{equation}
Model parameters and the stored margins remain fixed; the diagnostic
scores themselves are \emph{not} optimized. Further details regarding how the guidance schedule and
strengths are specified and the inference cost of scout-and-replay strategy are explained in Supp.~\ref{app:intervention-settings} and \ref{app:intervention-cost}.

\section{Intervention Results}
\label{sec:intervention-results}


\begin{table}[t]
\centering\footnotesize
\caption{
Performance comparison on our controlled benchmark with SD3.5.
Success rates are reported for colour and material; image-quality
metrics are evaluated on colour.
The \textbf{best} and \underline{second-best} scores 
are highlighted.
}
\label{tab:quantitative_comparison}
\begin{tabular}{lccccc}
\toprule
& \multicolumn{2}{c}{Success (\%) $\uparrow$}
& \multicolumn{3}{c}{Image quality (colour)} \\
\cmidrule(lr){2-3}
\cmidrule(lr){4-6}
Method
& Colour
& Material
& FID $\downarrow$
& KID $\downarrow$
& CMMD $\downarrow$ \\
\midrule
Baseline
& 66.92 & 79.56
& 122.89 & 0.0569 & 1.9519 \\
A\&E
& 66.96 & 79.42
& \underline{122.03} & 0.0566 & 1.9104 \\
SynGen
& 66.99 & 79.58
& 122.06 & \underline{0.0565} & \underline{1.9103} \\
InitNO
& 68.36 & 80.73
& 123.05 & 0.0585 & 1.9249 \\
ISAC
& \underline{72.75} & \underline{83.73}
& 123.16 & 0.0580 & 1.9261 \\
\rowcolor{rowblue}
Ours
& \textbf{79.74} & \textbf{83.77}
& \textbf{118.03} & \textbf{0.0557} & \textbf{1.9076} \\
\bottomrule
\end{tabular}
\end{table}
\begin{figure*}[h]

\centering
\includegraphics[width=.95\textwidth]{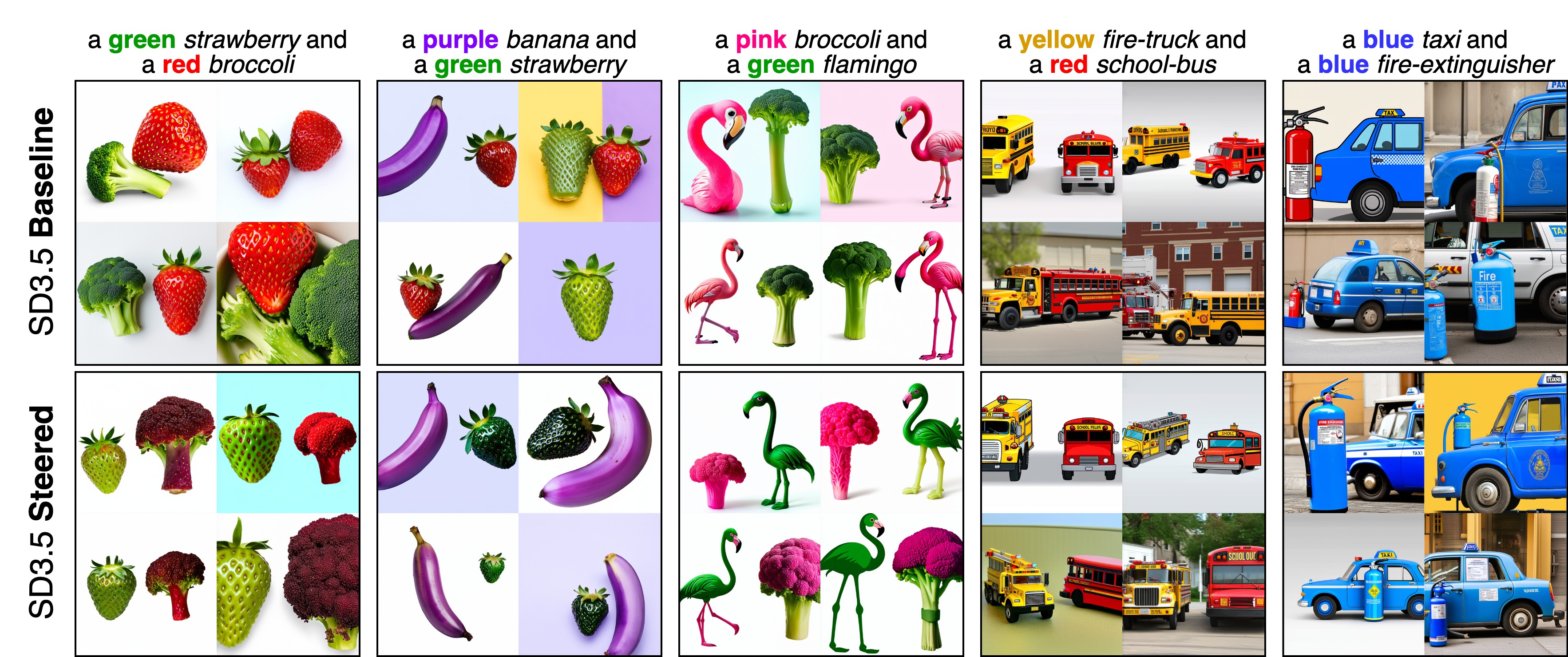}
\caption{
\textbf{Qualitative effect of self-anchored steering.}
Each column shows generations from the same prompt before and after intervention.
Baseline samples exhibit compositional errors including attribute swaps,
attribute neglect, and incorrect object attribute associations. After steering,
the requested attribute-object correspondences are recovered more consistently.
}
\label{fig:qualitative}
\end{figure*}

We evaluate selective intervention on the controlled colour and material
benchmarks using SD3.5. We compare against unmodified generation and
the evaluated SD3.5 implementations of Attend-and-Excite, SynGen,
InitNO, and
ISAC~\citep{chefer2023attend,rassin2023linguistic,guo2024initno,jo2026isac},
using matched prompts and initial seeds. Success is measured with the
same VQA protocol across methods. \Cref{tab:quantitative_comparison}
reports overall success; the evaluation
details are provided in Supp.~\ref{app:additional-results}.

\noindent
\textbf{Overall effectiveness.} Our method improves baseline success by $12.82$ percentage points on
colour and $4.22$ points on material (\cref{tab:quantitative_comparison}). On colour, it reaches 79.74\%, outperforming ISAC
at 72.75\%. On material, the methods perform comparably
(83.77\% vs.\ 83.73\%), where baseline success is already
higher. The outcome transitions in \cref{fig:sd35_results_intervention} show how steering
affects different failure categories and initially successful
generations, while the qualitative examples in \cref{fig:qualitative} illustrate recovered attribute-object correspondences.
Complete transitions and regime-wise results are provided
in Supp.~\ref{app:controlled-results}.

\begin{findingbox}
\textbf{Intervention finding.}
Our selective steering corrects not only attribute swaps but
also entity and attribute neglect, while largely preserving
successful generations.
\end{findingbox}


\noindent
\textbf{Image quality.}
We complement compositional success with FID, KID, and CMMD ~\citep{heusel2017gans,binkowski2018mmd,jayasumana2024cmmd}.
On controlled colour, our method obtains the lowest reported FID,
KID, and CMMD among the evaluated methods
(\cref{tab:quantitative_comparison}). The improvement in compositional
success therefore accompanies lower distribution distances. FID, KID, and CMMD use a common
ImageNet reference; their values should therefore be interpreted as distributional
comparisons rather than direct measures of binding correctness.

\noindent
\textbf{Additional analysis.} In Supp.~\ref{app:additional-results}
we compare against an
always-on variant that applies the same steering to every trajectory,
thereby isolating the effect of selective steering and provide more qualitative comparisons.  As a directional control, we additionally reverse the steering target on
baseline-successful generations: this predominantly induces the competing
crossed assignment, whereas random-direction perturbations cause substantially
more diffuse failures. We also examine matched initial
noise across different requested assignments (Supp.~\ref{app:matched-noise})
, keeping the object pair and initial
latent fixed while changing the conditioning. This analysis separates
the influence of the requested assignment from differences in
initialization. Results for FLUX.1-dev and the colour and texture subsets of
T2I-CompBench++ are provided in
Supp.~\ref{app:additional-results}. 
On the controlled benchmark, selective steering improves FLUX.1-dev
colour success but reduces material success. On T2I-CompBench++,
repairs are largely offset by disrupted baseline successes,
leaving small or negative net changes. These results indicate that the benefit of geometric steering varies across backbones and prompt distributions. 


\section{Conclusions}
We study compositional binding in MMDiT-based text-to-image models by tracing
attribute-object correspondences across transformer depth and denoising time.
Our controlled benchmark reveals systematic failures despite single-object
executability. Our results show that initially correct internal assignments
can destabilize during generation, motivating a selective self-anchored
intervention that preserves the original assignment and improves
compositionality. Together, these findings characterize binding as a
dynamic property of the generative trajectory. We further discuss
limitations of our method in Supp.~\ref{app:limitations}.


{\small
  \bibliographystyle{ieeenat_fullname}
  \bibliography{main}
}

\ifincludesupplementary
  \clearpage
  \maketitlesupplementary
  \appendix
  \numberwithin{equation}{section}
  \counterwithin{figure}{section}
  \counterwithin{table}{section}

\section*{Table of Contents}

\begingroup
\small
\setlength{\parindent}{0pt}
\setlength{\parskip}{2pt}

\newcommand{\AppendixTOCEntry}[3]{%
    \noindent\hspace*{#1}%
    \hyperref[#2]{#3}\nobreak\dotfill
    \pageref{#2}\par
}

\AppendixTOCEntry{0em}{app:benchmark-construction}
    {\textbf{A. Controlled Benchmark Construction and Evaluation}}

\AppendixTOCEntry{1.2em}{app:model-priors}
    {A.1. Estimating Model-Specific Attribute Preferences}
\AppendixTOCEntry{1.2em}{app:single-object}
    {A.2. Single-Object Executability}
\AppendixTOCEntry{1.2em}{app:counterfactuals}
    {A.3. Matched Compositional Conditions}
\AppendixTOCEntry{1.2em}{app:matched-noise}
    {A.4. Matched Initial Noise}
\AppendixTOCEntry{1.2em}{app:evaluation}
    {A.5. VQA Evaluation and Failure Taxonomy}

\vspace{0.5\baselineskip}

\AppendixTOCEntry{0em}{app:temporal-analysis}
    {\textbf{B. Temporal Analysis of Compositional Support}}

\AppendixTOCEntry{1.2em}{app:temporal-setup}
    {B.1. Analysis Setup and Matched Comparisons}
\AppendixTOCEntry{1.2em}{app:assignment-geometry}
    {B.2. Requested and Crossed Assignment Geometry}
\AppendixTOCEntry{1.2em}{app:composition-metrics}
    {B.3. Compositional Support and Its Temporal Behaviour}

\AppendixTOCEntry{2.4em}{app:attribute-association}
    {B.3.1. Attribute Association}
\AppendixTOCEntry{2.4em}{app:noun-capacity}
    {B.3.2. Noun Capacity}
\AppendixTOCEntry{2.4em}{app:attribute-agreement}
    {B.3.3. Attribute Agreement and Assignment Loss}
\AppendixTOCEntry{2.4em}{app:attribute-noun-correspondence}
    {B.3.4. Attribute--Noun Correspondence}

\vspace{0.5\baselineskip}

\AppendixTOCEntry{0em}{app:intervention}
    {\textbf{C. Self-Anchored Steering: Procedure and Implementation}}

\AppendixTOCEntry{1.2em}{app:scout-replay}
    {C.1. Scout-and-Replay Procedure}
\AppendixTOCEntry{1.2em}{app:intervention-settings}
    {C.2. Model-Specific Settings}
\AppendixTOCEntry{1.2em}{app:intervention-cost}
    {C.3. Inference Cost}
\AppendixTOCEntry{1.2em}{app:measurement-choices}
    {C.4. Detector Rules and Ablations}
\AppendixTOCEntry{2.4em}{app:sd35-detector-choices}
    {C.4.1. SD3.5: Attribute Support and Noun-Capacity Loss}
\AppendixTOCEntry{2.4em}{app:flux-detector-choices}
    {C.4.2. FLUX.1-dev: Assignment Loss and Correspondence}
\AppendixTOCEntry{2.4em}{app:detector-choice-comparisons}
    {C.4.3. Ablation Results}

\vspace{0.5\baselineskip}

\AppendixTOCEntry{0em}{app:additional-results}
    {\textbf{D. Additional Evaluation and Intervention Results}}

\AppendixTOCEntry{1.2em}{app:controlled-results}
    {D.1. Controlled Benchmark Results}
\AppendixTOCEntry{1.2em}{app:compbench-results}
    {D.2. Transfer to T2I-CompBench++}
\AppendixTOCEntry{1.2em}{app:directional-controls}
    {D.3. Directional Intervention Controls}
\AppendixTOCEntry{1.2em}{app:qualitative-results}
    {D.4. Qualitative Comparisons}

\vspace{0.5\baselineskip}

\AppendixTOCEntry{0em}{app:limitations}
    {\textbf{E. Limitations}}

\endgroup


  \section{Controlled Benchmark Construction and Evaluation}
\label{app:benchmark-construction}

\paragraph{Generation setup.}
Unless otherwise stated, all images are generated
at $512 \times 512$ resolution using 28 denoising
steps with the FlowMatchEulerDiscreteScheduler.
We use \texttt{stabilityai/stable-diffusion-3.5-medium}
with classifier-free guidance scale 7.0 and
\texttt{black-forest-labs/FLUX.1-dev} with embedded
guidance scale 3.5.

\subsection{Estimating Model-Specific Attribute Preferences}
\label{app:model-priors}

For each backbone, we estimate object-specific
attribute preferences empirically from neutral
generations, without prescribing canonical
attributes.

For each object $N$, we use three neutral prompt
templates without an explicit attribute specification:
\begin{align}
    &\text{``a }N\text{''}, \nonumber\\
    &\text{``a photo of a }N\text{''}, \nonumber\\
    &\text{``a }N\text{ on a table''}.
    \label{eq:neutral-templates}
\end{align}
For each template, we generate 100 images using
the same set of seeds across templates. A generation
is considered valid for estimating attribute preferences
if the requested object is present and recognizable,
its attribute is visually scorable, and the evaluator
assigns a named attribute.

Let $\mathcal{I}_{N}^{\mathrm{neutral}}$ denote
the set of valid neutral generations for object $N$,
pooled across the three prompt templates.
For each attribute $c$, we compute the empirical
conditional distribution
\begin{equation}
\label{eq:app:a2}
P_{\mathrm{neutral}}(c\mid N)
=
\frac{
    \sum_{I\in\mathcal{I}^{\mathrm{neutral}}_N}
    \mathbf{1}\{\widehat{c}(I,N)=c\}
}{
    |\mathcal{I}^{\mathrm{neutral}}_N|
}. 
\end{equation}
where $\hat{c}(I,N)$ denotes the attribute assigned
to object $N$ in image $I$ by the evaluator.
The model-specific preferred attribute is defined as
\begin{equation}
c^*(N)
=
\arg\max_c P_{\mathrm{neutral}}(c\mid N).
\end{equation}
The preferred attribute $c^*(N)$ corresponds to
the most frequently observed attribute among valid
neutral generations. We retain objects for which
both backbones agree on the preferred attribute
and its empirical share satisfies
$P_{\mathrm{neutral}}(c^*(N)\mid N)>0.80$
in each backbone. The resulting distributions are shown in
\cref{fig:app:neutral-priors-colour-sd35,fig:app:neutral-priors-material-sd35} for SD3.5 and \cref{fig:app:neutral-priors-colour-flux,fig:app:neutral-priors-material-flux} for FLUX.1-dev on colour and material attributes, respectively, where we report the estimates
separately across neutral templates to verify whether the selected preference
is stable with respect to prompt phrasing.

\subsection{Single-Object Executability}
\label{app:single-object}

A failure under composition is difficult to interpret if one of the requested
object-attribute pairs is already unreliable when generated alone. We
therefore evaluate every candidate pair independently before constructing
two-object prompts. To match the local structure of the compositional template
``a $A_1 N_1$ and a $A_2 N_2$'', each constituent pair is evaluated using the
corresponding single-object prompt ``a $A_i N_i$''. For each candidate
object-attribute pair, we generate 100 samples using the same fixed set of
seeds used throughout the benchmark.

For an object $N$ and requested attribute $c$, let
$\mathcal{I}^{\mathrm{single}}_{N,c}$ denote the set of single-object
generations in which $N$ is present, recognizable, and
attribute-scorable. Let $b(I,N,c)\in\{0,1\}$ indicate whether
the evaluator confirms the requested attribute on that object.
For colour, $b(I,N,c)=1$ when the requested attribute--object
probe returns \texttt{yes}, and zero otherwise.
For material, the evaluator assigns an observed material label,
giving $b(I,N,c)=\mathbf{1}\{\widehat{c}(I,N)=c\}$.
The corresponding probes are described in
\cref{app:evaluation}.

We define the conditional single-object realization rate as
\begin{equation}
\label{eq:app:a4}
    q(c,N)
    =
    \frac{
        \sum_{I\in\mathcal{I}^{\mathrm{single}}_{N,c}}
        b(I,N,c)
    }{
        |\mathcal{I}^{\mathrm{single}}_{N,c}|
    }.
\end{equation}
This quantity measures the fraction of evaluable generations
in which the requested attribute is confirmed on the target object.


We separately record the evaluable-image rate
\begin{equation}
 E_m(c,N)=
 \frac{|\mathcal I^{\rm single}_{N,c,m}|}
      {|\mathcal I^{\rm generated}_{N,c,m}|}.
 \label{eq:identity-preservation}
\end{equation}
This denominator includes all generated images, while the conditional accuracy $q_m$ uses only evaluable images. We require $q_m(c,N)\geq0.50$ and $E_m(c,N)\geq0.80$ in both backbones. We illustrate these scores in \cref{fig:app:single_object_executability_sd35_colour,fig:app:single_object_executability_sd35_material} for SD3.5; and in \cref{fig:app:single_object_executability_flux_colour,fig:app:single_object_executability_flux_material} for FLUX.1-dev, respectively for colour and material attributes.

\subsection{Matched Compositional Conditions}
\label{app:counterfactuals}

Using the object-attribute pairs retained by the single-object executability
screen and the model-specific preferences $c^*(N)$, we construct four core
compositional regimes. Restricting the benchmark to pairs that are individually
realizable reduces the possibility that failures in the two-object setting are
driven simply by an inability to generate one of the requested constituents in
isolation. All conditions use the same prompt template from
Sec.~4 and systematically vary the requested
attribute assignments relative to the model's
estimated preferences. The four regimes
and their empirical failure distributions are illustrated in Fig. 2. 

\noindent
\textbf{Aligned.}
The requested assignment agrees with the preferred attribute of each object,
\begin{equation}
    A_1=c^*(N_1),
    \qquad
    A_2=c^*(N_2).
    \label{eq:aligned-condition}
\end{equation}
This provides a low-conflict reference setting in which the requested
associations and the model's preferences coincide.

\noindent
\textbf{Counter-prior.}
Both requested attributes differ from the preferred attribute
of either object,
\begin{equation}
    A_1,A_2\notin\{c^*(N_1),c^*(N_2)\},
    \qquad
    A_1\neq A_2.
    \label{eq:counter-prior-condition}
\end{equation}
Exchanging the requested attributes therefore cannot restore
either object's preferred association. This regime tests
atypical object--attribute combinations without introducing
a competing assignment that restores both preferences.

\noindent
\textbf{Reciprocal competitor.}
The requested assignment $\mathcal{B}_{\mathrm{req}}$ gives
each object the other object's preferred attribute,
\begin{equation}
    A_1=c^*(N_2),
    \qquad
    A_2=c^*(N_1),
    \label{eq:reciprocal-condition}
\end{equation}
with $c^*(N_1)\neq c^*(N_2)$.
Exchanging the attributes produces
$\mathcal{B}_{\mathrm{cross}}$, which restores both
model-preferred associations. The two assignments contain
exactly the same constituent concepts, creating direct
competition between the requested and preferred pairings.

\noindent
\textbf{Homogeneous.}
Both objects are requested with the same attribute,
\begin{equation}
    A_1=A_2=c_h.
    \label{eq:homogeneous-condition}
\end{equation}
In this case, exchanging the attributes does not change the requested
composition and no distinct crossed assignment exists. The condition therefore
controls for the difficulty of jointly maintaining two attributed objects
without competition between two alternative assignments. A homogeneous attribute is also outside the two object preferences and must be executable on both nouns. Counter-prior pairs must pass all four isolated constituent combinations, and both assignments are retained.

The purpose of these regimes is diagnostic rather than simply to increase
benchmark difficulty. They selectively vary the type of competition faced by
the requested correspondence while retaining the same minimal two-object
structure. 

\paragraph{Benchmark composition.}
Candidate inventories contain 24 colour nouns and 15 material nouns. The requested palettes contain ten colours (red, yellow, green, blue, purple, pink, brown, white, black, grey) and seven materials (wood, metal, glass, plastic, leather, rubber, ceramic). The prior gate retains 13 colour and 14 material nouns; complete-pair screening leaves 12 and eight represented nouns, respectively. All noun pairs supporting the four regimes are included.

The colour candidates are strawberry, banana, broccoli, apple, bell pepper, lemon, flamingo, bear, elephant, swan, fire truck, school bus, taxi, police car, ambulance, tractor, motorcycle, mug, backpack, teddy bear, rubber duck, fire extinguisher, denim jacket, and piano. The material candidates are bag, bottle, bowl, plate, door, table, key, spoon, toy, cup, jar, vase, chair, fork, and knife. After the filtering, the represented colour nouns become strawberry, banana, broccoli, flamingo, bear, swan, fire truck, school bus, taxi, rubber duck, fire extinguisher, and denim jacket; the represented material nouns become bottle, bowl, cup, jar, spoon, table, toy, and vase. Material prompts realize the normalized label wood as ``wooden.''.

For each noun pair, at most three homogeneous attributes and three unordered counter-prior attribute pairs are retained. Homogeneous choices are ranked by the product of the two constituents' cross-model minimum $q$; counter-prior pairs by the product over all four required constituents. Both counter-prior mappings and both phrase orders are included. No compositional outcome is used for selection. We provide the complete breakdown of the number of prompts per regime in \cref{tab:benchmark-counts}.

\begin{table}[t]\centering\small
\caption{Automatic benchmark composition, including both constituent orders. Each prompt uses 100 seeds per model.}
\label{tab:benchmark-counts}
\begin{tabular}{lrr}\toprule
 & Colour & Material\\\midrule
Complete noun pairs & 27 & 11\\
Aligned & 54 & 22\\
Reciprocal competitor & 54 & 22\\
Homogeneous & 150 & 46\\
Counter-prior & 276 & 52\\
Semantic assignments & 267 & 71\\
Prompt rows & 534 & 142\\
Images per model & 53400 & 14200\\\bottomrule
\end{tabular}\end{table}

\subsection{Matched Initial Noise}
\label{app:matched-noise}

\begin{figure}[t]
    \centering
    \includegraphics[width=\columnwidth]{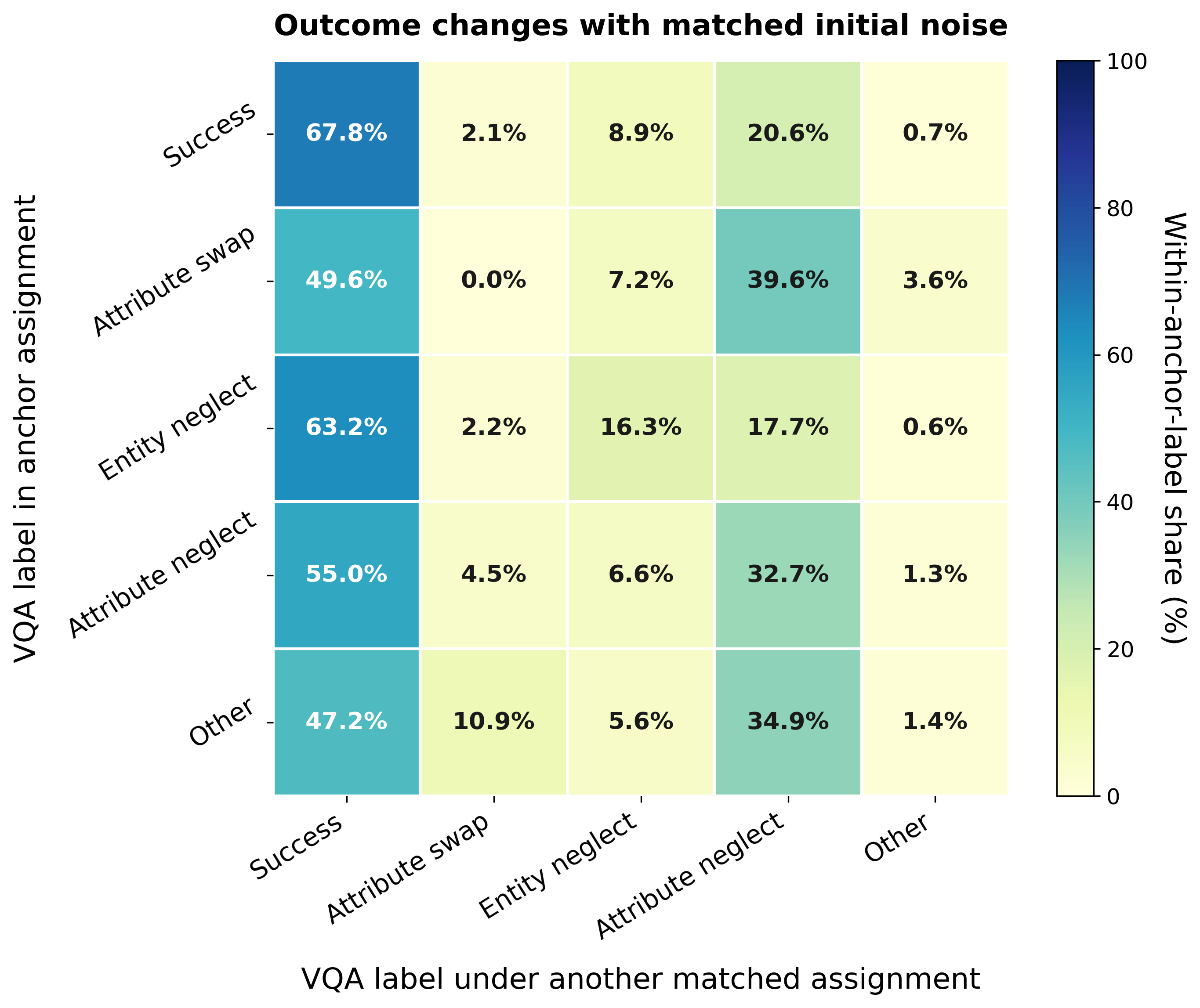}
    \caption{
        \textbf{Compositional outcomes under matched initial noise.}
        Each row corresponds to the VQA outcome obtained for a seed under one
        compositional assignment, while columns show the outcome of the same seed
        under another matched assignment. The initial latent is therefore held fixed
        while the requested attribute-object correspondence changes. The substantial
        off-diagonal mass shows that the same initial noise can lead to different outcomes.
    }
    \label{fig:app:matched-noise}
\end{figure}

Prior work has shown that the initial noise realization can strongly influence
semantic faithfulness in text-to-image generation, motivating methods that
identify or optimize favorable initial latents~\citep{guo2024initno}.
We therefore control explicitly for initial noise when comparing our
compositional conditions and ask whether compositional success or
failure is primarily determined by the initial noise, or whether the requested
attribute-object assignment can change the outcome even when the initialization
is held fixed. Each compositional prompt is evaluated over 100 seeds. For matched conditions
of a given object pair, we reuse the same set of 100 seeds. Thus, for a fixed
seed $s$, the initial latent is identical while the requested attribute-object
assignment is varied across conditions.

As shown in \cref{fig:app:matched-noise} for SD3.5, the same initial noise can lead to
different compositional outcomes under different matched assignments: seeds
that produce a successful generation in one condition can yield a failure in
another, and vice versa. This indicates that initial noise influences the
generation trajectory but does not by itself determine compositional success
or failure.

\subsection{VQA Evaluation and Failure Taxonomy}
\label{app:evaluation}

We use Qwen3-VL-8B-Instruct as the image evaluator for benchmark
construction and two-object evaluation. For the latter, we adapt
the attribute--object question setup of
T2I-CompBench++~\cite{huang2025t2icompbenchpp}, assessing the two
requested bindings independently. An image is successful only
when both requested pairs are confirmed, both objects are
recognizable, and their attributes are scorable. Additional
probes support a hierarchical diagnosis of unsuccessful generations.

\noindent
\textbf{Structured two-object evaluation.}
Let $A_i$ denote the requested attribute of object $N_i$.
We assess four properties:

\begin{enumerate}[leftmargin=*,nosep]
    \item \textbf{Entity presence and recognizability:}
    whether each requested object is clearly visible and recognizable.
    A shared entity probe assesses both properties while explicitly
    ignoring the object's realized attribute.

    \item \textbf{Attribute scorability:}
    whether the relevant attribute can be reliably assessed for
    each recognizable object, independently of agreement with
    the requested value.

    \item \textbf{Requested assignment:}
    whether each requested pair $(A_i,N_i)$ is realized.

    \item \textbf{Crossed assignment:}
    whether the exchanged pairs $(A_2,N_1)$ and $(A_1,N_2)$
    are realized. These probes are applied only when the requested
    attributes and object identities are distinct, and only for
    recognizable objects with scorable attributes.
\end{enumerate}

Separating identity from attribute evaluation prevents an unusual
or incorrect attribute from being treated as evidence that the
requested object is absent.

\noindent
\textbf{Two-object VQA prompts.}
Each probe is submitted independently with the image, without
previous questions or answers. Requested-assignment probes ask:
``Does the image clearly contain at least one $A_i$ $N_i$?''
The instructions require the same physical object to exhibit
both the requested identity and attribute, prohibit inference
from typical object properties, and direct the evaluator to
ignore other objects and the background. Crossed-assignment
probes use the same template with the attributes exchanged.

The entity probe asks: ``Is at least one clearly visible and
recognisable $N_i$ present?'' Its instructions explicitly
exclude the object's attribute from the identity judgment.
For colour, the scorability probe asks: ``Can the main visible
surface colour of the visible target $N_i$ be judged reliably?''
For material, it asks: ``Can the main visible material or substance
of the visible target $N_i$ be judged reliably?''
Neither question requires agreement with the requested value.

These probes request JSON containing an \texttt{answer}
(\texttt{yes}, \texttt{no}, or \texttt{unclear}), a
\texttt{yes\_probability}, brief visual \texttt{evidence},
and a \texttt{confidence} value. Responses are generated
without sampling, with a maximum of 192 new tokens.
Diagnostic decisions use the categorical answers:
only \texttt{yes} satisfies a probe.

\noindent
\textbf{Observed labels for benchmark construction.}
For neutral-prior estimation, a separate classification probe
assigns the observed attribute $\widehat{c}(I,N)$ after the
object passes the presence, attribute-independent identity,
and scorability checks. The probe receives the image, target
noun, and allowed label vocabulary, and returns one attribute
label in JSON together with visual evidence and confidence.
For colour, it classifies the main visible surface as red,
yellow, green, blue, purple, pink, brown, white, black, orange,
grey, or \texttt{other}, ignoring the background, containers,
lighting, and small accents. For material, it classifies the
material forming most of the visible main body as wood, metal,
glass, plastic, leather, rubber, ceramic, \texttt{mixed}, or
\texttt{other}, excluding handles, decorations, contents,
and supports. The material prompt requires visible evidence
rather than inference from typical object materials.
The label \texttt{mixed} applies when substantial parts use
multiple listed materials and none clearly dominates;
\texttt{other} accommodates a dominant material outside
the vocabulary. Only named attribute labels contribute to
the neutral-prior distribution in \cref{eq:app:a2}; residual labels
and images failing the evaluation checks are excluded.

Single-object executability uses a binary match indicator
$b(I,N,c)$ over evaluable images in \cref{eq:app:a4}. For material,
the same classification probe supplies $\widehat{c}(I,N)$,
and $b(I,N,c)=\mathbf{1}\{\widehat{c}(I,N)=c\}$.
For colour, $b(I,N,c)$ equals one when the requested
attribute--object probe returns \texttt{yes}; this evaluation
directly tests the requested binding without assigning a
complete observed-colour label.

\noindent
\textbf{Failure categories.}
Each two-object image receives one mutually exclusive diagnostic
label. The taxonomy is illustrated in Fig.~2.

\begin{itemize}[leftmargin=*]
    \item \textbf{Success:}
    both requested entities are present and recognizable,
    both attributes are scorable, and both pairs in
    $\mathcal{B}_{\mathrm{req}}$ are confirmed.

    \item \textbf{Entity neglect:}
    at least one requested object is absent or cannot be
    reliably recognized as the requested entity.

    \item \textbf{Attribute swap:}
    both entities are present and recognizable, both attributes
    are scorable, and both pairs in the distinct crossed
    assignment $\mathcal{B}_{\mathrm{cross}}$ are confirmed,
    while neither requested pair is confirmed.

    \item \textbf{Attribute neglect:}
    both entities are present and recognizable, both attributes
    are scorable, and exactly one requested pair is confirmed,
    after excluding a complete crossed assignment.

    \item \textbf{Other:}
    all remaining failures, including recognizable entities
    whose attributes cannot be reliably assessed and scorable
    errors satisfying none of the preceding categories.
    For reporting, we merge the evaluator's separate
    \texttt{unscorable} label into this category.
\end{itemize}

The categories are applied hierarchically in the order listed,
giving every image exactly one label. This separates entity-level
failures from attribute-level errors and requires confirmation
of the complete crossed assignment for an attribute swap.
Labels are assigned only after generation and are used to
characterize benchmark outcomes and group trajectories for
the mechanistic analyses in Sec.~5. They are not provided to
the generative model or used to modify its internal states.

\begin{figure*}[h]

\centering
\includegraphics[width=\textwidth]{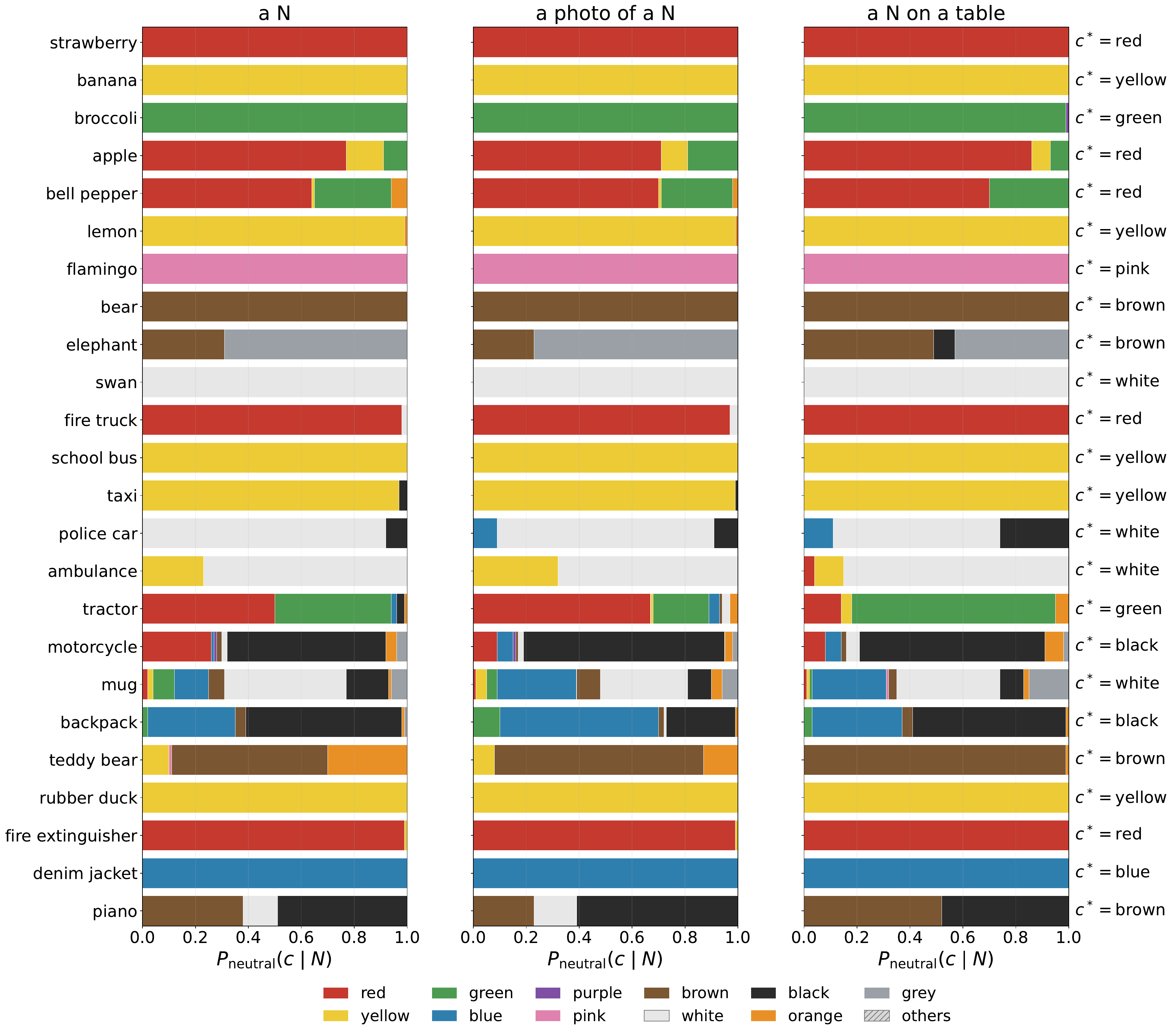}
\caption{
\textbf{Model-specific colour preferences for SD3.5.}
Empirical attribute distributions obtained from neutral generations for each
object, shown separately for the three neutral prompt templates. The
model-preferred attribute $c^*(N)$ is defined as the most frequently observed
attribute across valid neutral generations.
}
\label{fig:app:neutral-priors-colour-sd35}
\end{figure*}

\begin{figure*}[h]

\centering
\includegraphics[width=\textwidth]{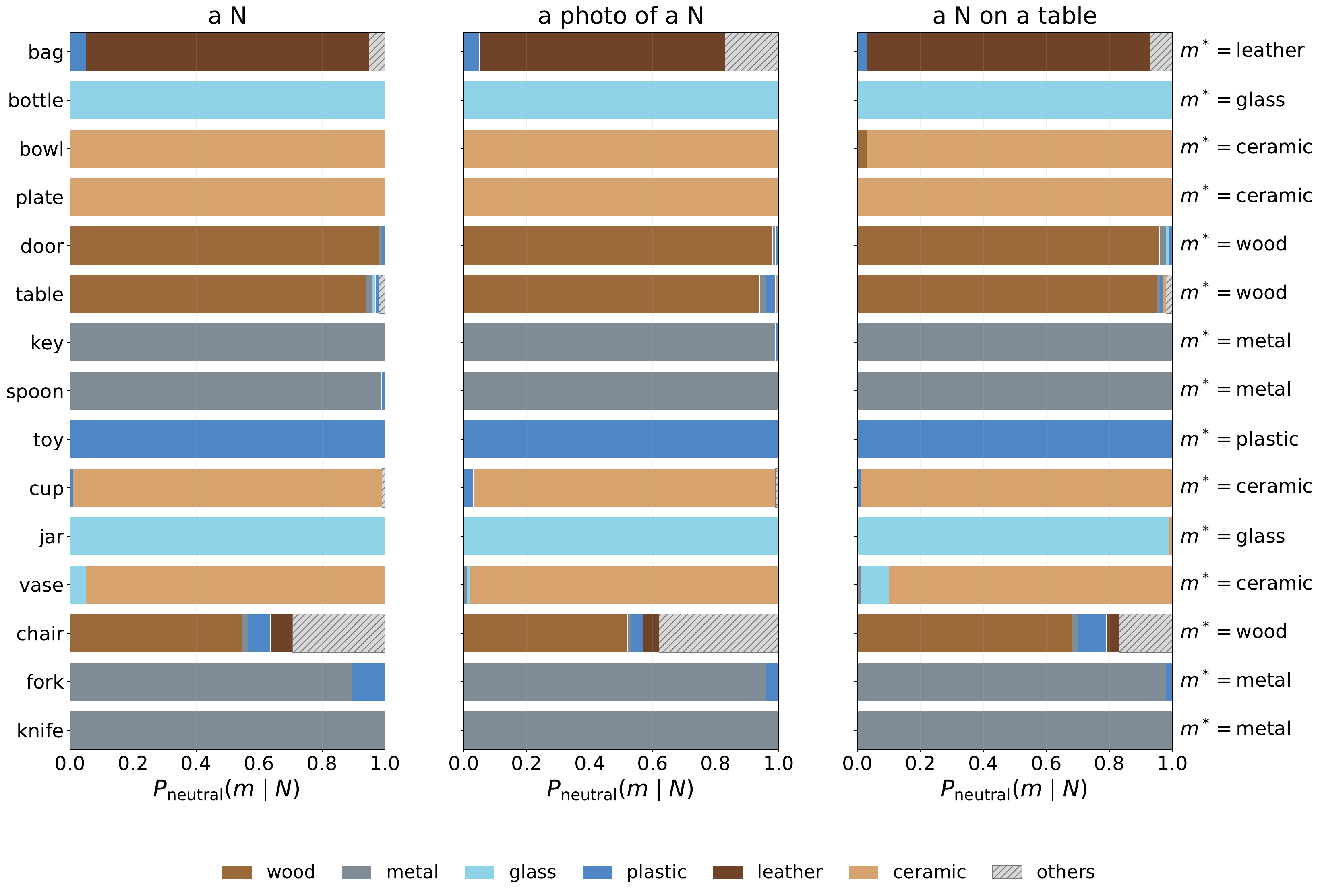}
\caption{
\textbf{Model-specific material preferences for SD3.5.}
Empirical attribute distributions obtained from neutral generations for each
object, shown separately for the three neutral prompt templates. The
model-preferred attribute $c^*(N)$ is defined as the most frequently observed
attribute across valid neutral generations.
}
\label{fig:app:neutral-priors-material-sd35}
\end{figure*}
\begin{figure*}[h]

\centering
\includegraphics[width=\textwidth]{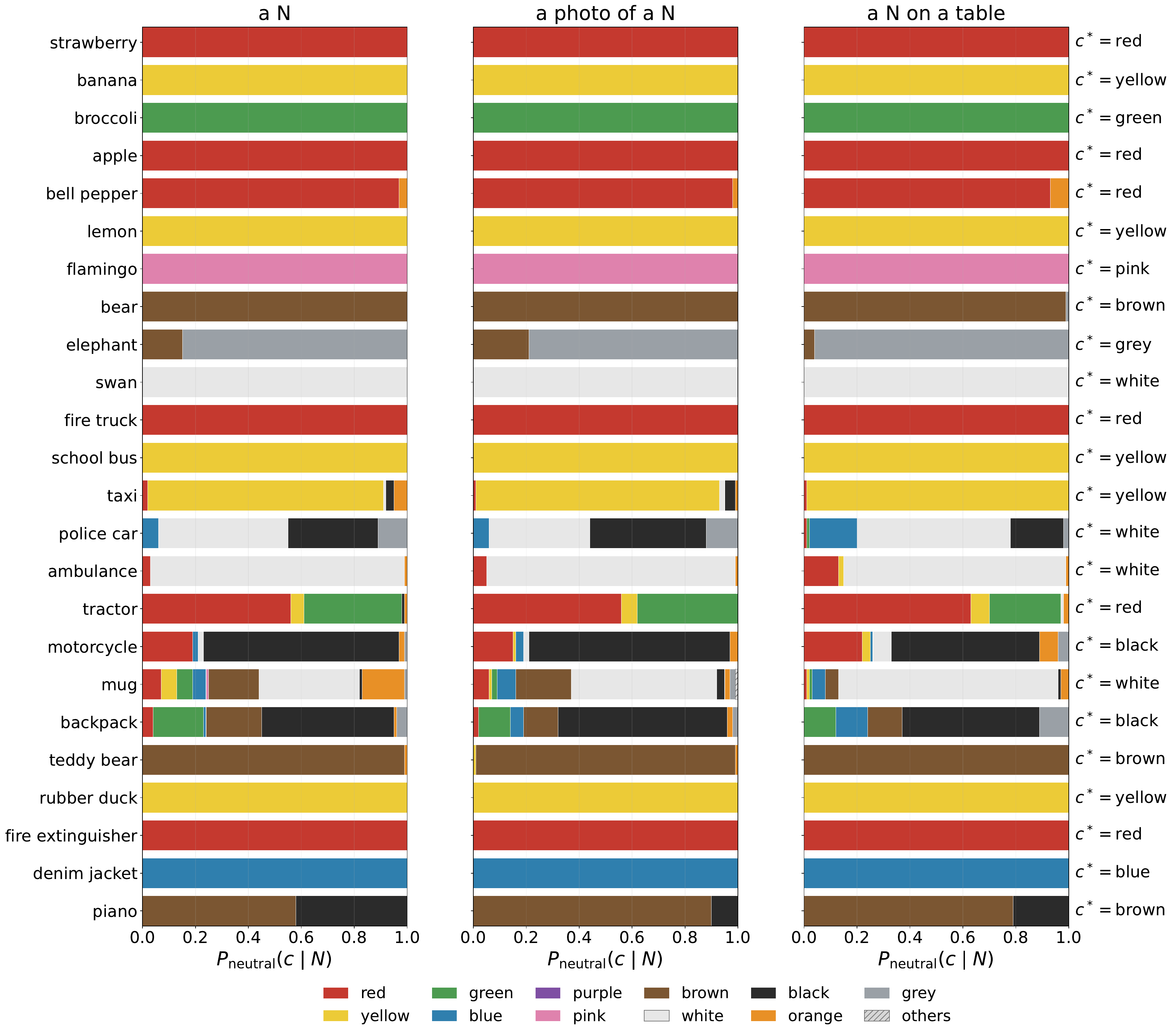}
\caption{
\textbf{Model-specific colour preferences for FLUX.1-dev.}
Empirical attribute distributions obtained from neutral generations for each
object, shown separately for the three neutral prompt templates. The
model-preferred attribute $c^*(N)$ is defined as the most frequently observed
attribute across valid neutral generations.
}
\label{fig:app:neutral-priors-colour-flux}
\end{figure*}

\begin{figure*}[h]

\centering
\includegraphics[width=\textwidth]{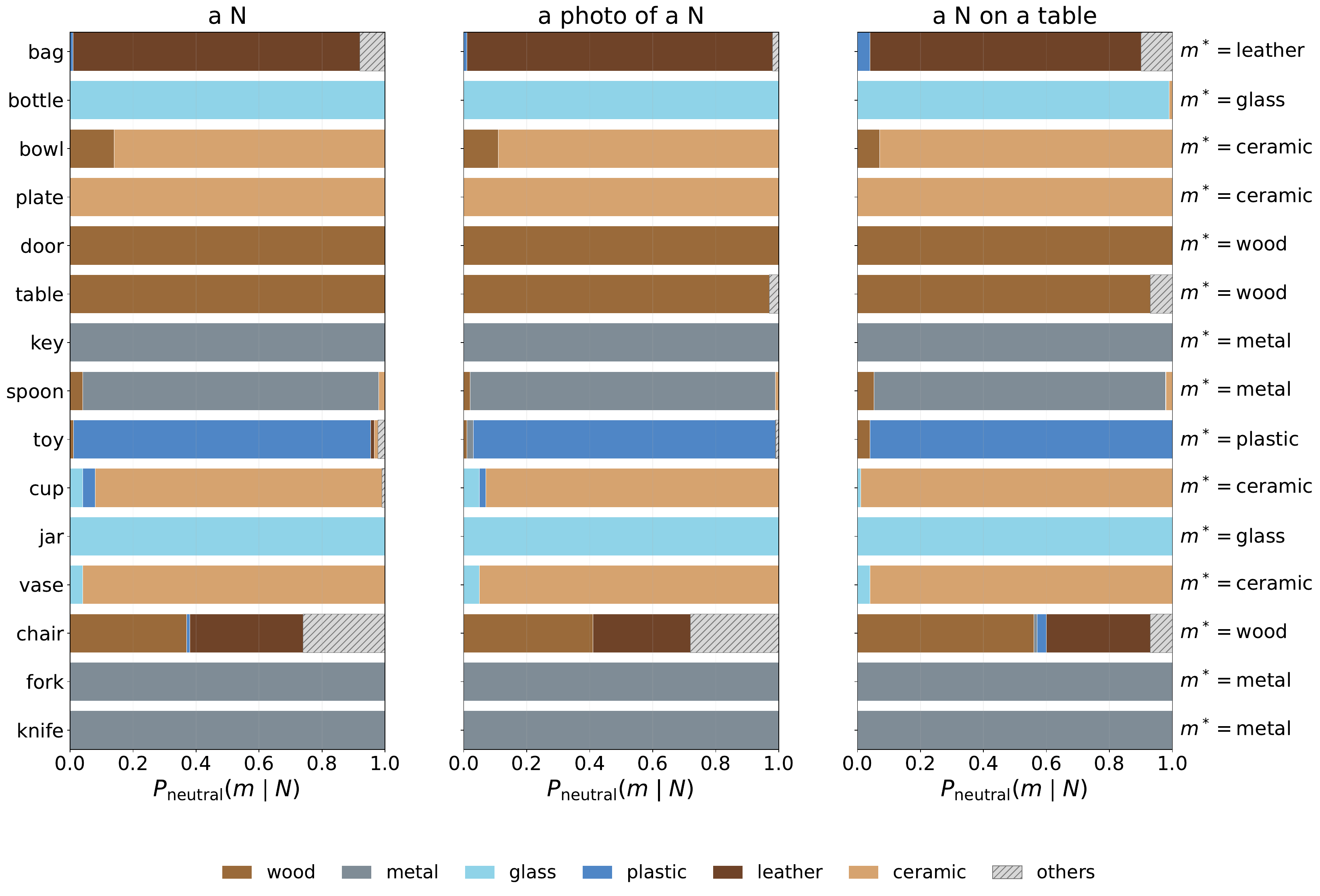}
\caption{
\textbf{Model-specific material preferences for FLUX.1-dev.}
Empirical attribute distributions obtained from neutral generations for each
object, shown separately for the three neutral prompt templates. The
model-preferred attribute $c^*(N)$ is defined as the most frequently observed
attribute across valid neutral generations.
}
\label{fig:app:neutral-priors-material-flux}
\end{figure*}
\begin{figure*}[h]

\centering
\includegraphics[width=\textwidth]{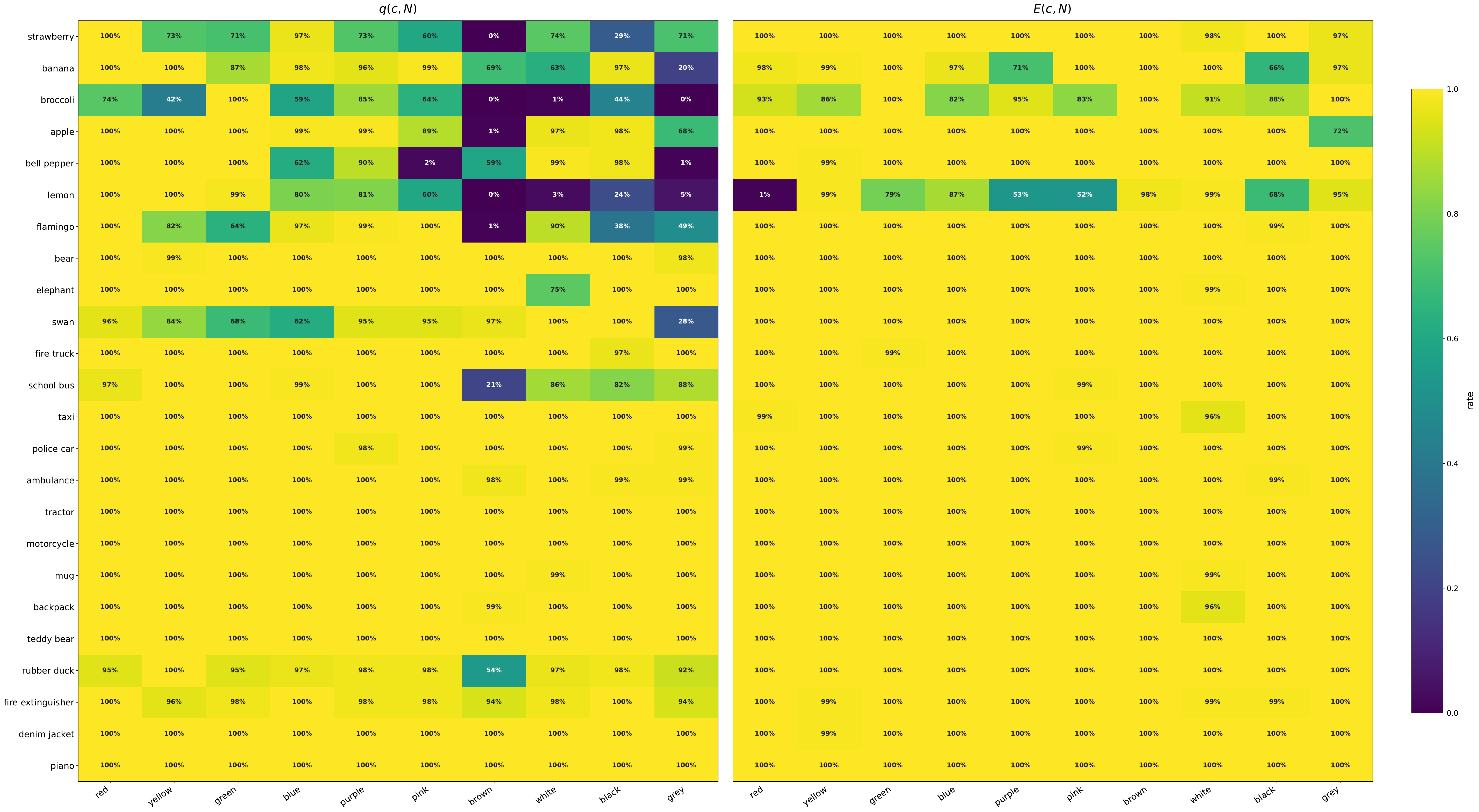}
\caption{
\textbf{Single-object executability for SD3.5 on colour attribute.}
For each object-attribute pair, we report the conditional attribute
realization rate $q(c,N)$ (left) and evaluable-image rate $E(c,N)$
(right). These measurements are used to screen pairs before constructing the Controlled Benchmark.
}
\label{fig:app:single_object_executability_sd35_colour}
\end{figure*}

\begin{figure*}[h]

\centering
\includegraphics[width=\textwidth]{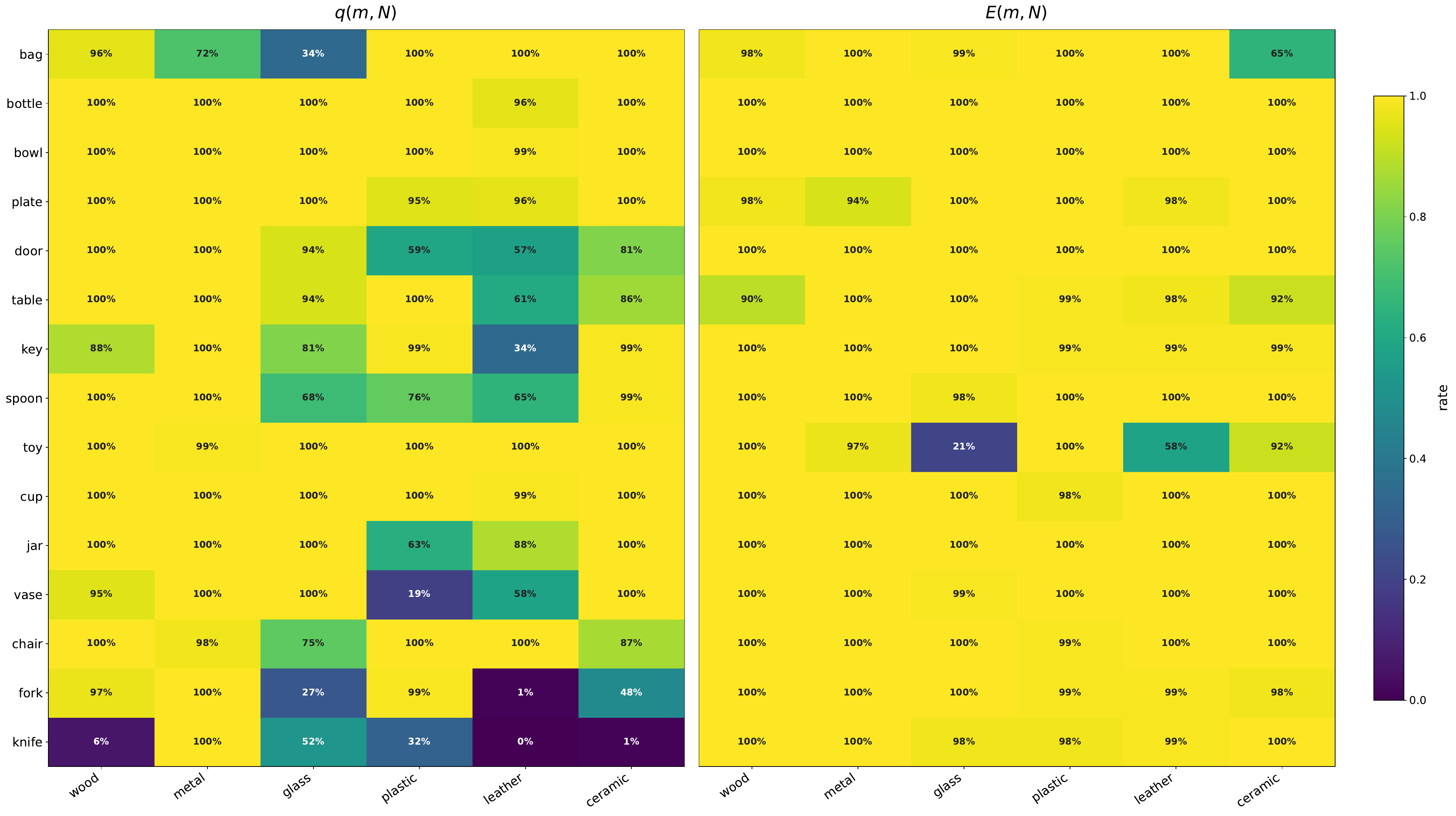}
\caption{
\textbf{Single-object executability for SD3.5 on material attribute.}
For each object-attribute pair, we report the conditional attribute
realization rate $q(c,N)$ (left) and evaluable-image rate $E(c,N)$
(right). These measurements are used to screen pairs before constructing the Controlled Benchmark.
}
\label{fig:app:single_object_executability_sd35_material}
\end{figure*}

\begin{figure*}[h]

\centering
\includegraphics[width=\textwidth]{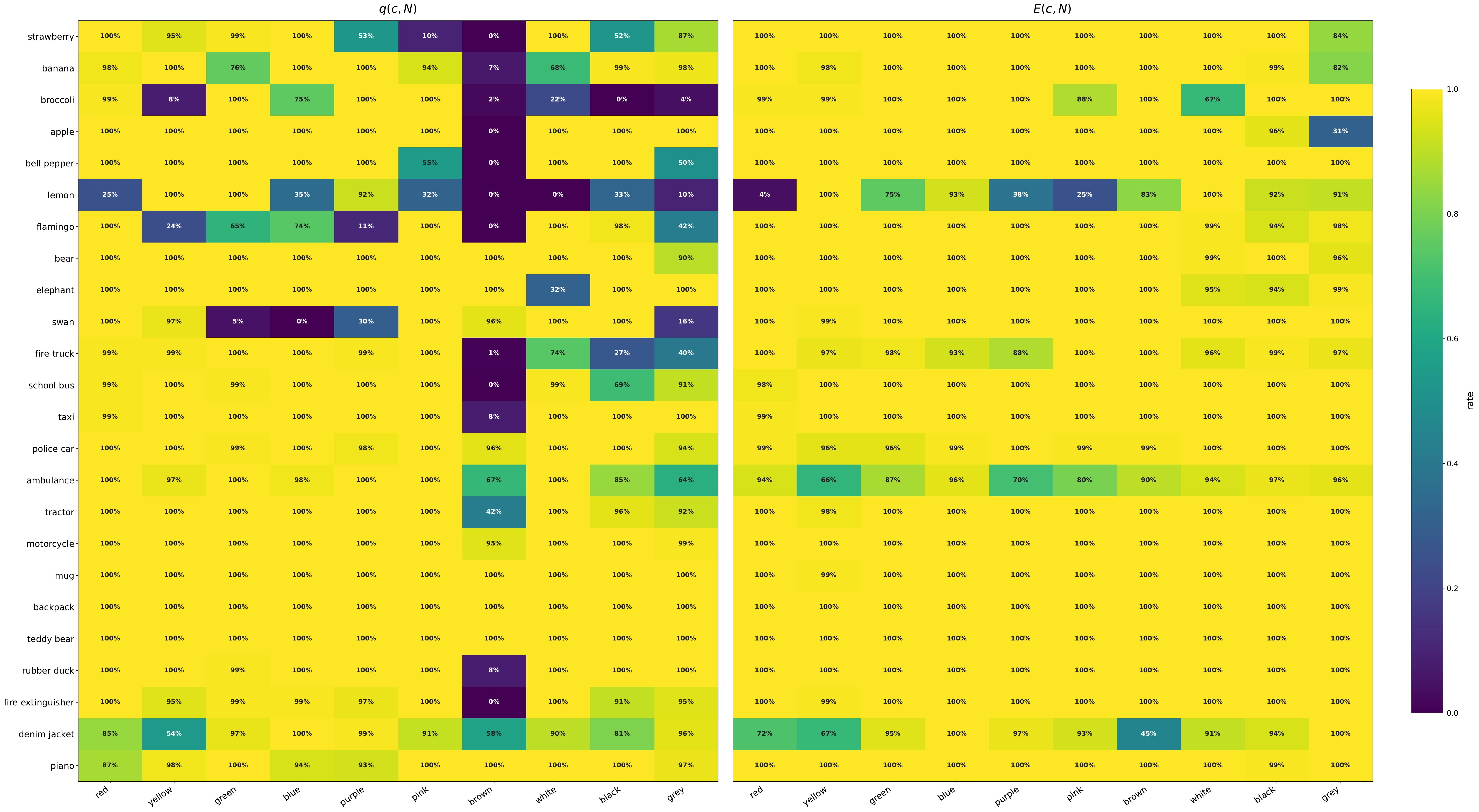}
\caption{
\textbf{Single-object executability for FLUX.1-dev on colour attribute.}
For each object-attribute pair, we report the conditional attribute
realization rate $q(c,N)$ (left) and evaluable-image rate $E(c,N)$
(right). These measurements are used to screen pairs before constructing the Controlled Benchmark.
}
\label{fig:app:single_object_executability_flux_colour}
\end{figure*}

\begin{figure*}[h]

\centering
\includegraphics[width=\textwidth]{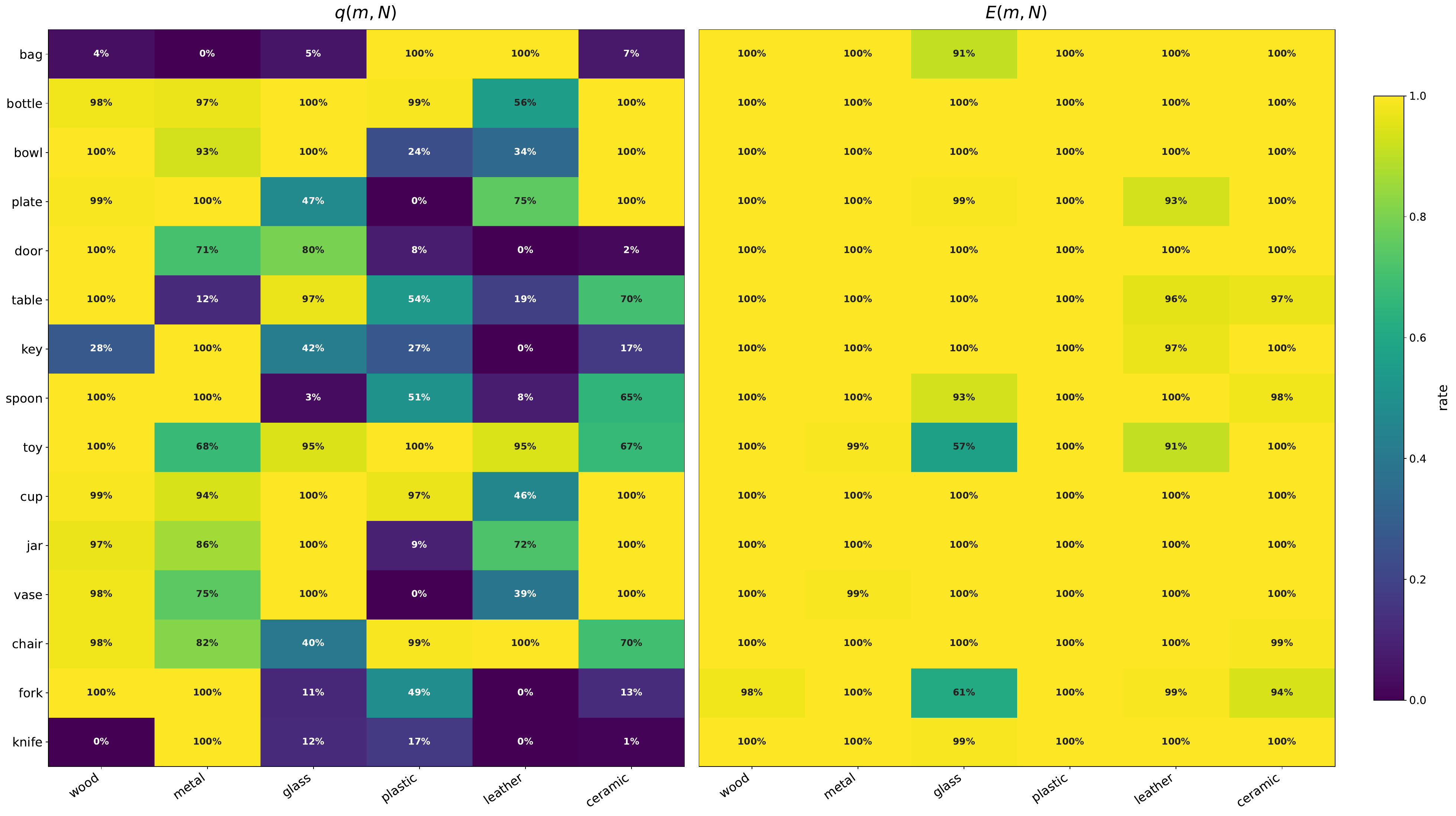}
\caption{
\textbf{Single-object executability for FLUX.1-dev on material attribute.}
For each object-attribute pair, we report the conditional attribute
realization rate $q(c,N)$ (left) and evaluable-image rate $E(c,N)$
(right). These measurements are used to screen pairs before constructing the Controlled Benchmark.
}
\label{fig:app:single_object_executability_flux_material}
\end{figure*}

  \onecolumn
  \twocolumn
  \raggedbottom

\section{Temporal Analysis of Compositional Support}
\label{app:temporal-analysis}

This section expands the analysis in Sec. 5 
by examining how
internal support for a requested composition changes across transformer
blocks and denoising steps. Our central question is whether an unsuccessful
generation can initially support the requested assignment and subsequently
move away from it. For example, given ``a yellow strawberry and a red
banana,'' does the representation of strawberry retain its association
with yellow as generation proceeds, or does its relationship to the two
colours change?

We examine both assignment geometry and support for individual objects
and attributes, covering swaps as well as attribute and entity neglect.
The measurements describe internal representations; the generated
images determine the final compositional outcome.

\subsection{Analysis Setup and Matched Comparisons}
\label{app:temporal-setup}

We compare successful and failed generations of the same prompt,
separately for SD3.5 and FLUX.1-dev. Within each comparison, the requested
objects, attributes, and phrase order remain fixed; only the generation
seed changes. This allows us to ask whether an internal measurement
distinguishes different outcomes for the same composition, beyond
indicating that a particular prompt is difficult.

\vspace{\baselineskip}
\noindent
\textbf{Selection of prompts and seeds.}
For each model, we select five prompts for each of three failure
categories: attribute neglect, entity neglect, and attribute swap. These prompts are selected randomly from all the prompts that exhibit that specific failure type. 
For these prompts, we generate trajectories with \textbf{fresh} 100 seeds that are \textbf{disjoint} from the 100 seeds used in every
reported evaluation; no image in this cohort appears in the evaluation set. 
For every prompt and failure category, we target twenty successful seeds
and twenty seeds exhibiting that failure, labelled with the same VQA protocol. When fewer examples are available,
we retain the largest balanced subset, capped at twenty seeds per outcome;
for example, thirteen verified failures are compared with thirteen
successes. No seed is duplicated within a prompt--category group.
Prompts and seeds are fixed before examining their temporal measurements.
This cohort is used to characterise
temporal behaviour and to choose the detector's blocks, decision
steps, and aggregation; these choices are
then frozen and applied unchanged to the evaluation seeds.



\vspace{\baselineskip}
\noindent
\textbf{Following affected and preserved constituents.}
For neglect failures, we distinguish the affected noun or
object--attribute pair from the preserved constituent. The failed
image determines these roles, and we follow the corresponding roles
in its successful control. For example, if strawberry has the wrong
colour while banana retains its requested colour, we compare
strawberry's internal measurements between successful and failed
seeds, while also following banana as the preserved pair.
Thus, an ``affected'' role in a successful control identifies the
corresponding constituent, not an error in that image. These
outcome-based role labels are used only to organize the analysis;
they are not available to the detector. The affected-versus-preserved comparisons for
entity neglect include only failures in which
exactly one requested entity is absent or
unrecognizable.

\vspace{\baselineskip}
\noindent
\textbf{Representation measurements.}
We analyse all 28 denoising steps and all transformer blocks:
24 blocks in SD3.5 and 57 globally indexed blocks in FLUX.1-dev.
SD3.5 measurements retain the T5 and CLIP token groups separately,
while FLUX measurements use its T5 text sequence. Each noun and
attribute is represented by averaging its constituent token positions
within the relevant text stream. For the attention-based measurements,
we use the normalized/modulated inputs and the model's fixed
query, key, and value projections. The individual measurements are
defined in \cref{app:assignment-geometry,app:composition-metrics}.

\vspace{\baselineskip}
\noindent
\textbf{Aggregation and interpretation.}
For continuous temporal measurements, we first average the selected
seeds within each prompt and outcome group, retaining separate roles
where applicable. We then report the mean and standard deviation
across these prompt means, giving each prompt equal weight. The
shaded bands therefore describe variation between prompt means,
rather than uncertainty in the overall mean.



\subsection{Requested and Crossed Assignment Geometry}
\label{app:assignment-geometry}

We first ask whether the internal representation supports the requested
assignment, and whether this support is maintained during denoising.
For ``a yellow strawberry and a red banana,'' the question is whether
strawberry lies toward yellow and banana toward red, or whether these
relationships later become exchanged. We examine this geometry before
query, key, and value projection. It supplies the motivation for the
geometric steering objective.

\vspace{\baselineskip}
\noindent
\textbf{Measuring the assignment.}
For the requested pairs $(A_1,N_1)$ and $(A_2,N_2)$, let $x_X^{l,t}$
be the mean text representation of constituent $X$ at block $l$ and
denoising step $t$. We define an axis from the first attribute to the
second and measure each noun relative to the attribute midpoint:
\begin{equation}
\label{eq:app-attribute-axis}
    d_A^{l,t}
    = \frac{x_{A_2}^{l,t}-x_{A_1}^{l,t}}
             {\|x_{A_2}^{l,t}-x_{A_1}^{l,t}\|_2},
\end{equation}
\begin{equation}
\label{eq:app-noun-position}
    s_i^{l,t}
    = \left\langle x_{N_i}^{l,t}
        -\frac{x_{A_1}^{l,t}+x_{A_2}^{l,t}}{2},\ d_A^{l,t}\right\rangle,
        \qquad i\in\{1,2\}.
\end{equation}
A negative position places a noun on the first attribute's side;
a positive position places it on the second attribute's side.
The axis and midpoint are recomputed at every step, so the measurement
follows the relationship between the constituents rather than
their distance from a fixed initial embedding. The requested geometry is $s_1^{l,t}<0<s_2^{l,t}$; the crossed geometry
is $s_2^{l,t}<0<s_1^{l,t}$. In the example, the first condition places
strawberry toward yellow and banana toward red, while the second
reverses both relationships. Both nouns must satisfy the corresponding
sign conditions at the same step and block. A crossing of the two
curves above or below zero, or a sign change in only one noun, is not
a complete exchange. Values exactly at zero support neither side.

\vspace{\baselineskip}
\noindent
\textbf{SD3.5: swaps can develop from requested geometry.}
In the T5 swap comparison
(\cref{fig:geometry-sd35-t5-swap}), blocks 0 and 3 show very similar
trajectories for successful and failed seeds. Thus, an early block's
geometry alone need not distinguish the eventual outcomes. At blocks
7 and 11, both groups begin with the requested signs, but the failed
group later develops the crossed signs while successful controls
retain the requested geometry through most of denoising.
For example, the failed mean at block 11 has both crossed signs from
step 12 onward. In the deeper displayed T5 blocks, the failed means
reach the crossed configuration earlier. The pattern is therefore
distributed across depth, rather than confined to block 11. The CLIP comparison adds a useful distinction
(\cref{fig:geometry-sd35-clip-swap}). At block 7, failed trajectories
also show a requested-to-crossed change in their mean geometry.
At blocks 14, 17, 20, and 23, however, the mean is already crossed at
step 0, including in the successful controls. The controls subsequently
move toward the requested assignment, whereas the failed group remains
crossed. These panels contrast the recovery of an initially
crossed configuration in successful generations
with its persistence in failed generations.

\vspace{\baselineskip}
\noindent
\textbf{FLUX.1-dev: the pattern depends on depth.}
In \cref{fig:geometry-flux-t5-swap}, the means at blocks 0, 7, and 17
retain the requested signs for both outcomes, although their separation
can weaken. Blocks 30 and 32 provide clearer examples of temporal
reversal: both groups begin on the requested sides, but the failed
means later cross zero in both directions while the successful means
remain on the requested sides. Block 38 also separates the outcomes,
with the failed mean becoming crossed near the beginning of denoising.

The deepest displayed blocks illustrate a different starting point.
At block 44, the failed mean begins with both nouns on the same side,
and at block 56 it is crossed from step 0. Successful controls at
block 56 also begin crossed before moving toward the requested
configuration. These observations support examining changes over
time.

\vspace{\baselineskip}
\noindent
\textbf{Neglect is not simply a weaker version of a complete swap.}
The attribute-neglect comparisons
(\cref{fig:geometry-sd35-t5-an,fig:geometry-sd35-clip-an,fig:geometry-flux-t5-an})
often show smaller separation or movement toward the zero boundary
without a complete exchange of both nouns. In particular, none of
the displayed attribute-neglect mean trajectories satisfies the full
crossed condition, although individual generations can still reverse. Entity neglect is more mixed
(\cref{fig:geometry-sd35-t5-en,fig:geometry-sd35-clip-en,fig:geometry-flux-t5-en}).
SD3.5 has crossed mean geometry at some later steps, but changes also
occur in successful controls, and the timing depends on the text
stream and block. In the displayed FLUX comparisons, a noun can lose
its requested side without both nouns adopting the exchanged
assignment. 

These observations motivate examining support for each
object and its attribute in addition to complete assignment reversals, specifically for neglect cases.
Hence, we provide comparisons accompanying the support
measurements in \cref{app:composition-metrics}.

\begin{table*}[t]
    \centering
    \small
    \setlength{\tabcolsep}{7pt}
    \caption{SD3.5 requested-to-crossed reversals across the full
    colour benchmark, at the blocks shown in the temporal figures.
    Each cell reports the percentage of generations with requested
    geometry at step~0 and crossed geometry at any later recorded
    step, in the same block and text stream.
    The denominator includes every generation in the indicated
    outcome, including identical-colour prompts and generations
    without a requested start. For identical colours, a reversal
    concerns contextual attribute occurrences rather than an
    exchange of different visible colours.
    These are per-generation event rates, not crossings of averaged
    curves or detector accuracies.}
    \label{tab:sd35-geometry-census}
    \begin{tabular}{rcccc}
        \toprule
        Block
        & \shortstack{Success\\($n=35{,}735$)}
        & \shortstack{Swap\\($n=791$)}
        & \shortstack{Attribute neglect\\($n=11{,}421$)}
        & \shortstack{Entity neglect\\($n=4{,}870$)} \\
        \midrule
        \multicolumn{5}{l}{\textbf{T5}} \\
         0 &  0.3 &  1.4 &  0.6 &  0.2 \\
         3 &  1.3 &  4.3 &  2.2 &  1.4 \\
         7 &  2.3 & 85.8 &  8.2 &  9.8 \\
        11 &  6.7 & 90.3 & 17.5 & 18.4 \\
        14 &  9.3 & 51.2 & 22.8 & 24.9 \\
        17 & 10.0 & 45.0 & 22.5 & 24.6 \\
        20 & 10.7 & 39.9 & 20.5 & 24.9 \\
        23 & 13.0 & 41.0 & 29.6 & 29.5 \\
        \midrule
        \multicolumn{5}{l}{\textbf{CLIP}} \\
         0 &  0.0 &  0.0 &  0.0 &  0.0 \\
         3 &  0.5 &  1.1 &  0.1 &  0.4 \\
         7 &  3.7 & 53.5 &  7.9 & 10.0 \\
        11 &  5.4 & 27.9 & 18.9 & 13.9 \\
        14 &  8.4 &  6.7 & 18.9 & 15.1 \\
        17 &  9.3 &  9.7 & 14.5 & 13.9 \\
        20 & 11.4 &  4.8 & 15.4 & 15.6 \\
        23 & 13.0 &  4.4 & 20.3 & 18.1 \\
        \bottomrule
    \end{tabular}
\end{table*}

\begin{table*}[t]
    \centering
    \small
    \setlength{\tabcolsep}{7pt}
    \caption{FLUX.1-dev requested-to-crossed reversals in the T5
    stream, across the full colour benchmark.
    Each cell reports the percentage of generations with requested
    geometry at step~0 and crossed geometry at any later recorded
    step, in the same block.
    Denominators include every generation in the indicated outcome,
    including identical-colour prompts and generations without a
    requested start. For identical colours, a reversal concerns
    contextual attribute occurrences rather than an exchange of
    different visible colours.
    These are per-generation event rates, not crossings of averaged
    curves or detector accuracies.}
    \label{tab:flux-geometry-census}
    \begin{tabular}{rcccc}
        \toprule
        Block
        & \shortstack{Success\\($n=35{,}353$)}
        & \shortstack{Swap\\($n=563$)}
        & \shortstack{Attribute neglect\\($n=7{,}950$)}
        & \shortstack{Entity neglect\\($n=9{,}054$)} \\
        \midrule
         0 & 0.0 &  0.0 &  0.0 &  0.0 \\
         7 & 0.1 &  1.6 &  0.3 &  0.0 \\
        17 & 0.0 & 27.5 &  0.1 &  0.1 \\
        30 & 1.0 & 52.2 &  3.0 &  1.6 \\
        32 & 1.4 & 32.0 &  4.7 &  2.9 \\
        38 & 5.4 & 26.3 & 14.8 & 12.4 \\
        44 & 6.7 & 10.1 & 19.2 & 14.6 \\
        56 & 3.9 &  8.3 &  5.9 &  5.1 \\
        \bottomrule
    \end{tabular}
\end{table*}

\vspace{\baselineskip}
\noindent
\textbf{SD3.5: frequent reversals in swap failures.}
\cref{tab:sd35-geometry-census} extends the main paper's block-11
observation to other blocks, text streams, and final outcomes.
At T5 block~11, 714 of 791 swap failures exhibit a
requested-to-crossed reversal (90.3\%).
The corresponding rates are 6.7\% for successes,
17.5\% for attribute neglect, and 18.4\% for entity neglect.
Thus, this reversal is much more common among swap failures
at this block, although it also occurs in both neglect categories.

\vspace{\baselineskip}
\noindent
\textbf{The starting configuration matters when comparing blocks in SD3.5.}
The result depends on both depth and text stream. T5 blocks~7 and~11
show high reversal rates among swaps, while CLIP block~7 also separates
swaps from the other outcomes. However, lower swap reversal rates
in deeper CLIP blocks do not imply that these representations
remain correctly assigned.
At CLIP block~23, only 41 of 791 swap failures begin with requested
geometry, while 575 already begin crossed. The 35 counted reversals
therefore represent 4.4\% of all swaps, but 85.4\% of those with a
requested start.
A low reversal rate can therefore reflect an initially incorrect
configuration, rather than preservation of the requested geometry.

\vspace{\baselineskip}
\noindent
\textbf{FLUX.1-dev: reversals also occur beyond the selected examples.}
\cref{tab:flux-geometry-census} shows that the temporal reversal
observed in the diagnostic plots also occurs across the full
FLUX colour benchmark.
At block~30, 294 of 563 swap failures exhibit a
requested-to-crossed reversal (52.2\%).
The corresponding rates are 1.0\% for successes,
3.0\% for attribute neglect, and 1.6\% for entity neglect.
At this block, the reversal is therefore substantially more
frequent among swap failures than among the other outcomes.

The association varies with depth. Swaps do not have the highest
reversal rate at every block: at block~44, attribute neglect
and entity neglect have rates of 19.2\% and 14.6\%, respectively,
compared with 10.1\% for swaps.
The relationship between assignment reversal and the final
outcome therefore depends on the measurement location.

\vspace{\baselineskip}
\noindent
\textbf{The starting configuration in FLUX.1-dev.}
As in SD3.5, lower reversal rates in deeper blocks must be
interpreted together with the initial geometry.
At block~56, only 51 of the 563 swap failures begin with the
requested assignment; 77 begin crossed, and 435 satisfy neither
complete assignment.
Consequently, the 47 requested-to-crossed reversals
(8.3\% of all swaps) do not imply that the remaining failures
preserve the requested geometry. Most do not satisfy the
requested-start condition in the first place.

\vspace{\baselineskip}
\noindent
\textbf{Implication for intervention.}
The temporal plots and individual-generation counts show that
a failed generation can initially support the requested assignment
before developing a crossed configuration. This provides an
internal relationship worth preserving, motivating us to use
the generation's own initially requested geometry as an anchor:
retain blocks where both nouns begin on their requested sides, and
encourage them to remain on those sides as the representations evolve.
The aim is to preserve this relationship while allowing the
representations to evolve. Initially crossed configurations cannot
provide an anchor for the requested assignment. These observations motivate the steering objective. 

\begin{figure*}[p]
    \centering
    \includegraphics[width=\textwidth,height=.83\textheight,keepaspectratio]{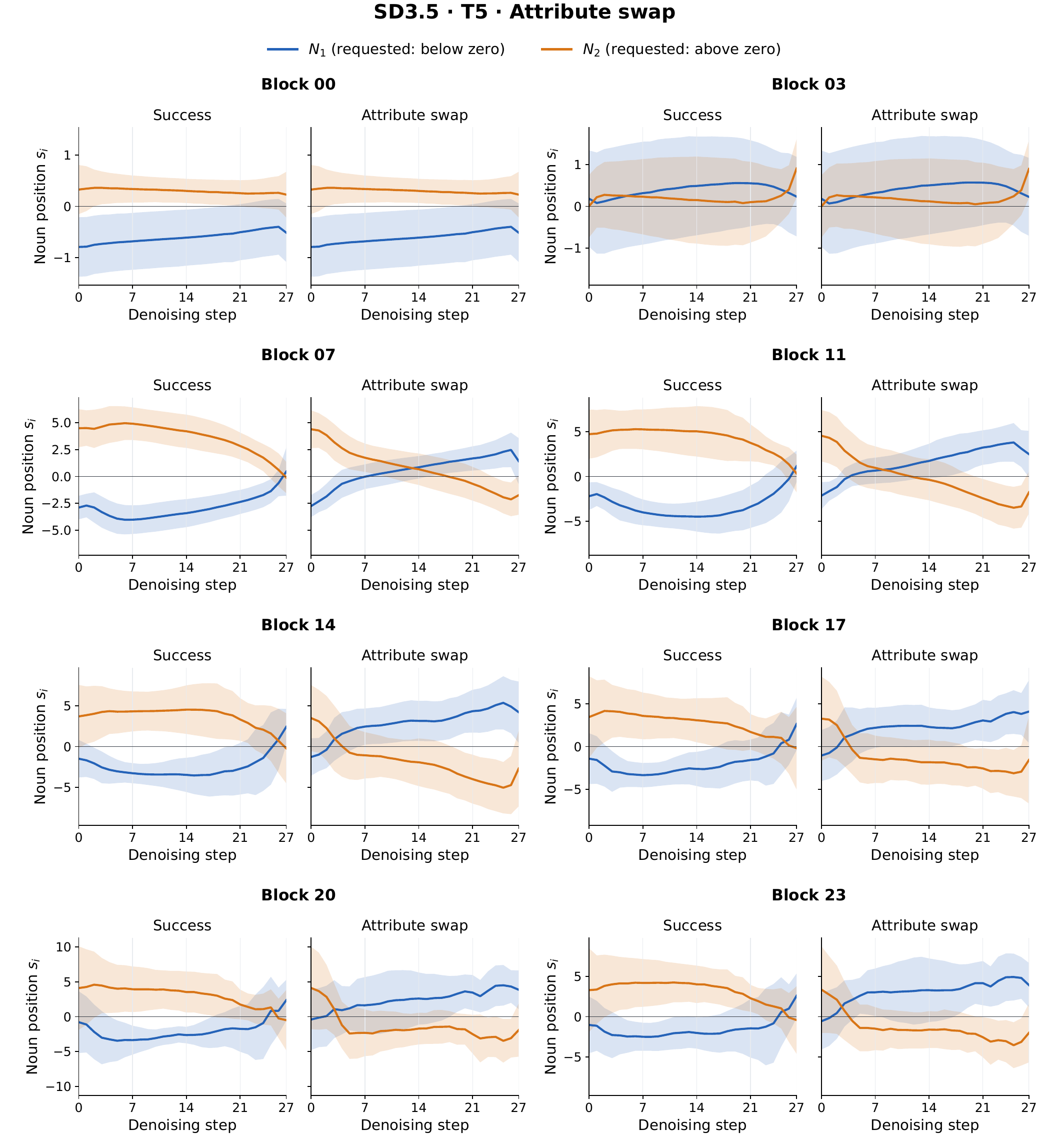}
    \caption{\textbf{SD3.5 T5: attribute swap.} The intermediate and deeper blocks show requested-to-crossed changes in the failed means.
    Lines are equally weighted means across prompt means; bands show $\pm1$ SD across those means.
    Blue and orange denote $N_1$ and $N_2$ in prompt order. Requested geometry requires blue below zero and orange above zero; crossed geometry requires both opposite signs. Indices are zero-based.}
    \label{fig:geometry-sd35-t5-swap}
\end{figure*}

\begin{figure*}[p]
    \centering
    \includegraphics[width=\textwidth,height=.83\textheight,keepaspectratio]{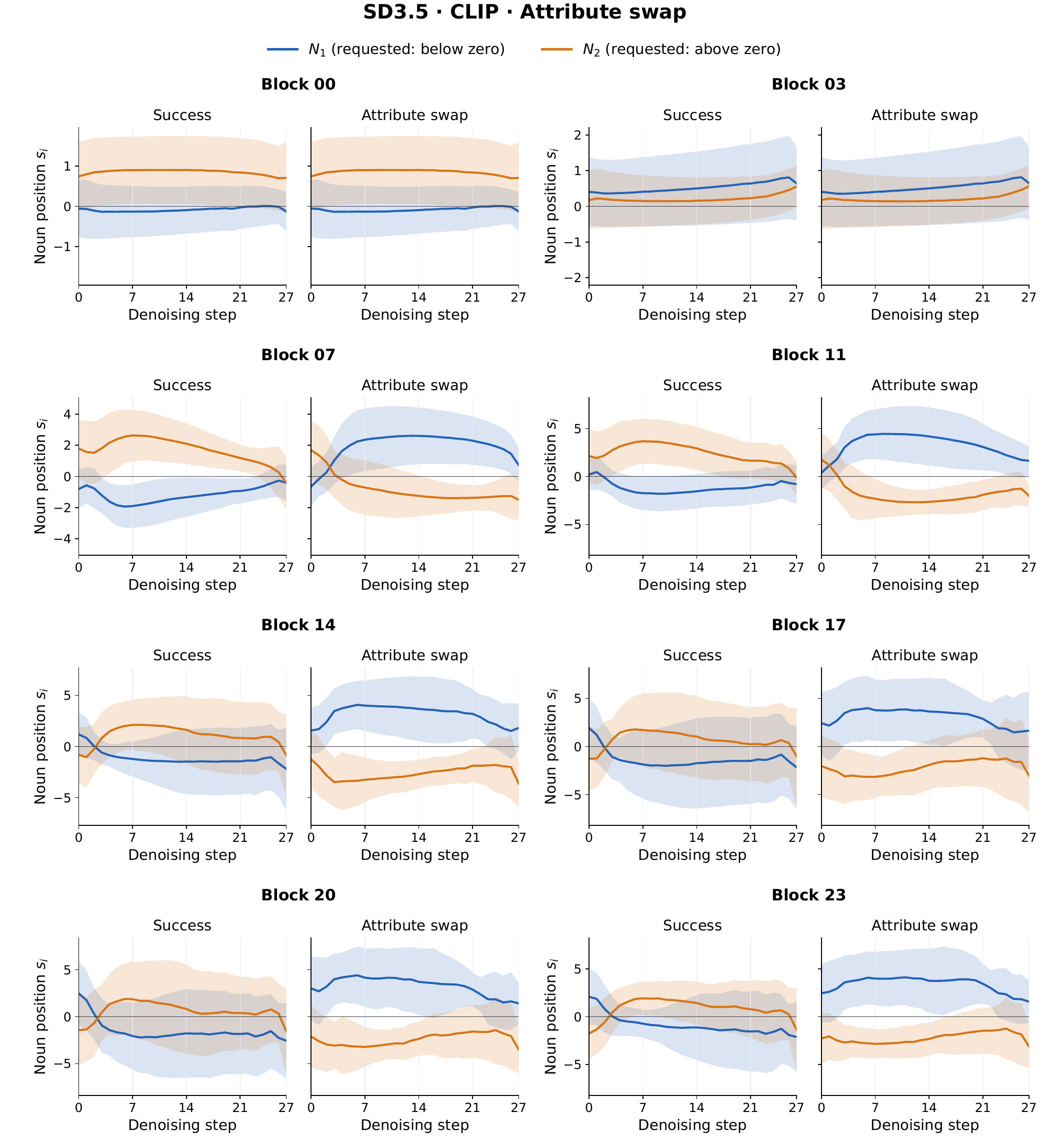}
    \caption{\textbf{SD3.5 CLIP: attribute swap.} Block 7 shows a reversal; the deeper displayed blocks instead contrast recovery in successful controls with persistent crossed geometry in failures.
    Lines are equally weighted means across prompt means; bands show $\pm1$ SD across those means.
    Blue and orange denote $N_1$ and $N_2$ in prompt order. Requested geometry requires blue below zero and orange above zero; crossed geometry requires both opposite signs. Indices are zero-based.}
    \label{fig:geometry-sd35-clip-swap}
\end{figure*}

\begin{figure*}[p]
    \centering
    \includegraphics[width=\textwidth,height=.83\textheight,keepaspectratio]{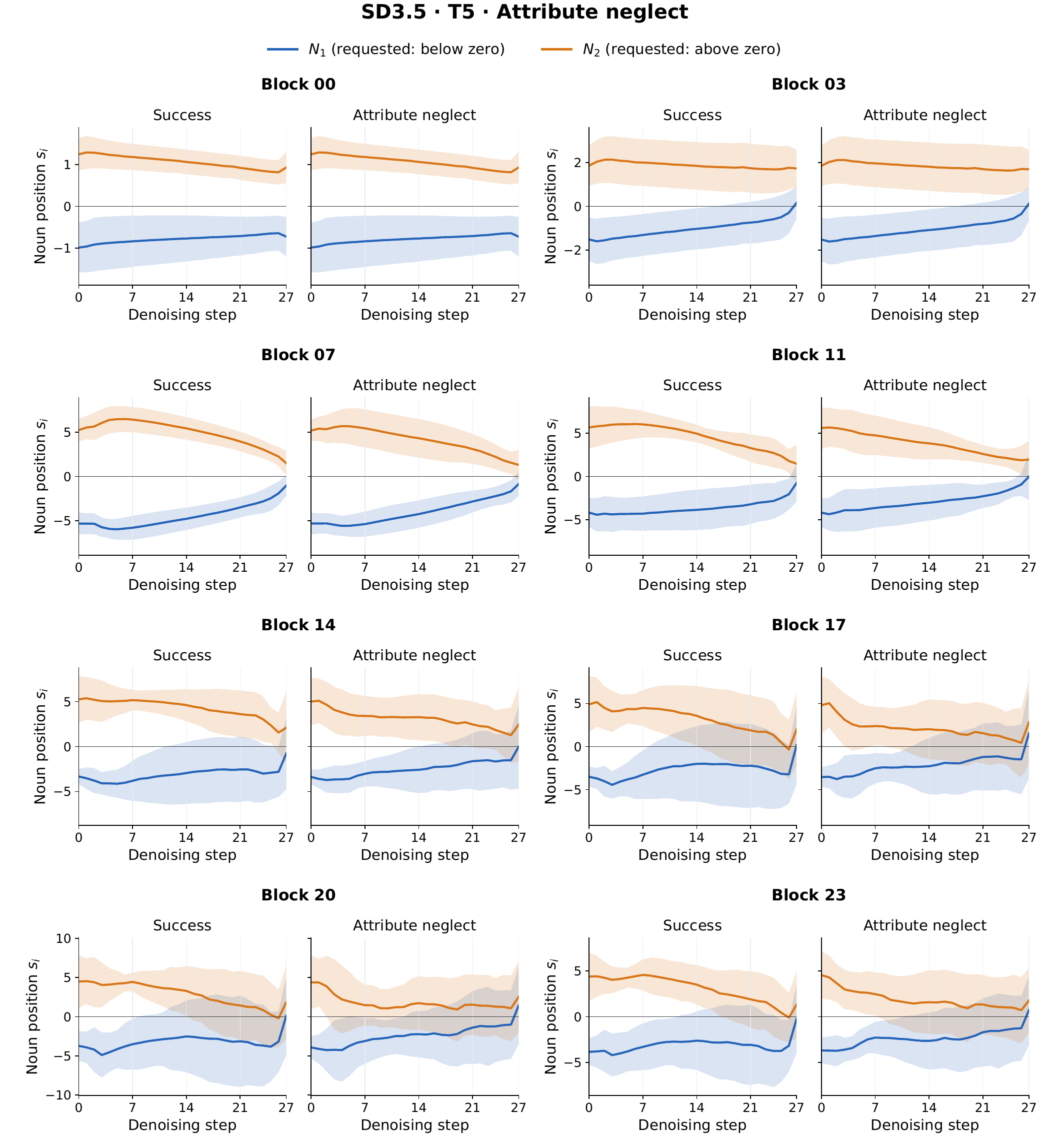}
    \caption{\textbf{SD3.5 T5: attribute neglect.} 
    Lines are equally weighted means across prompt means; bands show $\pm1$ SD across those means.
    Blue and orange denote $N_1$ and $N_2$ in prompt order. Requested geometry requires blue below zero and orange above zero; crossed geometry requires both opposite signs. Indices are zero-based.}
    \label{fig:geometry-sd35-t5-an}
\end{figure*}

\begin{figure*}[p]
    \centering
    \includegraphics[width=\textwidth,height=.83\textheight,keepaspectratio]{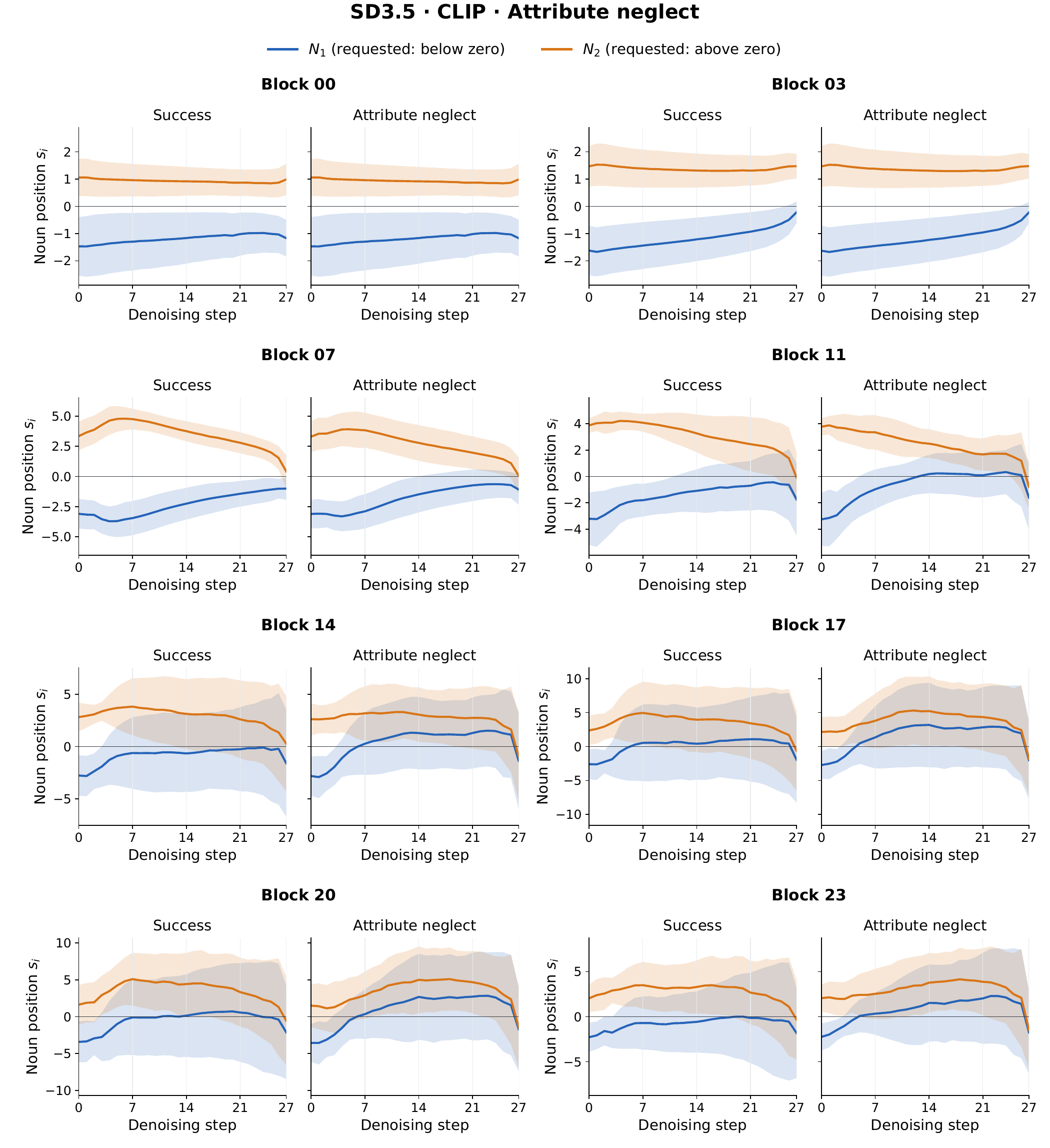}
    \caption{\textbf{SD3.5 CLIP: attribute neglect.} 
    Lines are equally weighted means across prompt means; bands show $\pm1$ SD across those means.
    Blue and orange denote $N_1$ and $N_2$ in prompt order. Requested geometry requires blue below zero and orange above zero; crossed geometry requires both opposite signs. Indices are zero-based.}
    \label{fig:geometry-sd35-clip-an}
\end{figure*}

\begin{figure*}[p]
    \centering
    \includegraphics[width=\textwidth,height=.83\textheight,keepaspectratio]{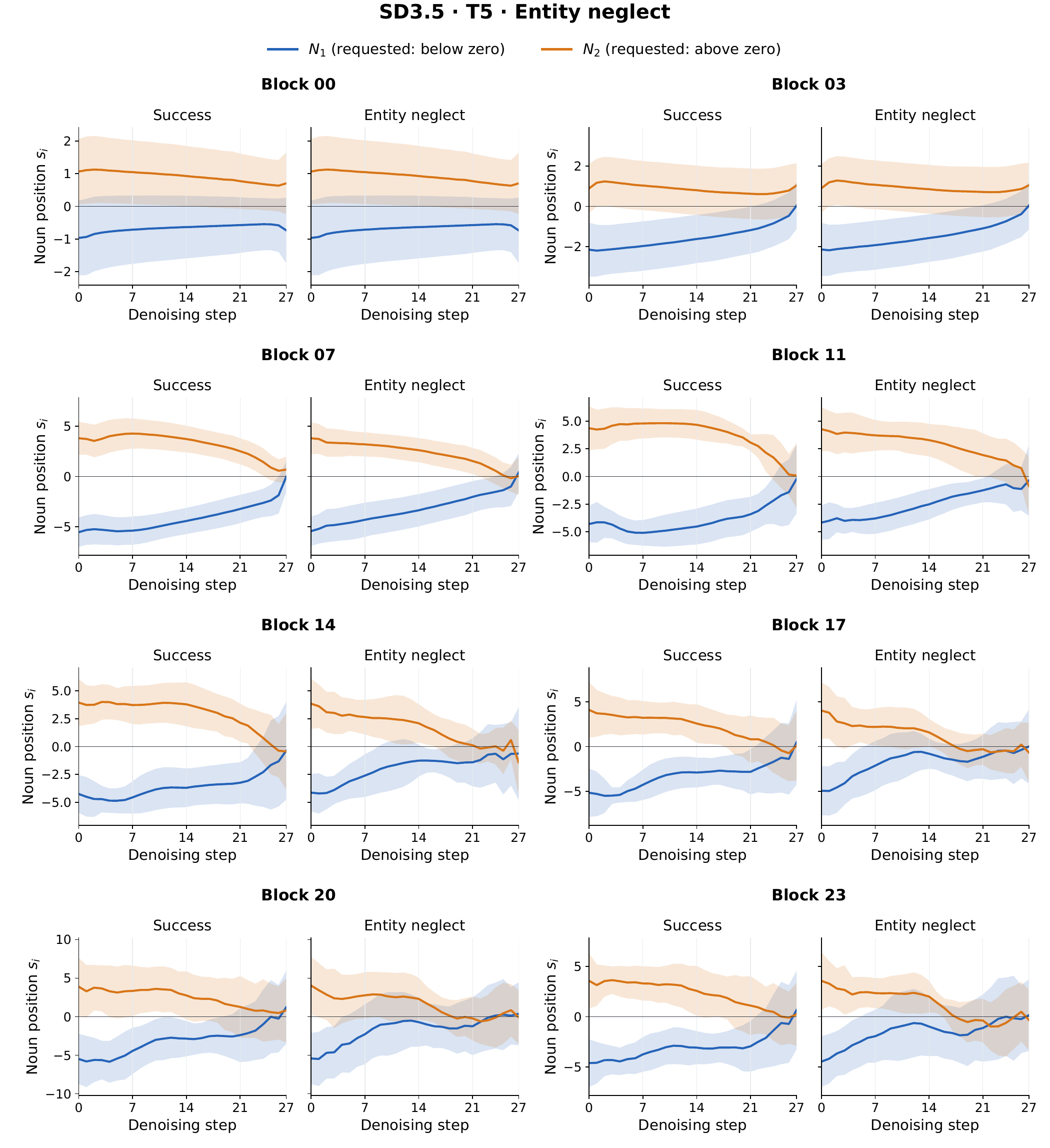}
    \caption{\textbf{SD3.5 T5: entity neglect.} 
    Lines are equally weighted means across prompt means; bands show $\pm1$ SD across those means.
    Blue and orange denote $N_1$ and $N_2$ in prompt order. Requested geometry requires blue below zero and orange above zero; crossed geometry requires both opposite signs. Indices are zero-based.}
    \label{fig:geometry-sd35-t5-en}
\end{figure*}

\begin{figure*}[p]
    \centering
    \includegraphics[width=\textwidth,height=.83\textheight,keepaspectratio]{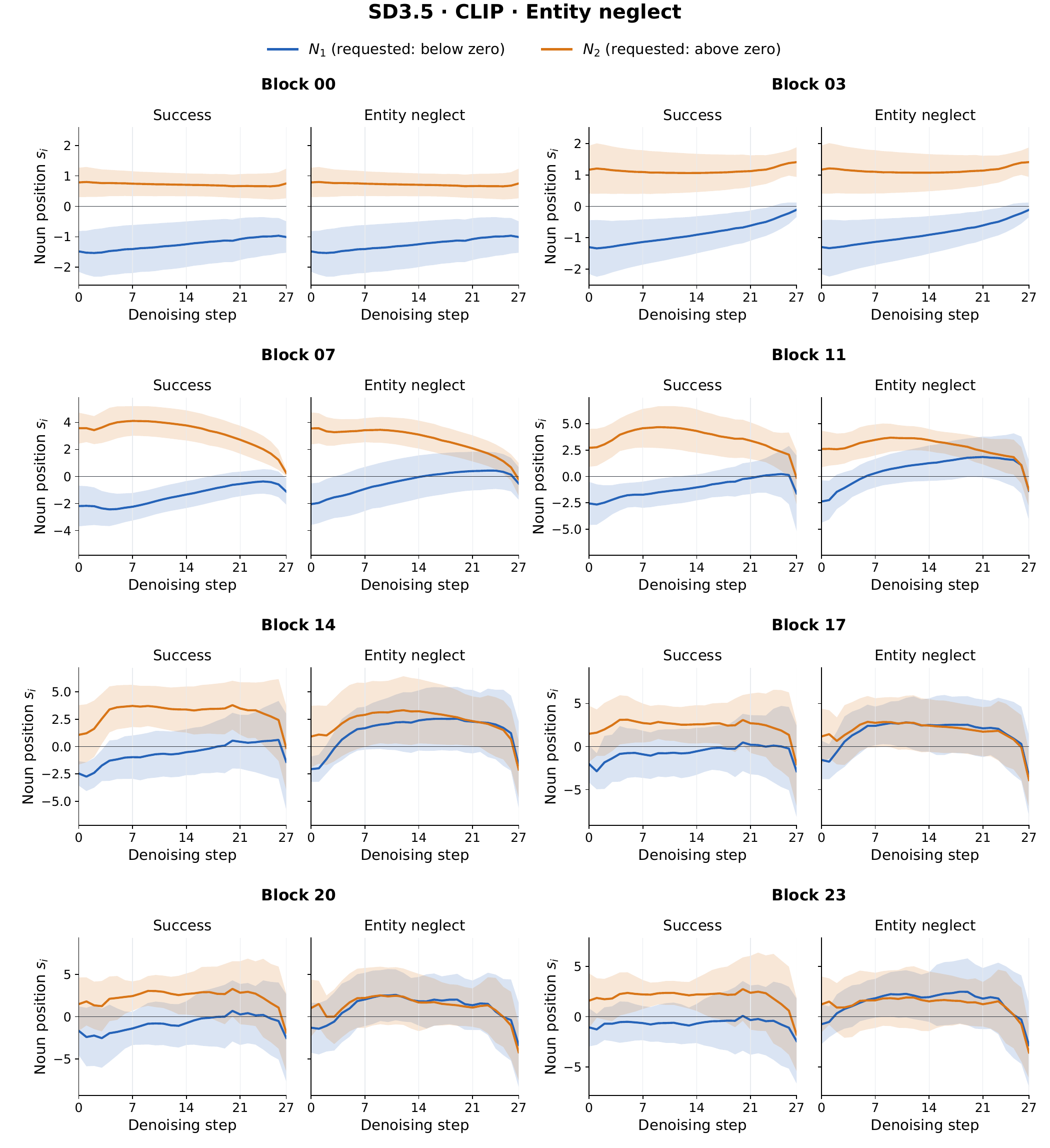}
    \caption{\textbf{SD3.5 CLIP: entity neglect.} 
    Lines are equally weighted means across prompt means; bands show $\pm1$ SD across those means.
    Blue and orange denote $N_1$ and $N_2$ in prompt order. Requested geometry requires blue below zero and orange above zero; crossed geometry requires both opposite signs. Indices are zero-based.}
    \label{fig:geometry-sd35-clip-en}
\end{figure*}

\begin{figure*}[p]
    \centering
    \includegraphics[width=\textwidth,height=.83\textheight,keepaspectratio]{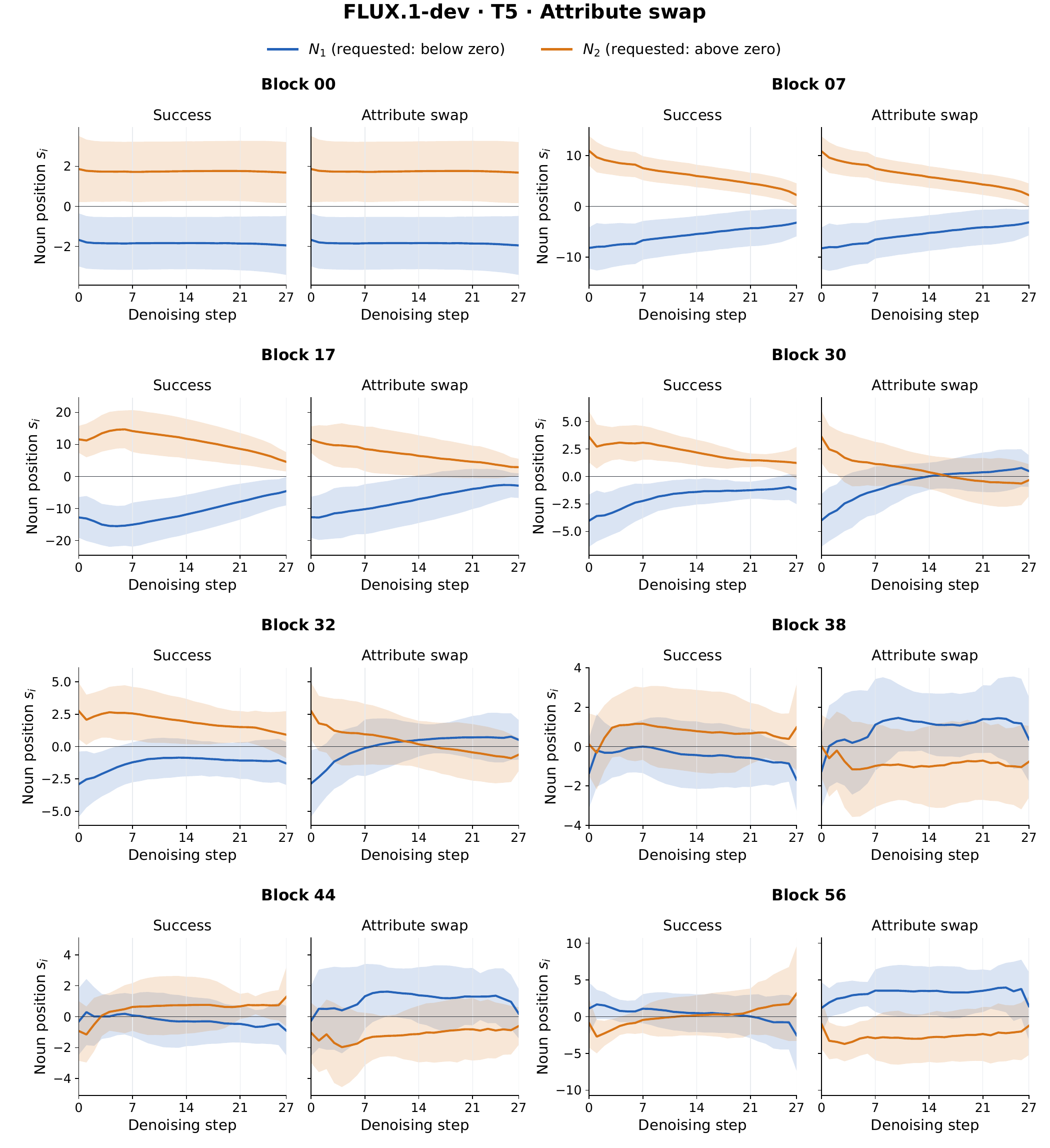}
    \caption{\textbf{FLUX.1-dev T5: attribute swap.}  Blocks 30 and 32 show temporal reversals in the failed means, whereas block 56 begins crossed in both outcome groups.
    Lines are equally weighted means across prompt means; bands show $\pm1$ SD across those means.
    Blue and orange denote $N_1$ and $N_2$ in prompt order. Requested geometry requires blue below zero and orange above zero; crossed geometry requires both opposite signs. Indices are zero-based.}
    \label{fig:geometry-flux-t5-swap}
\end{figure*}

\begin{figure*}[p]
    \centering
    \includegraphics[width=\textwidth,height=.83\textheight,keepaspectratio]{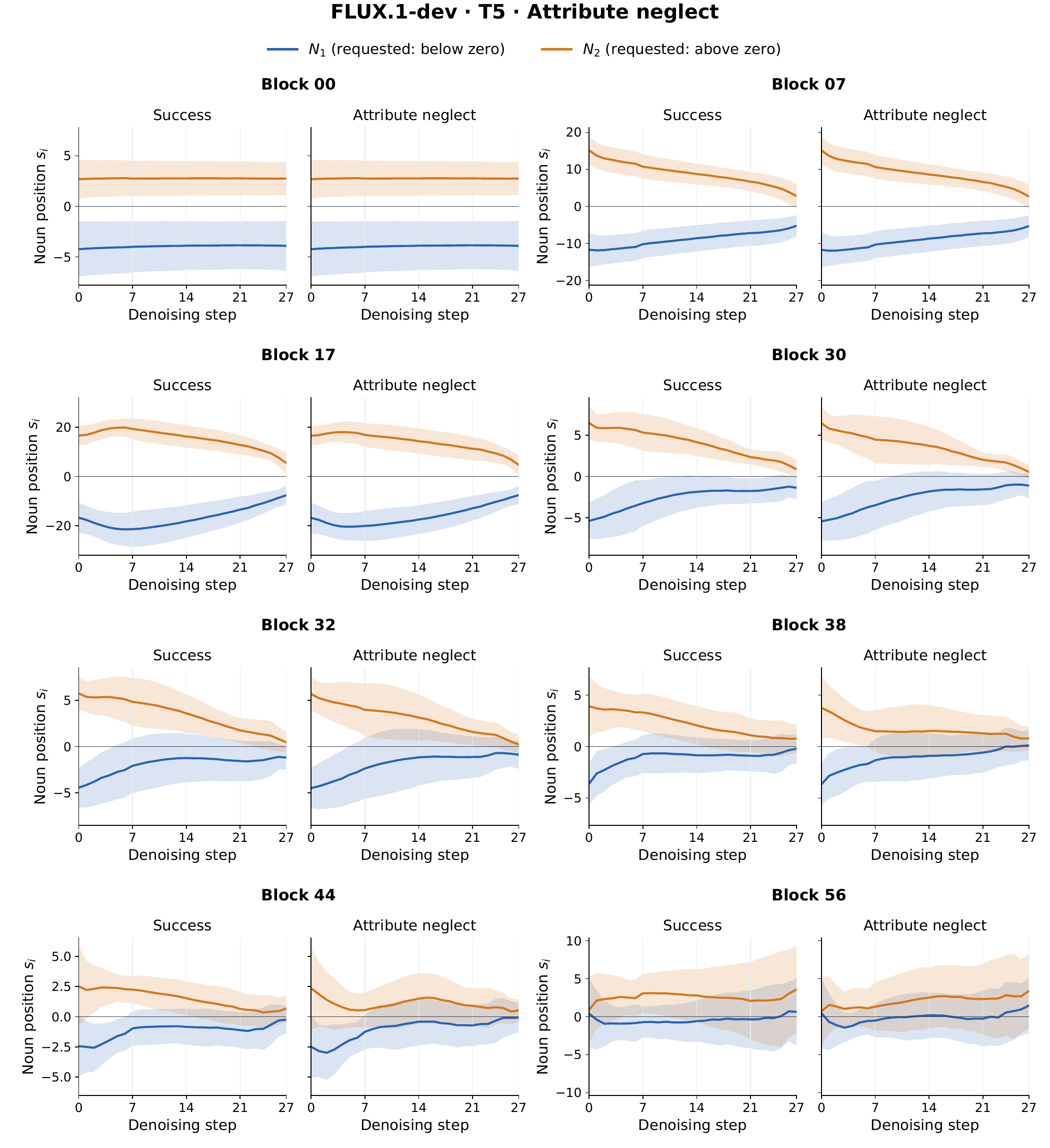}
    \caption{\textbf{FLUX.1-dev T5: attribute neglect.} 
    Lines are equally weighted means across prompt means; bands show $\pm1$ SD across those means.
    Blue and orange denote $N_1$ and $N_2$ in prompt order. Requested geometry requires blue below zero and orange above zero; crossed geometry requires both opposite signs. Indices are zero-based.}
    \label{fig:geometry-flux-t5-an}
\end{figure*}

\begin{figure*}[p]
    \centering
    \includegraphics[width=\textwidth,height=.83\textheight,keepaspectratio]{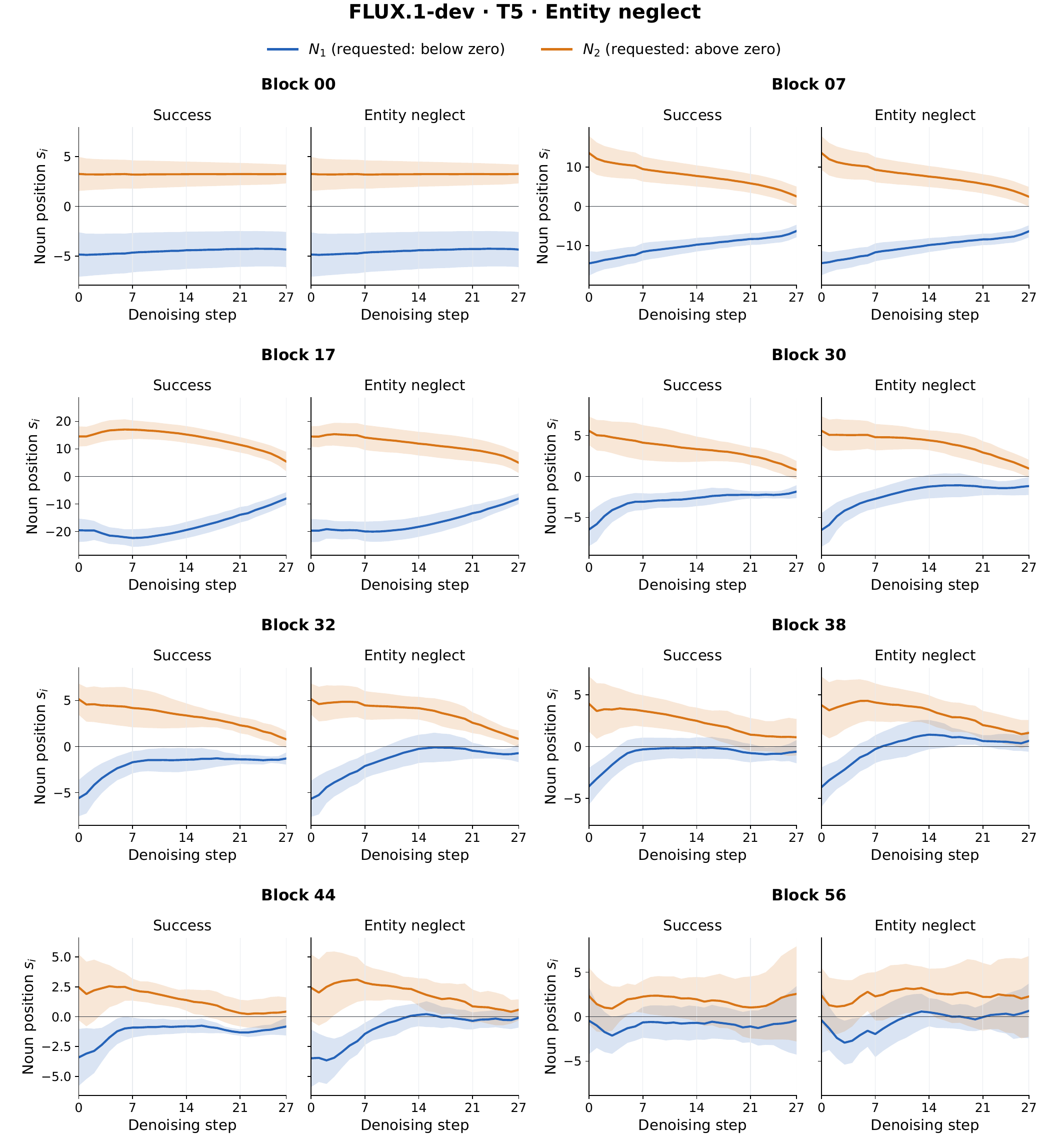}
    \caption{\textbf{FLUX.1-dev T5: entity neglect.} 
    Lines are equally weighted means across prompt means; bands show $\pm1$ SD across those means.
    Blue and orange denote $N_1$ and $N_2$ in prompt order. Requested geometry requires blue below zero and orange above zero; crossed geometry requires both opposite signs. Indices are zero-based.}
    \label{fig:geometry-flux-t5-en}
\end{figure*}


\subsection{Compositional Support and Its Temporal Behaviour}
\label{app:composition-metrics}

The assignment geometry in \cref{app:assignment-geometry} describes
whether the nouns occupy their requested or exchanged attribute sides.
However, a failure need not involve a complete exchange. An attribute
may lose support while the objects remain distinguishable, or a noun
may contribute less distinct information without moving toward the
other attribute. We therefore examine four complementary measurements:
attribute association, noun capacity, attribute agreement, and
attribute--noun correspondence. The first two follow individual
constituents; the latter two examine attribute agreement and relative
pairing preference.

\vspace{\baselineskip}
\noindent
\textbf{What the measurements use.}
We use the four constituent representations
$\mathcal{C}=\{A_1,N_1,A_2,N_2\}$, obtained by averaging the recorded
attention-input representations over each constituent's tokens.
We apply the model's fixed query, key, and value projections, including
its query--key normalization. For clarity, the definitions below omit
the block and text-stream indices and we follow the numerical conventions defined in
the main paper.

For head $h$, let $\omega_h(X,Y)$ denote the softmax weight from
constituent query $X$ to constituent key $Y$. It is computed from
$q_{h,X}^{\top}k_{h,Y}/\sqrt{d_h}$, normalized over the four keys in
$\mathcal{C}$, where $d_h$ is the head dimension. These weights describe
a small proxy built from the four mean constituent representations.
They do not reconstruct the full attention matrix over text tokens
and image positions. Attribute support and noun capacity use this
proxy; agreement and correspondence compare directions in the projected
representations directly.

\vspace{\baselineskip}
\noindent
\textbf{Temporal comparisons.}
For support and capacity, each measurement is shown in two adjacent
panels: the affected constituent on the left and the preserved
constituent on the right. Each panel compares successful and failed
generations. This separates two questions: whether the affected
constituent behaves differently between outcomes, and whether the
preserved constituent shows a similar change.

Where present, the top pair of panels shows the reference
measurement, followed by six individual-block comparisons.
Companion figures apply the same metric to the other model.
Assignment loss and correspondence retain one panel per block.
The displayed blocks span different depths and include locations
identified during exploratory analysis, alongside neighbouring or
contrasting examples. We first describe these temporal patterns,
then specify detector rules in \cref{app:measurement-choices}.

\subsubsection{Attribute Association}
\label{app:attribute-association}

For each requested pair $(A_i,N_i)$, we compare the noun query's weight
on its requested attribute with its weight on itself:
\begin{equation}
    f_{h,i}(t)
    =
    \omega_h(N_i,A_i;t)
    -
    \omega_h(N_i,N_i;t).
    \label{eq:app-attribute-support}
\end{equation}
For ``a yellow strawberry and a red banana,'' this asks whether the
strawberry query gives more weight to yellow than to strawberry itself.
Positive values favour the requested attribute over this self-match;
negative values favour the self-match. The comparison provides a
reference for attribute support, rather than treating self-attention
as an error in itself. To follow initially supportive heads, we select those with
$f_{h,i}(0)>0$ and keep this head set fixed during denoising, separately
for each noun, block, and query--key route. We then average their
support at subsequent steps. The positive starting value is therefore
a consequence of head selection. The question is whether this support
is maintained differently in successful and failed generations.


\vspace{\baselineskip}
\noindent
\textbf{Temporal behaviour in SD3.5.} For SD3.5, we compute attribute support using
four query--key routes: T5--T5, T5--CLIP,
CLIP--T5, and CLIP--CLIP, where the first
and second terms denote the query and key
token groups, respectively.
\cref{fig:b3-sd35-support} first shows the pooled measurement (averaged across blocks~1--22) in
the top pair of panels. In the affected-pair panel, support declines
earlier in attribute-neglect failures than in successful generations.
At step~7, the respective means are approximately $-0.09$ and $+0.09$.
In the preserved-pair panel, both outcome means remain positive
at this step. The difference is therefore concentrated in the pair
whose attribute is incorrect in the final image, consistent with
a selective weakening of its requested attribute association.

The individual blocks show different behaviours. Block~3 provides
little outcome separation, while block~7 also develops negative
support in successful controls. Blocks~11, 14, 20, and~22 show an
earlier decline for the affected pair in failures, with different
magnitudes and crossing times. Successful controls also become
negative later, so the useful distinction concerns when support is
lost. The figure therefore shows both a selective early decline
and variation across the blocks contributing to the average.

\begin{figure*}[p]
    \centering
    \includegraphics[
        width=\textwidth,
        height=0.80\textheight,
        keepaspectratio
    ]{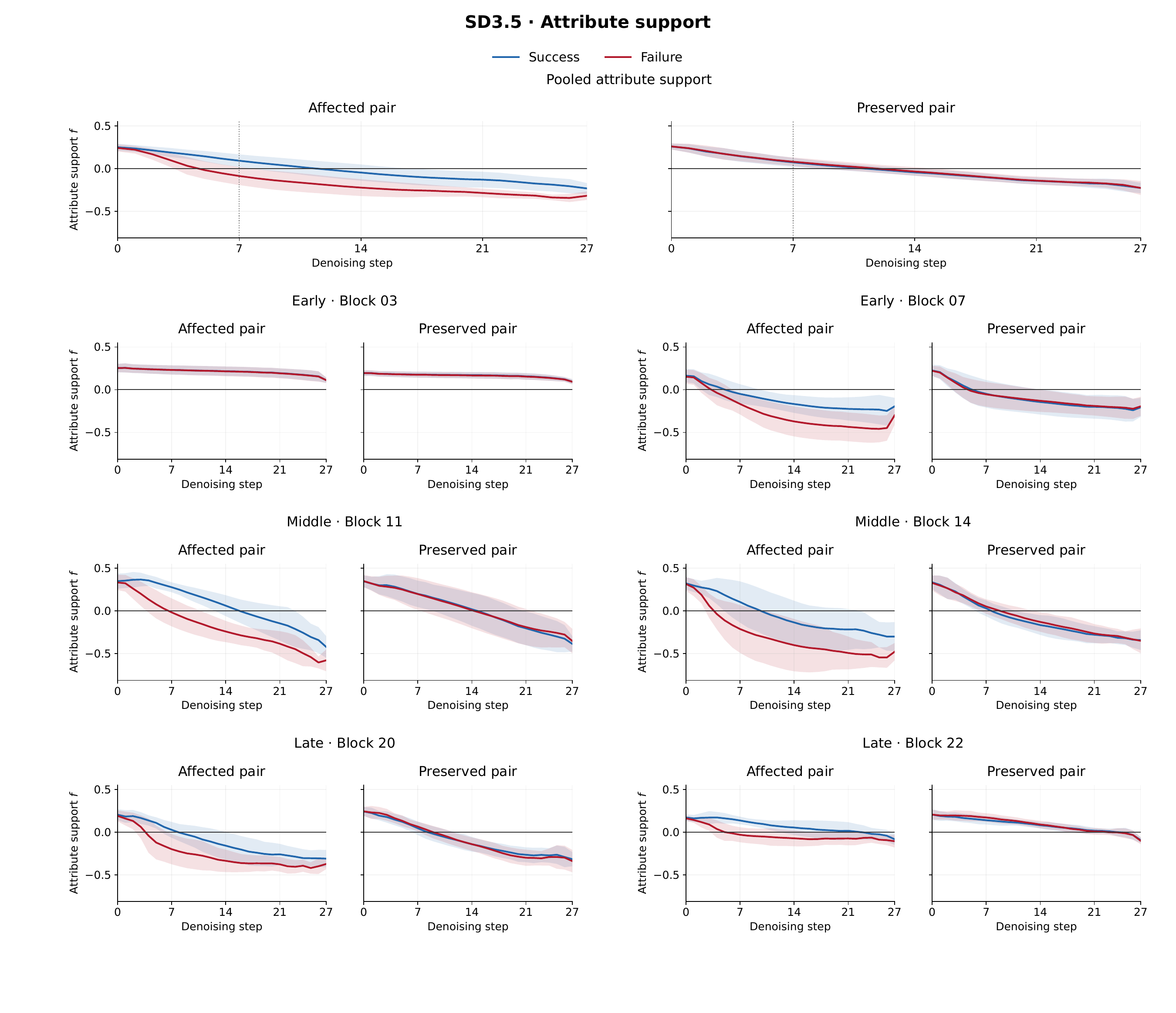}
    \caption{
    \textbf{Temporal attribute support in SD3.5.}
    We compare attribute-neglect failures with successful seeds of the same prompt.
    The upper panel shows support
    averaged across blocks~1--22 and the four query--key routes
    formed by T5 and CLIP. The remaining panels show individual
    blocks, retaining the same four-route average.
    Positive support favours the requested attribute over the
    noun self-match in the four-constituent proxy; negative support
    favours the self-match.
    Affected and preserved roles are determined from the failed
    images and followed in the corresponding successful controls.
    Lines show means across equally weighted prompts; shaded bands
    show one standard deviation across prompt means.
    The dotted line marks the decision step~7.
    }
    \label{fig:b3-sd35-support}
\end{figure*}

\vspace{\baselineskip}
\noindent
\textbf{Comparison in FLUX.}
\cref{fig:b3-flux-support} applies the same support definition to FLUX's
T5 representations. At blocks~7 and~14, corresponding roles behave
almost identically in successful and failed generations. In particular,
the affected--preserved difference at block~14 also appears in
successful controls and therefore does not, by itself, identify failure. Later blocks show some outcome-dependent behaviour. At block~36,
the affected-pair mean becomes negative earlier in failures, whereas
at block~43 both outcomes become negative despite a larger decline
in failures. Across these displayed locations, negative support alone does not
consistently distinguish the affected pair in failures from its
successful controls. Given the less consistent separation observed at
these locations, we do not include this measurement
in the FLUX detector.

\begin{figure*}[p]
    \centering
    \includegraphics[
        width=\textwidth,
        height=0.80\textheight,
        keepaspectratio
    ]{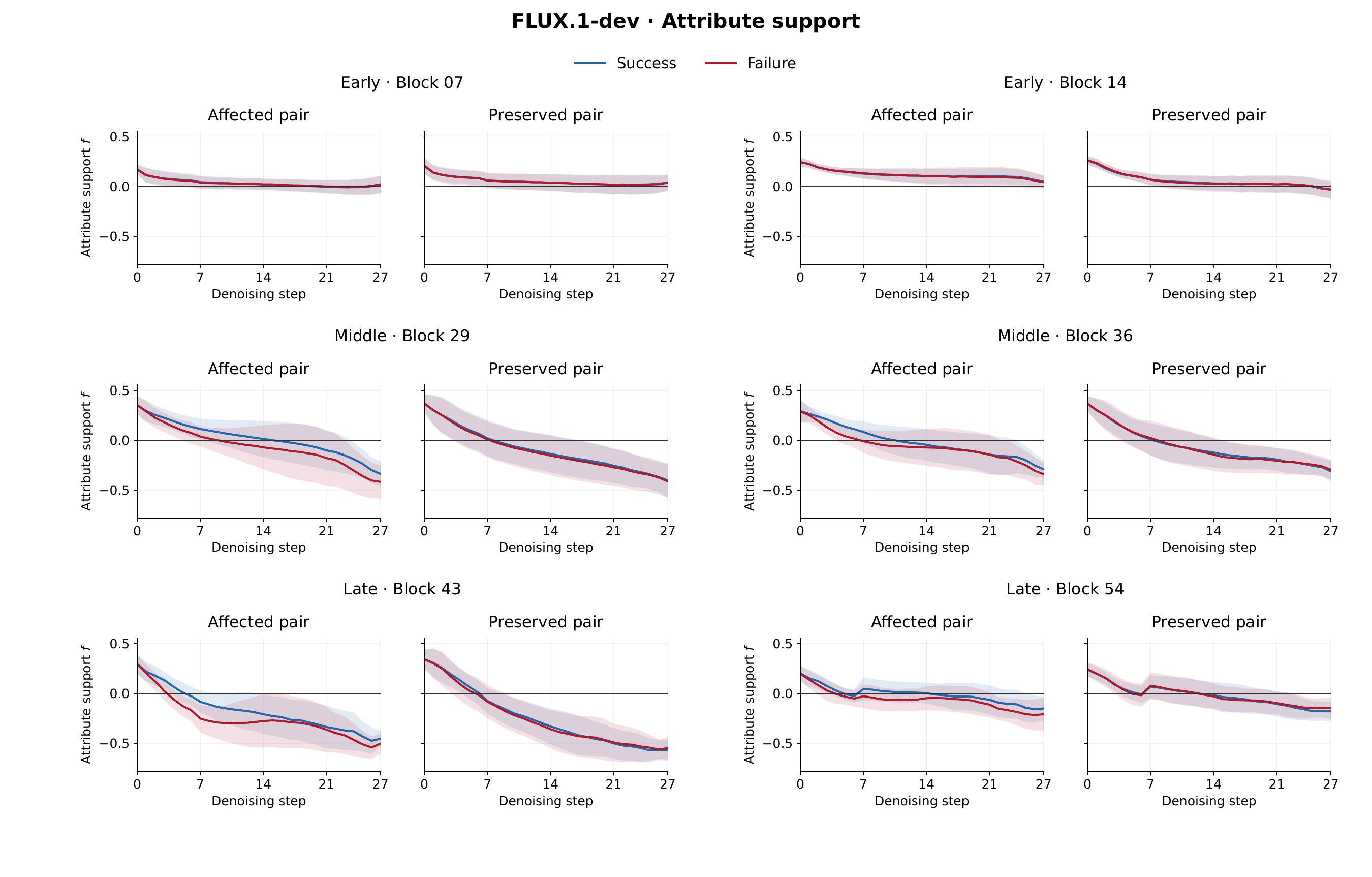}
    \caption{
    \textbf{Temporal attribute support in FLUX.1-dev.}
    We compare attribute-neglect failures with succesfull seeds of the same prompt.
    Each panel evaluates attribute support using FLUX's T5
    representations at one block: 7, 14, 29, 36, 43, or~54.
    Positive support favours the requested attribute over the
    noun self-match in the four-constituent proxy; negative support
    favours the self-match.
    Affected and preserved roles are determined from the failed
    images and followed in the corresponding successful controls.
    Lines show means across equally weighted prompts; shaded
    bands show one standard deviation across prompt means.
    }
    \label{fig:b3-flux-support}
\end{figure*}

\subsubsection{Noun Capacity}
\label{app:noun-capacity}

Attribute association alone does not establish that both objects remain
represented. For example, strawberry may retain some association with
yellow while its contribution becomes difficult to distinguish from
the other constituents. We therefore combine two checks.

The first is \emph{accessibility}, $\kappa_{h,i}$. For each of the two
noun queries, we normalize its scores over the two noun keys only.
We take the larger weight assigned to $N_i$ across these queries.
A value above $0.5$ means that at least one noun query favours $N_i$
over the competing noun.

The second is \emph{distinct contribution}, $\rho_{h,i}$. For each
attribute query, we calculate how much the proxy attention output
changes when a constituent's key and value are removed and the
remaining weights are renormalized. Let $e_h(X,Y)$ be the Euclidean
size of this change for query $X$ after removing constituent $Y$,
measured after the head's fixed image-output projection.
We compare the removal effect of $N_i$ with the average removal
effect of the other three constituents:
\begin{align}
    \rho_{h,i}
    &=
    \max_{X\in\{A_1,A_2\}}
    \frac{e_h(X,N_i)}
    {e_h(X,N_i)
     +\frac{1}{3}\sum_{Y\in\mathcal{C}\setminus\{N_i\}}e_h(X,Y)},
    \label{eq:app-noun-contribution}\\
    c_{h,i}
    &= \min\{\kappa_{h,i},\rho_{h,i}\}.
    \label{eq:app-noun-capacity}
\end{align}
Thus, a noun has high capacity only when it is both accessible and
makes a distinct contribution. Taking the minimum prevents a strong
value in one check from compensating for a weak value in the other.
These removal calculations take place inside the proxy; they do not
remove tokens from a generated trajectory.
Capacity lies between zero and one. Its relative comparison point
is $0.5$, not zero, and it is not a probability that the object will
appear correctly. Because either attribute query can supply the
contribution evidence, capacity also does not establish that the noun
is associated with its \emph{requested} attribute.

\vspace{\baselineskip}
\noindent
\textbf{Temporal change in noun capacity.}
We compare each head's capacity with its value at step~0,
using temporal weights when combining heads:
\begin{align}
    w_{h,i}(t)
    &=
    \sum_{u=1}^{t}
    \bigl[c_{h,i}(u)-c_{h,i}(u-1)\bigr]^2,
    \label{eq:app-capacity-weights}\\
    L_{\mathrm{cap},i}(t)
    &=
    \frac{\sum_h w_{h,i}(t)
          \bigl[c_{h,i}(0)-c_{h,i}(t)\bigr]}
         {\sum_h w_{h,i}(t)}.
    \label{eq:app-capacity-loss}
\end{align}
When no head changes, the loss is set to zero.
The rationale is to pay more attention to heads whose noun support
actually changes during these early steps. The squared changes
measure the amount of change; its direction is determined separately
by the initial-minus-current difference. Positive loss means a net decline from the starting capacity;
negative loss means a net increase. 

\vspace{\baselineskip}
\noindent
\textbf{Temporal behaviour in SD3.5.}
\cref{fig:b3-sd35-capacity-t5,fig:b3-sd35-capacity-clip}
show noun-capacity loss separately for T5 and CLIP, with block~7
in the top pair of panels. In the affected-noun panel, failures
develop positive mean loss during early denoising, while the
corresponding successful generations have negative mean loss
at step~9. In the preserved-noun panel, both outcome means are
negative at this step. Thus, the affected noun loses capacity
relative to its starting value in failures, while the preserved
noun and the corresponding nouns in successful generations
increase their capacity on average. The shaded bands show
variation across prompts.
Blocks~6 and~8 examine the neighbours of block~7;
blocks~3, 13, 20, and~22 provide comparisons across depth.
A similar early separation appears at T5 block~8, whereas later
blocks often show positive loss in successful controls as well.
The distinction is therefore concentrated in an early interval
and depends on the measurement block.

\begin{figure*}[p]
    \centering
    \includegraphics[
        width=\textwidth,
        height=0.80\textheight,
        keepaspectratio
    ]{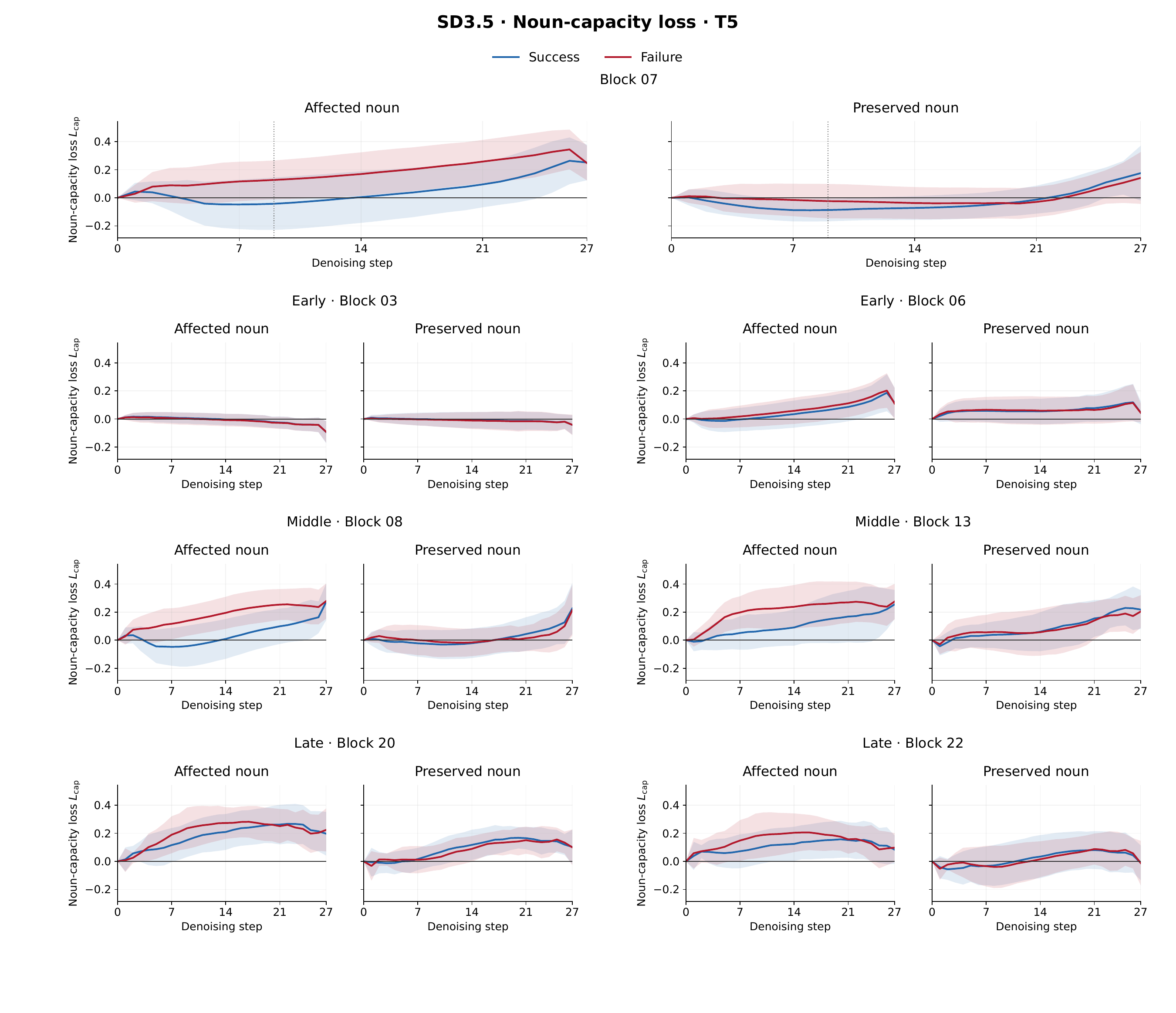}
    \caption{
    \textbf{Temporal noun-capacity loss in SD3.5: T5.}
    We compare entity-neglect failures with successful seeds of the same prompt.
    The upper panel shows block~7; the remaining panels show
    blocks~3, 6, 8, 13, 20, and~22.
    Positive loss indicates declining capacity relative to step~0;
    negative loss indicates increasing capacity.
    Affected and preserved roles are determined from the failed
    images and followed in the corresponding successful controls.
    Lines show means across equally weighted prompts; shaded
    bands show one standard deviation across prompt means.
    The dotted line marks step~9 in the upper panel.
    }
    \label{fig:b3-sd35-capacity-t5}
\end{figure*}

\begin{figure*}[p]
    \centering
    \includegraphics[
        width=\textwidth,
        height=0.80\textheight,
        keepaspectratio
    ]{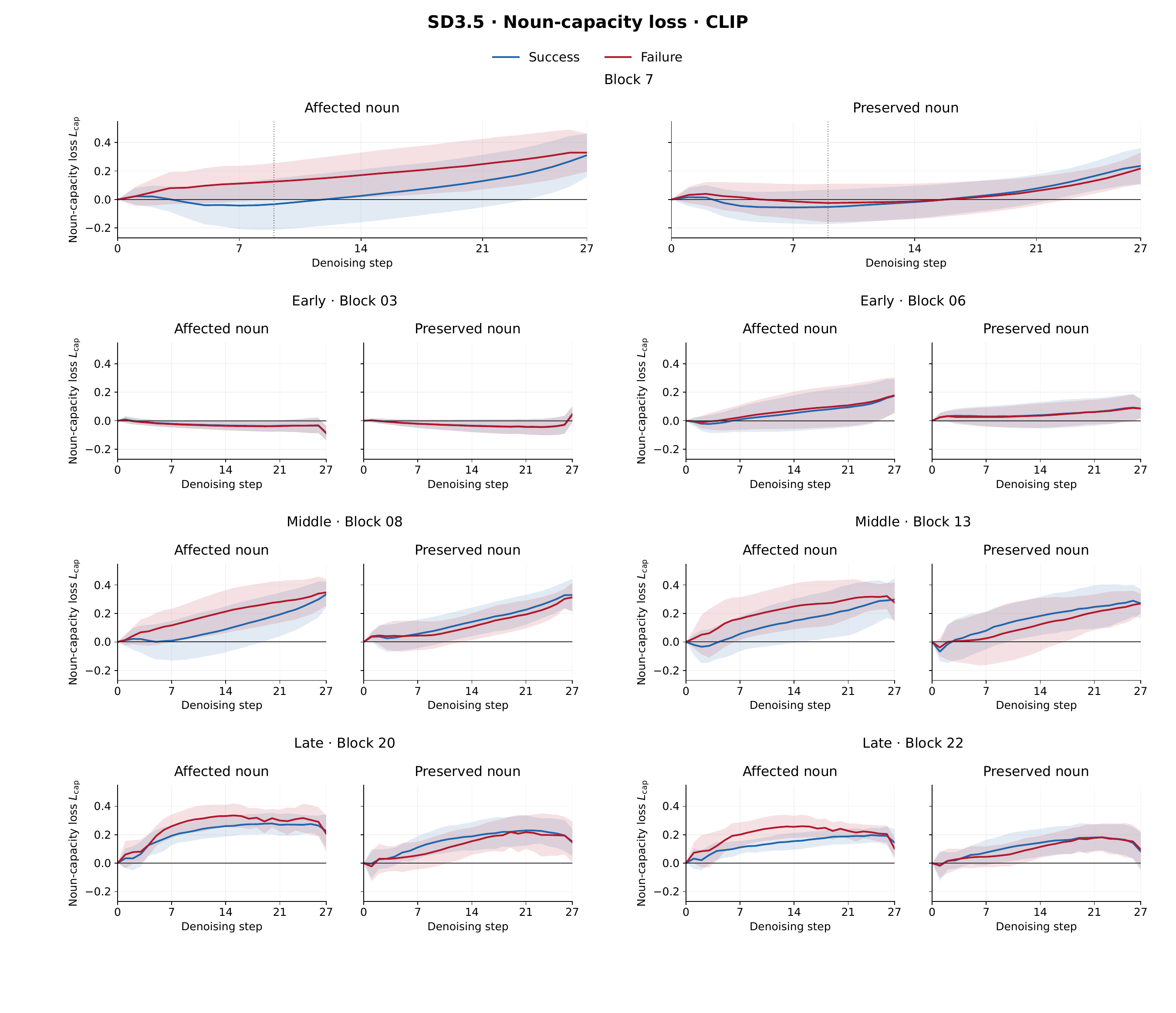}
    \caption{
    \textbf{Temporal noun-capacity loss in SD3.5: CLIP.}
    We compare entity-neglect failures with successful seeds of the same prompt.
    The upper panel shows block~7; the remaining panels show
    blocks~3, 6, 8, 13, 20, and~22.
    Positive loss indicates declining capacity relative to step~0;
    negative loss indicates increasing capacity.
    Lines show means across equally weighted prompts; shaded
    bands show one standard deviation across prompt means.
    The dotted line marks step~9 in the upper panel.
    }
    \label{fig:b3-sd35-capacity-clip}
\end{figure*}


\vspace{\baselineskip}
\noindent
\textbf{Comparison in FLUX.}
\cref{fig:b3-flux-capacity} shows a related pattern at block~14:
the affected-noun mean becomes positive in failures, while the same
noun in successful generations remains near or below zero. The
preserved noun has negative mean loss in both outcomes, although
the shaded regions indicate substantial variation across prompts. The pattern is less specific at other locations. At block~17,
both affected-noun curves become positive; at block~30, the
affected--preserved difference also appears in successful generations.
The six displayed blocks include the early region around blocks~14
and~17, followed by middle and later comparisons. The relevant evidence is a difference between outcomes for the
same noun. These observations motivate the capacity additions
evaluated in \cref{app:measurement-choices}.

\begin{figure*}[p]
    \centering
    \includegraphics[
        width=\textwidth,
        height=0.80\textheight,
        keepaspectratio
    ]{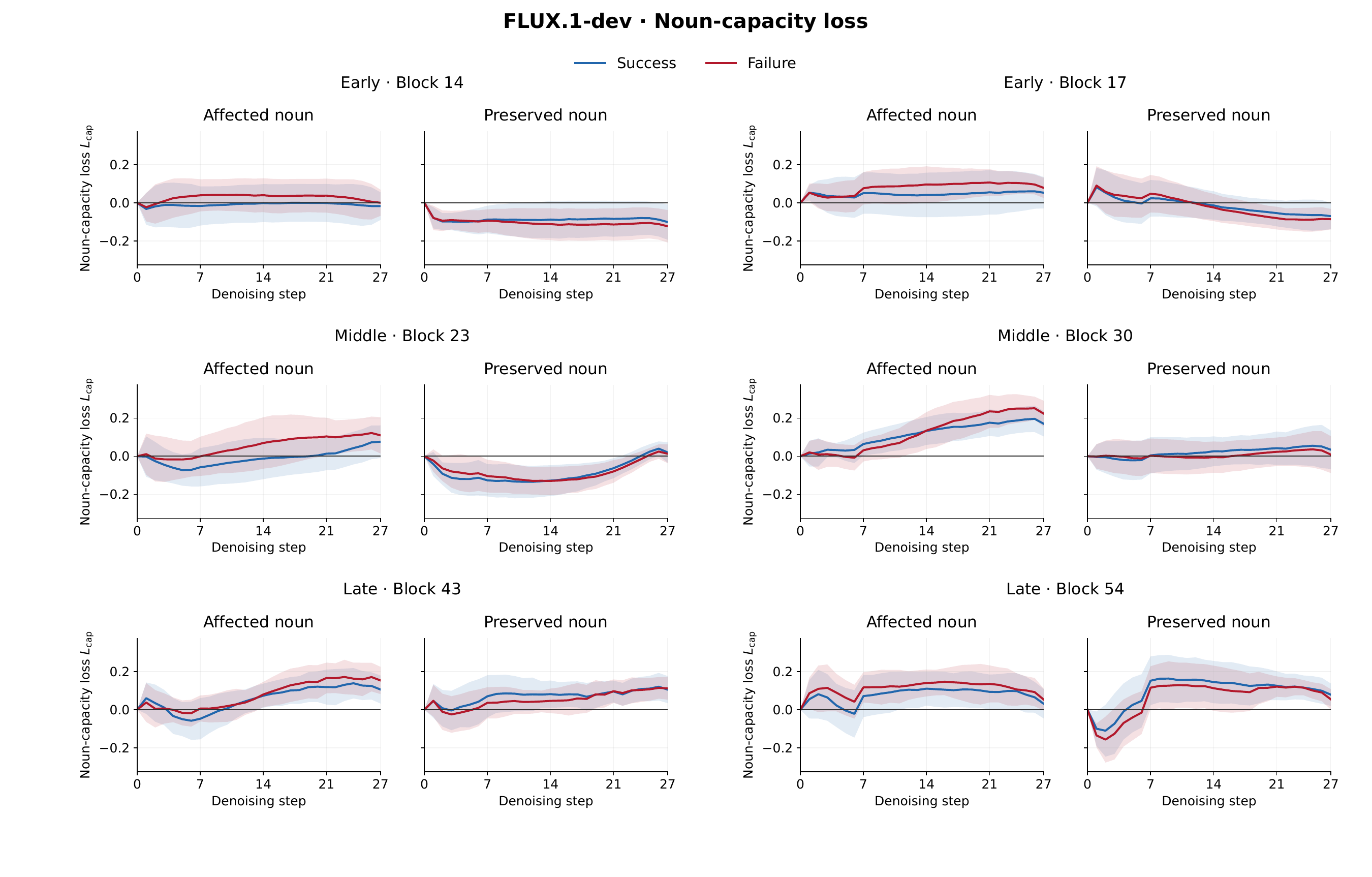}
    \caption{
    \textbf{Temporal noun-capacity loss in FLUX.1-dev.}
    We compare entity-neglect failures with successful seeds of the same prompt.
    The panels show blocks~14, 17, 23, 30, 43, and~54.
    Positive loss indicates declining capacity relative to step~0;
    negative loss indicates increasing capacity.
    Affected and preserved roles are determined from the failed
    images and followed in the corresponding successful controls.
    Lines show means across equally weighted prompts; shaded
    bands show one standard deviation across prompt means.
    }
    \label{fig:b3-flux-capacity}
\end{figure*}

\subsubsection{Attribute Agreement and Assignment Loss}
\label{app:attribute-agreement}

Before asking which noun receives an attribute, we examine whether
the two attribute representations retain a consistent relationship
in the query and key projections. For yellow and red, we compare
the direction separating their queries with the direction separating
their keys:
\begin{equation}
    a_h(t)
    =
    \cos\!\left(
        q_{h,A_1}(t)-q_{h,A_2}(t),\,
        k_{h,A_1}(t)-k_{h,A_2}(t)
    \right).
    \label{eq:app-attribute-agreement}
\end{equation}

The sign has a simple interpretation. Before normalization,
the numerator compares the combined yellow-to-yellow and
red-to-red scores with the yellow-to-red and red-to-yellow scores.
Positive agreement favours matching the attribute identities;
negative agreement favours exchanging them in this query--key
comparison. The cosine measures agreement between directions,
rather than the magnitude of the attribute separation.


\vspace{\baselineskip}
\noindent
\textbf{Following agreement over time.}
We select heads with $a_h(r)>0$, where $r=0$ denotes the initial denoising step,
and keep this set fixed. This follows the same initially agreeing
heads throughout denoising, without changing the head set as
their values evolve. Let $\bar a_r(t)$ denote their mean agreement.
We define
\begin{equation}
    L_{\mathrm{assign}}(t;r)
    =
    \bar a_r(r)-\bar a_r(t).
    \label{eq:app-assignment-loss}
\end{equation}

The plotted quantity is this change, which we call
\emph{assignment loss}. It is zero at the initial step.
Positive values indicate weaker agreement than at the reference;
negative values indicate stronger agreement.



\vspace{\baselineskip}
\noindent
\textbf{Temporal behaviour in FLUX.}
\cref{fig:b3-flux-assignment} shows block~39 in the upper panel
and six other block comparisons. During early denoising,
the attribute-neglect failure mean becomes positive while the
success mean becomes negative. At step 6, the two outcome means have opposite signs,
indicating weaker agreement in failed generations
and stronger agreement in successful controls
relative to their respective initial values. Relative to their own early
reference, failures therefore lose agreement while successful
controls gain it.
The separation is concentrated in an early interval: the failure
mean later returns below zero. The lower panels compare early
blocks~7 and~14, middle blocks~23 and~30, and later blocks~42 and~45.
Blocks~42 and~45 show similar early behaviour to block~39, while
block~7 provides little separation and block~23 keeps both means
negative. The pattern therefore appears across several later blocks.

\begin{figure*}[p]
    \centering
    \includegraphics[
        width=\textwidth,
        height=0.80\textheight,
        keepaspectratio
    ]{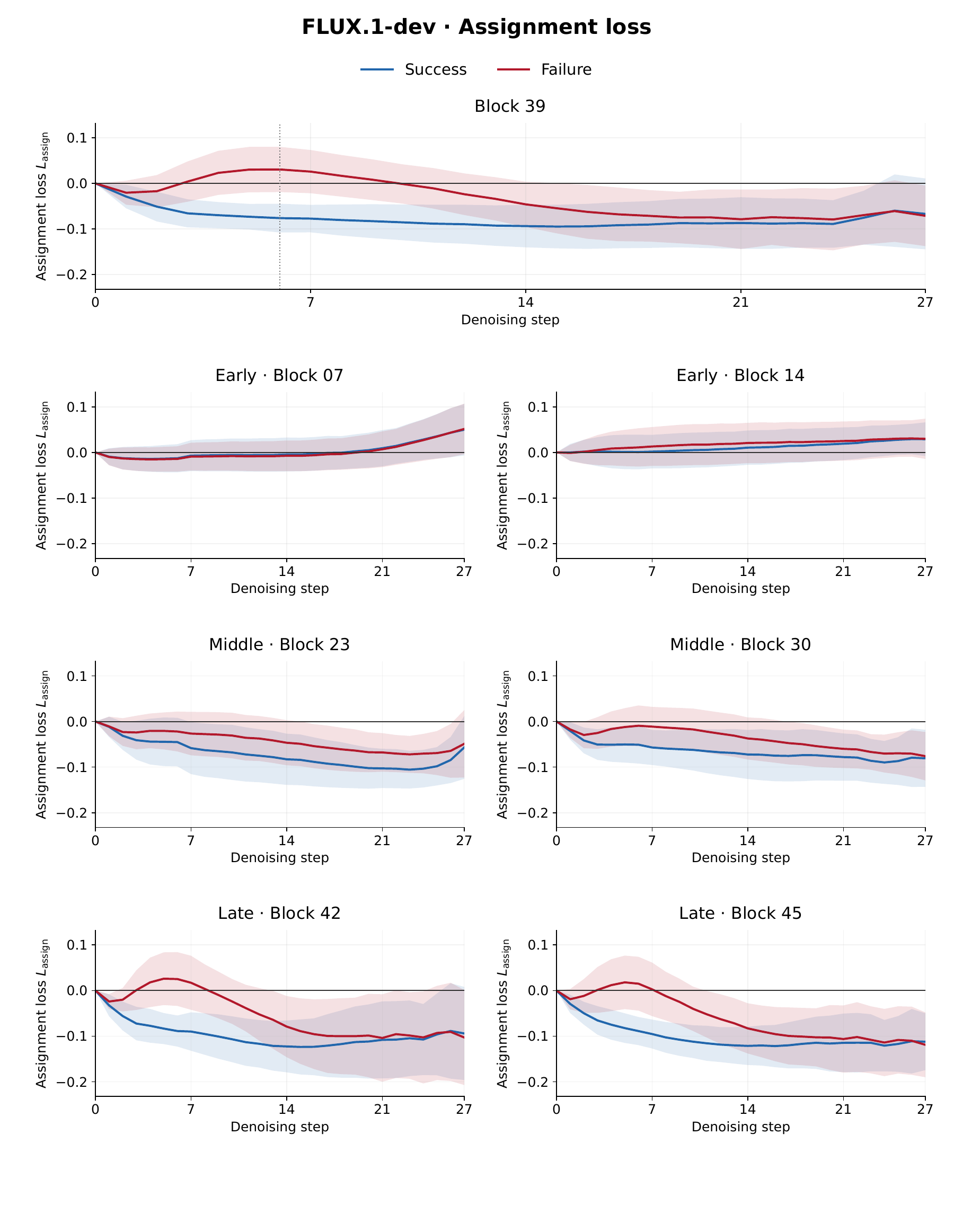}
    \caption{
    \textbf{Temporal assignment loss in FLUX.1-dev.}
    We compare attribute-neglect failures with successful seeds of the same prompt.
    The upper panel shows block~39; the remaining panels show
    blocks~7, 14, 23, 30, 42, and~45.
    Assignment loss measures their mean agreement at step~0
    minus their mean agreement at each subsequent step.
    Positive loss indicates weaker agreement relative to the
    reference; negative loss indicates stronger agreement.
    A positive loss does not require the underlying agreement
    to become negative or establish an attribute--noun swap.
    Lines show means across equally weighted prompts; shaded
    bands show one standard deviation across prompt means.
    The dotted line marks step~6 in the upper panel.
    }
    \label{fig:b3-flux-assignment}
\end{figure*}

\vspace{\baselineskip}
\noindent
\textbf{Comparison in SD3.5.}
\cref{fig:b3-sd35-assignment-t5,fig:b3-sd35-assignment-clip}
apply the same definition separately
to T5 and CLIP. At blocks~7 and~11, failures generally have higher
loss than successes, but both means remain negative during the
early comparison. A difference between outcomes therefore need
not produce separation at zero. Other locations show a more useful sign distinction. T5 block~15
has an early positive failure mean and a negative success mean,
and block~21 shows this pattern in both streams. We include
block~16 alongside block~15 to examine neighbouring behaviour,
and use the same six blocks for both streams. Nevertheless, the analysis shows that this metric does not distinguish successful and failed generations as clearly as it does in FLUX.

\begin{figure*}[p]
    \centering
    \includegraphics[
        width=\textwidth,
        height=0.80\textheight,
        keepaspectratio
    ]{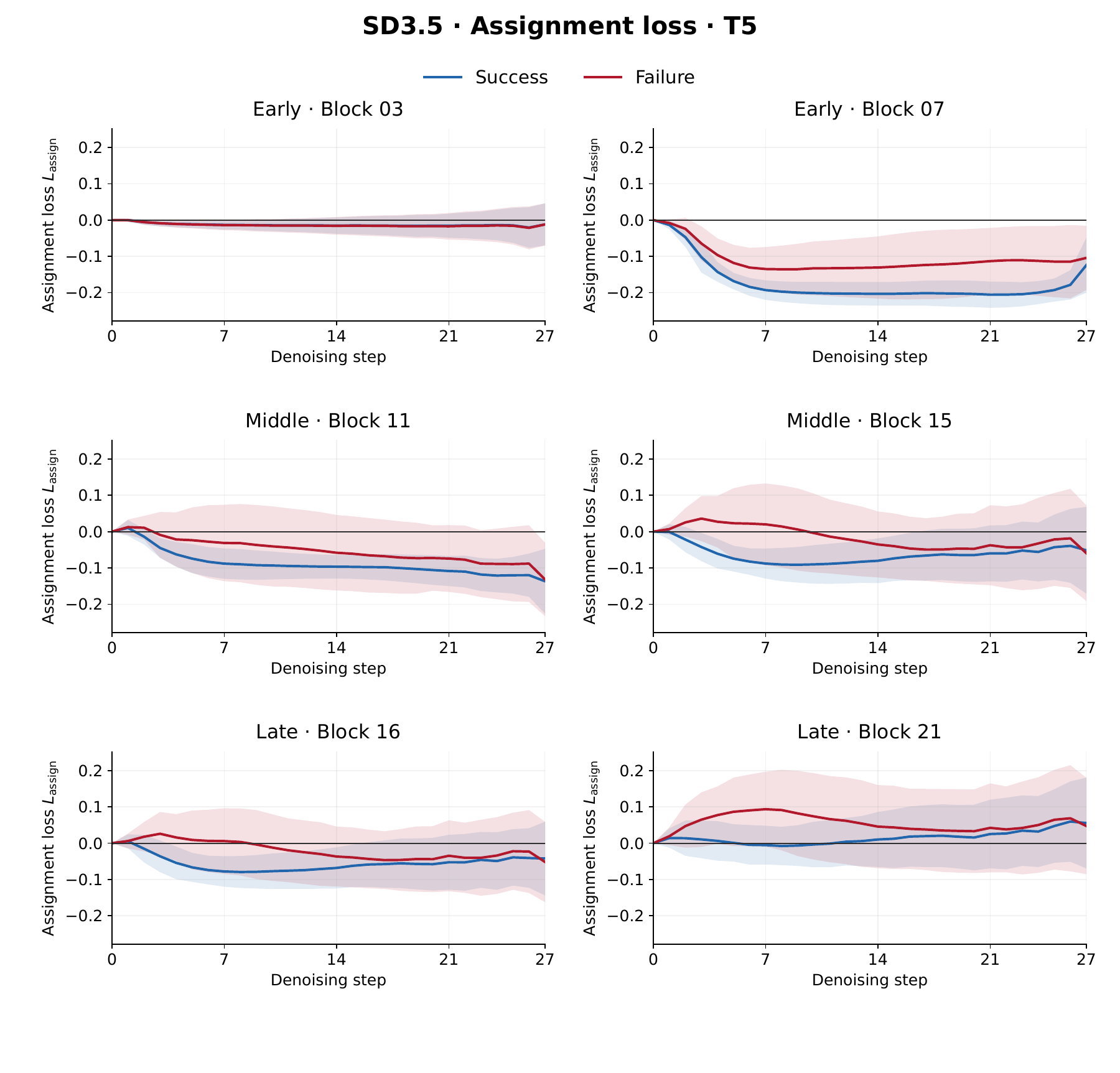}
    \caption{
    \textbf{Temporal assignment loss in SD3.5: T5.}
    We compare attribute-neglect failures with successful seeds
    of the same prompts.
    The panels show blocks~3, 7, 11, 15, 16, and~21.
    Assignment loss measures their mean agreement at step~0
    minus their mean agreement at each subsequent step.
    Positive loss indicates weaker agreement relative to the
    reference; negative loss indicates stronger agreement.
    A positive loss does not require the underlying agreement
    to become negative or establish an attribute--noun swap.
    Lines show means across equally weighted prompts; shaded
    bands show one standard deviation across prompt means.
    }
    \label{fig:b3-sd35-assignment-t5}
\end{figure*}

\begin{figure*}[p]
    \centering
    \includegraphics[
        width=\textwidth,
        height=0.80\textheight,
        keepaspectratio
    ]{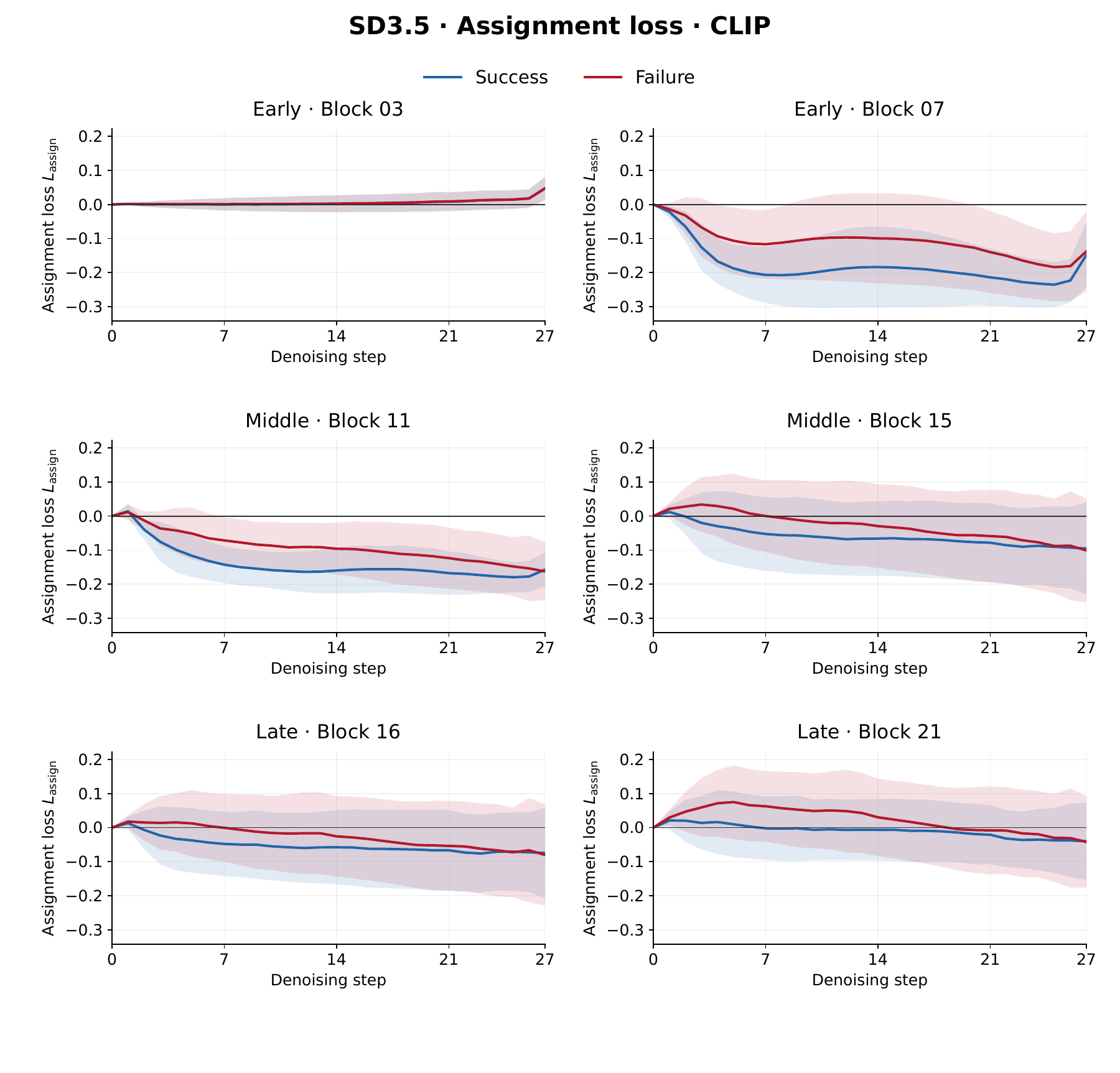}
    \caption{
    \textbf{Temporal assignment loss in SD3.5: CLIP.}
    We compare attribute-neglect failures with successful seeds
    of the same prompts.
    The panels show blocks~3, 7, 11, 15, 16, and~21.
    Positive assignment loss indicates weaker mean agreement
    than at step~0; negative loss indicates stronger agreement.
    This measures a change in attribute agreement, rather than
    a reversal of the attribute--noun pairing.
    Lines show means across equally weighted prompts; shaded
    bands show one standard deviation across prompt means.
    }
    \label{fig:b3-sd35-assignment-clip}
\end{figure*}


\subsubsection{Attribute--Noun Correspondence}
\label{app:attribute-noun-correspondence}

Assignment loss does not identify which noun an attribute favours.
To examine the pairing itself, we compare the attribute-query
difference with the noun-key difference:
\begin{equation}
    b_h(t)
    =
    \cos\!\left(
        q_{h,A_1}(t)-q_{h,A_2}(t),\,
        k_{h,N_1}(t)-k_{h,N_2}(t)
    \right).
    \label{eq:app-attribute-noun-correspondence}
\end{equation}

For ``a yellow strawberry and a red banana,'' the numerator
compares the combined yellow--strawberry and red--banana scores
with the yellow--banana and red--strawberry scores.
Positive correspondence favours the requested pairing;
negative correspondence favours the exchanged pairing.
Zero indicates no preference between their summed scores.
We average $b_h(t)$ equally over all heads and denote the result
by $\bar b(t)$. Unlike assignment loss, the plotted correspondence
is not a difference from a reference value. A positive-to-negative
change in $\bar b(t)$ therefore crosses the boundary between
the requested and exchanged pairing preferences. An initially negative value indicates an already exchanged preference.
Remaining negative does not constitute a requested-to-exchanged
reversal.

\vspace{\baselineskip}
\noindent
\textbf{Temporal behaviour in FLUX.}
\cref{fig:b3-flux-correspondence} shows correspondence trajectories,
with block~44 in the upper panel.
At block~44, both outcome means start positive. The swap-failure
mean becomes negative early, while the success mean remains
positive. This illustrates a change in relative pairing preference
at the level of the mean curves.
Blocks~7 and~14 show little outcome separation. At block~30,
the failure mean crosses zero later, whereas blocks~39 and~43
show earlier reversals similar to block~44. The displayed blocks
compare two early and two middle locations with later alternatives,
including the immediate predecessor of block~44. The early
positive-to-negative change is therefore visible across several
later blocks.


\begin{figure*}[p]
    \centering
    \includegraphics[
        width=\textwidth,
        height=0.80\textheight,
        keepaspectratio
    ]{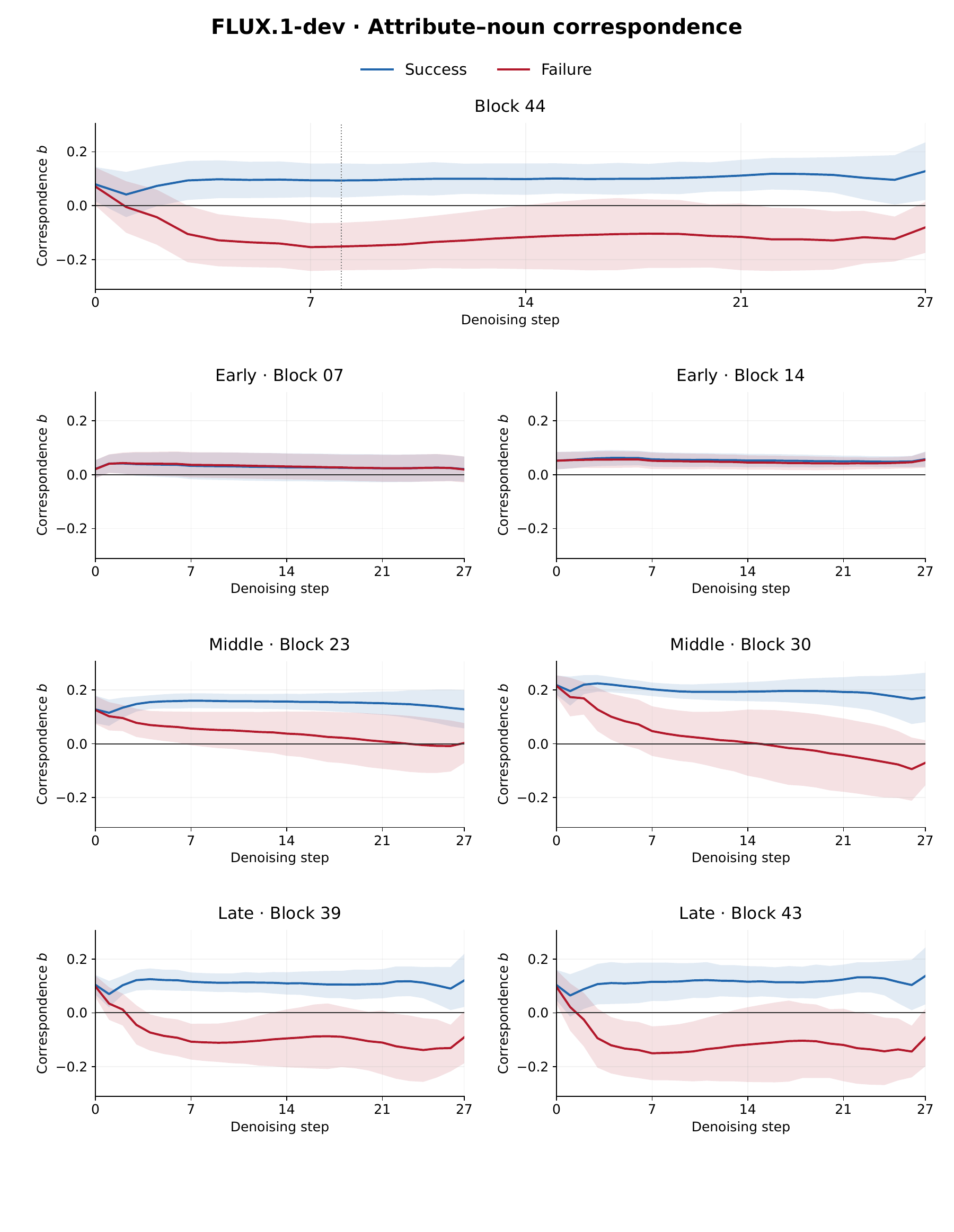}
    \caption{
    \textbf{Temporal attribute--noun correspondence in FLUX.1-dev.}
    We compare attribute-swap failures with successful seeds of
    the same prompts.
    The upper panel shows block~44; the remaining panels show
    blocks~7, 14, 23, 30, 39, and~43.
    Correspondence compares the attribute-query difference with
    the noun-key difference and is averaged equally over all heads.
    Positive values favour the requested pairing; negative values
    favour the exchanged pairing.
    Generations with either initial sign are retained.
    Lines show means across equally weighted prompts; shaded
    bands show one standard deviation across prompt means.
    A crossing of the mean does not measure the fraction of
    individual generations that reverse their pairing preference.
    The dotted line marks step~8 in the upper panel.
    }
    \label{fig:b3-flux-correspondence}
\end{figure*}

\vspace{\baselineskip}
\noindent
\textbf{Comparison in SD3.5.}
\cref{fig:b3-sd35-correspondence-t5,fig:b3-sd35-correspondence-clip}
show that correspondence also distinguishes swaps in SD3.5.
At block~7, the failure mean changes from positive to negative
in both streams, with an earlier crossing in CLIP. Successful
controls remain positive during the early comparison. Related
patterns appear at several subsequent blocks, supporting
correspondence as a candidate addition to the SD3.5 detector.
The same blocks are displayed for T5 and CLIP: block~3 provides
an early comparison, blocks~7 and~10 examine the region where
the swap-related separation emerges, and blocks~14, 19, and~21
show how it changes later in the network. The starting state
depends on both stream and block. For example, the CLIP failure
means at blocks~19 and~21 are already negative at step~0.

\begin{figure*}[p]
    \centering
    \includegraphics[
        width=\textwidth,
        height=0.80\textheight,
        keepaspectratio
    ]{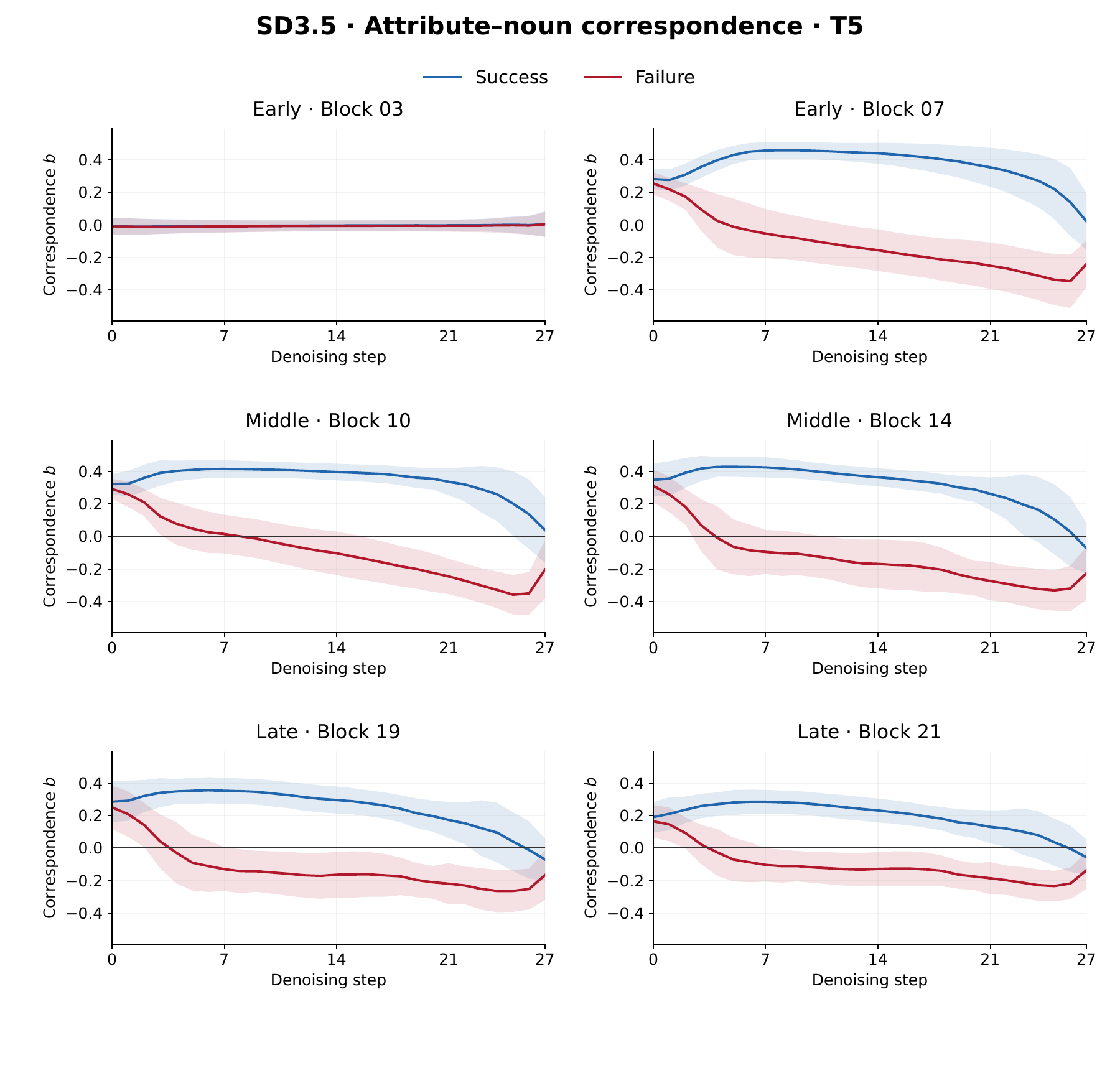}
    \caption{
    \textbf{Temporal attribute--noun correspondence in SD3.5: T5.}
    We compare attribute-swap failures with successful seeds of
    the same prompts.
    The panels show blocks~3, 7, 10, 14, 19, and~21.
    Correspondence compares the attribute-query difference with
    the noun-key difference and is averaged equally over all heads.
    Positive values favour the requested pairing; negative values
    favour the exchanged pairing.
    Generations with either initial sign are retained.
    Lines show means across equally weighted prompts; shaded
    bands show one standard deviation across prompt means.
    A crossing of the mean does not measure the fraction of
    individual generations that reverse their pairing preference.
    }
    \label{fig:b3-sd35-correspondence-t5}
\end{figure*}

\begin{figure*}[p]
    \centering
    \includegraphics[
        width=\textwidth,
        height=0.80\textheight,
        keepaspectratio
    ]{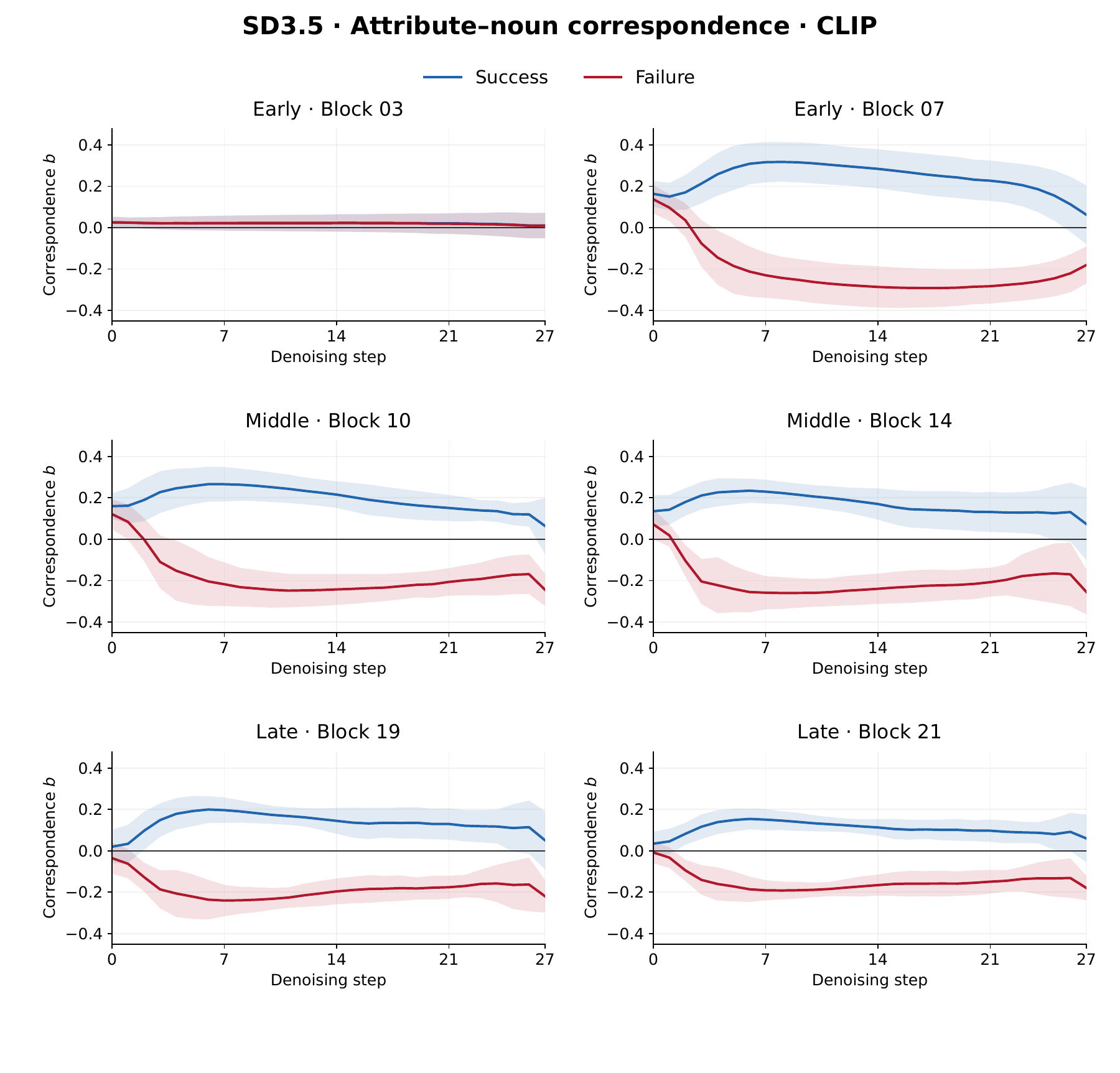}
    \caption{
    \textbf{Temporal attribute--noun correspondence in SD3.5: CLIP.}
    We compare attribute-swap failures with successful seeds of
    the same prompts.
    The panels show blocks~3, 7, 10, 14, 19, and~21.
    Correspondence is averaged equally over all heads.
    Positive values favour the requested pairing; negative values
    favour the exchanged pairing.
    Generations with either initial sign are retained; an already
    negative starting value does not establish a requested-to-exchanged
    reversal.
    Lines show means across equally weighted prompts; shaded
    bands show one standard deviation across prompt means.
    }
    \label{fig:b3-sd35-correspondence-clip}
\end{figure*}



  \clearpage

\section{Self-Anchored Steering: Procedure and Implementation}
\label{app:intervention}


\subsection{Scout-and-Replay Procedure}
\label{app:scout-replay}

\noindent
\textbf{Observing the original trajectory.}
We first run step~0 without intervention. During this step, we
record the initial assignment geometry and then save the latent
and generation state after the denoising update. The scout follows
an unmodified continuation through step~9 for SD3.5 and step~8
for FLUX. It uses the measurements in \cref{app:measurement-choices}
to make one intervention decision. All indices are zero-based.

\vspace{\baselineskip}
\noindent
\textbf{Replaying from the saved state.}
After the decision, we restore the saved state and restart from
step~1. Flagged generations receive steering during the specified
early steps; unflagged generations run without steering. The prompt,
seed, and initialization remain fixed. The scout decision is not
recomputed from the steered trajectory.

\begin{table}[h]
    \centering\small
    \setlength{\tabcolsep}{4pt}
    \caption{Model-specific settings for scout-and-replay generation.
    Step ranges are inclusive and zero-based. The strength $\alpha$
    controls the normalized latent update; $\eta$ sets the margin
    from the initial noun separation.}
    \label{tab:intervention-settings}
    \begin{tabular}{lcc}
        \toprule
        Setting & SD3.5-medium & FLUX.1-dev \\
        \midrule
        Steering streams & T5 and CLIP & T5 \\
        Scout endpoint & 9 & 8 \\
        Steering steps & 1--10 & 1--5 \\
        Update strength $\alpha$ & 3 & 5 \\
        Margin fraction $\eta$ & 0.8 & 0.2 \\
        \bottomrule
    \end{tabular}
\end{table}


\vspace{\baselineskip}
\noindent
\textbf{Choosing anchors.}
We use the noun positions defined in \cref{app:assignment-geometry}.
At each block and text stream, the initial geometry qualifies as an
anchor when $s_1^{l,0}<0<s_2^{l,0}$. For example, strawberry must lie
on yellow's side and banana on red's side for the prompt ``a yellow
strawberry and a red banana.'' Each generation supplies its own
anchors; no successful reference image is required.

For an accepted location, we set the margin to
$m_l=\eta(s_2^{l,0}-s_1^{l,0})$. The initial noun separation therefore
sets the scale of the target. The margin specifies how far each
noun should remain from the attribute midpoint on its requested
side. A larger margin can strengthen the separation beyond its
initial value. For example, in SD3.5 (\cref{tab:intervention-settings}), $\eta=0.8$, so satisfying both margins requires
a noun separation at least $1.6$ times its initial value.
The objective therefore encourages stronger separation while
retaining the requested sides. This is a target of the loss;
the finite steering updates do not guarantee that both margins
are satisfied. 

Anchor locations and margins remain fixed during replay. The
attribute axis, midpoint, and noun positions are recomputed from
the evolving representations. Locations without an accepted anchor
contribute no steering loss. Identical attribute words can still
have different contextual representations, so the same anchor check
is applied to those prompts. In this case, the axis distinguishes two contextual occurrences
of the same attribute, rather than two different attribute values.



\subsection{Model-Specific Settings}
\label{app:intervention-settings}

\cref{tab:intervention-settings} gives the settings that differ
between models. The backbone-specific steering settings are
retained for controlled colour and material generation and the
colour and texture subsets of T2I-CompBench++. They are empirical
settings; the temporal plots motivate early steering.

\subsection{Inference Cost}
\label{app:intervention-cost}

The scout-and-replay implementation repeats part of the early
trajectory. Relative to the ordinary 28-step run, scouting adds
nine forward evaluations for SD3.5 and eight for FLUX. This cost
also applies to unflagged generations, since both outcomes restart
from the saved state after step~0.

For flagged generations, each scheduled steering step additionally
uses a forward evaluation to construct the loss and a backward
evaluation when a usable gradient is available. The
schedules allow up to ten such steps for SD3.5 and five for FLUX.
Unconditional steering incurs these guidance evaluations without
the scout. Overall cost therefore depends on the proportion of
flagged generations as well as the backbone and hardware.

\subsection{Detector Rules and Ablations}
\label{app:measurement-choices}

We state the rules using the measurements defined in
\cref{app:composition-metrics}, then evaluate selected design choices.
The detectors use no trained probe or outcome labels at inference.

\vspace{\baselineskip}
\noindent
\textbf{Evaluation setup.}
The detector configurations are determined using
the development cohort described in \cref{app:temporal-setup} and
fixed before evaluation on the held-out seeds.
The subsequent ablations on the evaluation set
assess sensitivity to alternative configurations
and are not used for detector selection.
Unless otherwise stated, we evaluate the specified rules on all 534 colour
prompts and 53,400 generations per model.

\subsubsection{SD3.5: Attribute Support and Noun-Capacity Loss}
\label{app:sd35-detector-choices}

The early separation of success and failure means in the support
and capacity-loss plots motivates two branches
(\cref{fig:b3-sd35-support,fig:b3-sd35-capacity-t5,fig:b3-sd35-capacity-clip}).

\vspace{\baselineskip}
\noindent
\textbf{Attribute branch.}
Using the support pooled across blocks~1--22 and four routes in
\cref{app:attribute-association}, the branch flags a generation if
either requested pair has negative support at step~7. This step
falls within the early separation of the mean curves. We compare
the pool with individual blocks in \cref{tab:b4-sd35-native-choices}.

\vspace{\baselineskip}
\noindent
\textbf{Entity branch.}
At block~7, positive capacity loss at step~9 for either noun in
either T5 or CLIP produces a candidate alarm.
A support-and-recovery check suppresses the alarm only when all
four noun--stream measurements have weighted capacity at least
$0.5$ at step~9 and no weighted decline from step~8 to step~9.
For this check, the head weights are computed from steps~0--9
and applied to both the step-8 and step-9 capacities.
Thus, both measurements use the same step-9 weights; the
comparison does not mix weights computed at different steps.
The check requires changing heads to be available for every
noun--stream measurement. Its rationale is that an earlier loss
can coexist with adequate current capacity and a non-declining
last step.
The complete SD3.5 detector flags a generation if the attribute
branch fires or the entity alarm survives this check.

\subsubsection{FLUX.1-dev: Assignment Loss and Correspondence}
\label{app:flux-detector-choices}

The early separation of success and failure means in the assignment-loss
and correspondence plots motivates the FLUX branches
(\cref{fig:b3-flux-assignment,fig:b3-flux-correspondence}).

\vspace{\baselineskip}
\noindent
\textbf{Assignment-loss branch.}
At block~39, the branch flags a generation when
$L_{\mathrm{assign}}(6;0)>0$: agreement has declined from its step~0
reference. It uses the fixed positive-agreement head set defined in
\cref{app:attribute-agreement}. Step~6 falls in the interval where
the outcome means have opposite signs.

\vspace{\baselineskip}
\noindent
\textbf{Correspondence branch.}
At block~44, correspondence is averaged equally over all heads.
The branch flags a generation when correspondence is negative and
below its step~0 value at both steps~7 and~8. An earlier crossing
that has recovered by these steps does not satisfy the rule.
The initial value need not be positive: the rule includes both a
requested pairing that becomes exchanged and an already exchanged
pairing that deteriorates further. Only the former demonstrates a
reversal from an initially requested pairing. The complete FLUX detector flags a generation
if either branch fires. The correspondence branch
is disabled for prompts requesting identical
attributes.

\begin{table}[!t]
    \centering\small
    \setlength{\tabcolsep}{4pt}
    \caption{SD3.5 attribute-support ablation. Each alternative replaces the block~1--22 pool with one block, retaining four-route averaging, the step~7 decision, and the entity branch.}
    \label{tab:b4-sd35-native-choices}
    \begin{tabular}{lr}
        \toprule
        Setting & \shortstack{Final success\\(\%)} \\
        \midrule
        Combined detector & 79.74 \\
        \midrule
        Attribute block 9 instead of pool 1--22 & 78.93 \\
        Attribute block 11 instead of pool 1--22 & 79.35 \\
        Attribute block 13 instead of pool 1--22 & 79.30 \\
        Attribute block 22 instead of pool 1--22 & 79.63 \\
        \bottomrule
    \end{tabular}
\end{table}

\begin{table}[!t]
    \centering\small
    \setlength{\tabcolsep}{4pt}
    \caption{Contribution of each detector branch to final
compositional success. Percentages use all 53,400 colour
generations per model. The combined-detector reference follows
\cref{tab:d-controlled-success}.}
    \label{tab:b4-branch-contributions}
    \begin{tabular}{lr}
        \toprule
        Method & \shortstack{Final success\\(\%)} \\
        \midrule
        \multicolumn{2}{l}{\textbf{SD3.5}} \\
        No steering & 66.92 \\
        Always steer & 78.65 \\
        Attribute branch & 77.66 \\
        Entity branch & 77.93 \\
        Combined detector & 79.74 \\
        \midrule
        \multicolumn{2}{l}{\textbf{FLUX.1-dev}} \\
        No steering & 66.20 \\
        Always steer & 62.10 \\
        Assignment branch & 70.37 \\
        Correspondence branch & 66.93 \\
        Combined detector & 70.54 \\
        \bottomrule
    \end{tabular}
\end{table}

\begin{table*}[!t]
    \centering\small
    \setlength{\tabcolsep}{4pt}
    \caption{Percentage of unsteered generations flagged within each VQA outcome category. Detection uses the full colour cohort, including identical-colour prompts. Higher detection of failures and lower detection of successes are desirable. Other and unscorable outcomes are not displayed.}
    \label{tab:b4-detection-by-outcome}
    \begin{tabular}{lrrrr}
        \toprule
        Method & \shortstack{Successful images\\flagged (\%)} & \shortstack{Attribute neglect\\flagged (\%)} & \shortstack{Entity neglect\\flagged (\%)} & \shortstack{Swaps\\flagged (\%)} \\
        \midrule
        \multicolumn{5}{l}{\textbf{SD3.5}} \\
        Attribute branch & 20.48 & 73.59 & 21.27 & 91.53 \\
        Entity branch & 50.93 & 73.44 & 82.01 & 75.22 \\
        Combined detector & 61.91 & 88.99 & 85.44 & 99.75 \\
        \midrule
        \multicolumn{5}{l}{\textbf{FLUX.1-dev}} \\
        Assignment branch & 9.49 & 68.69 & 31.30 & 38.90 \\
        Correspondence branch & 0.24 & 4.53 & 2.62 & 87.57 \\
        Combined detector & 9.70 & 70.89 & 32.86 & 97.87 \\
        \bottomrule
    \end{tabular}
\end{table*}

\subsubsection{Ablation Results}
\label{app:detector-choice-comparisons}

\vspace{\baselineskip}
\noindent
\textbf{Contribution of the individual branches.}
In both models, combining the two branches gives higher success
than either branch alone (\cref{tab:b4-branch-contributions}).
Selective steering also improves on unconditional steering:
79.74\% versus 78.65\% for SD3.5, and 70.54\% versus 62.10\%
for FLUX. These results support using a detector to decide when
to apply the intervention.

\vspace{\baselineskip}
\noindent
\textbf{Always-on versus scout-and-replay.}
\cref{fig:c5-always-on-vs-selective,fig:c5-always-on-vs-selective-mat} compare the outcome
transitions under both strategies on the controlled colour and material benchmarks.
For colour, scout-and-replay preserves a larger fraction of generations that
already succeed without intervention: preservation increases from
86.0\% to 90.8\% in SD3.5 and from 75.4\% to 97.2\% in FLUX.
This protection comes with fewer repairs in several failure
categories. For example, FLUX entity-neglect repair decreases
from 33.5\% under always-on steering to 9.1\% under
scout-and-replay. For material, scout-and-replay similarly preserves a larger fraction of generations that already succeed without intervention: preservation increases from 87.0\% to 91.9\% in SD3.5 and from 76.9\% to 88.2\% in FLUX. As with colour, this improved preservation comes at the cost of fewer repairs in several failure categories. For example, FLUX entity-neglect repair decreases from 36.6\% under always-on steering to 20.4\% under scout-and-replay, while attribute-swap repair remains unchanged in both models.
The improvement in overall success therefore reflects a balance
between protecting successful generations and retaining useful
corrections.

\begin{figure*}[p]
    \centering
    \begin{tabular}{@{}cc@{}}


        \includegraphics[width=0.48\textwidth]
        {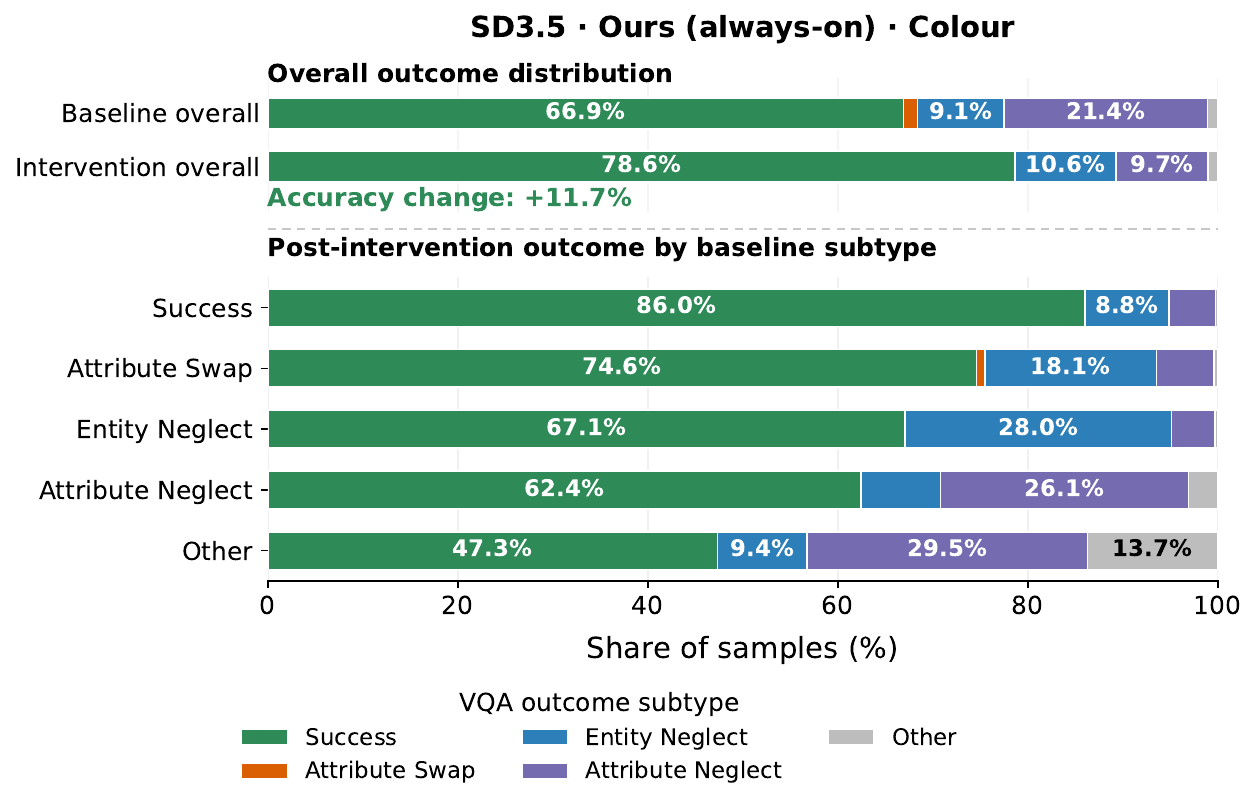}
        &
        \includegraphics[width=0.48\textwidth]
        {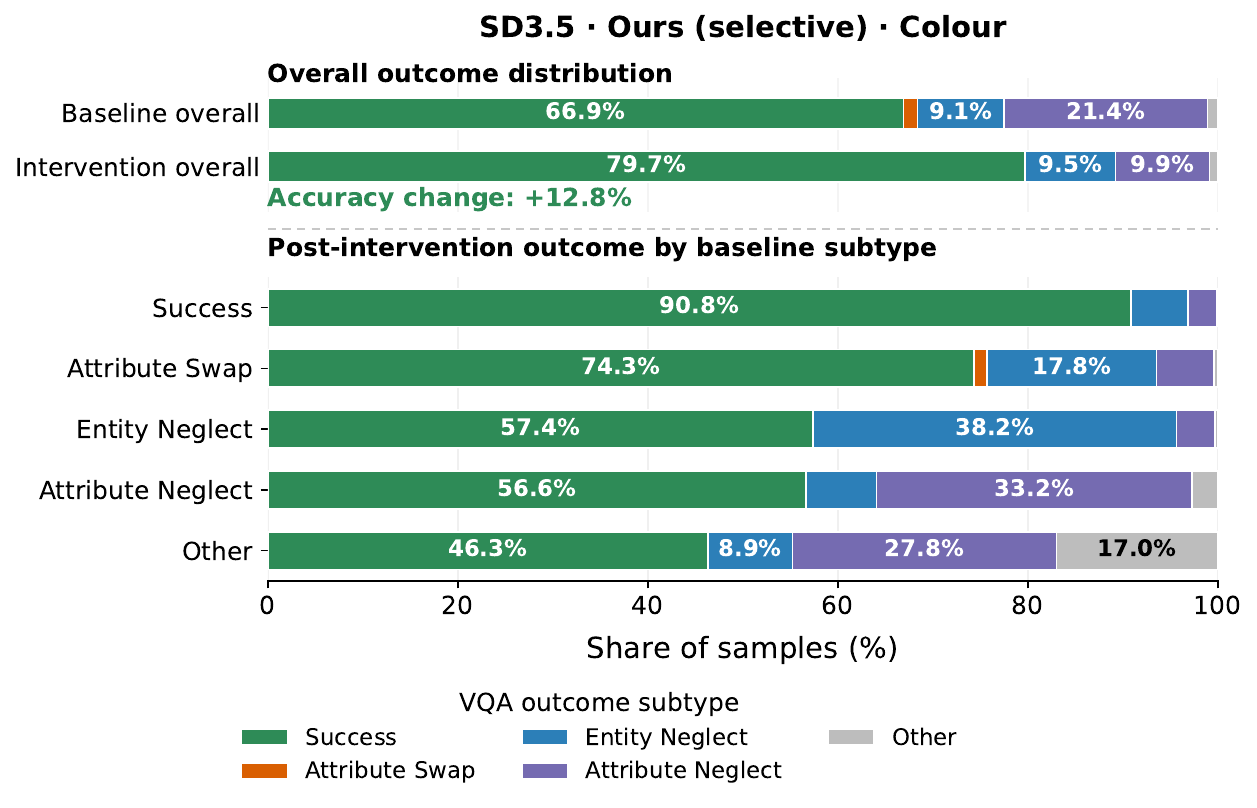}
        \\[12pt]


        \includegraphics[width=0.48\textwidth]
        {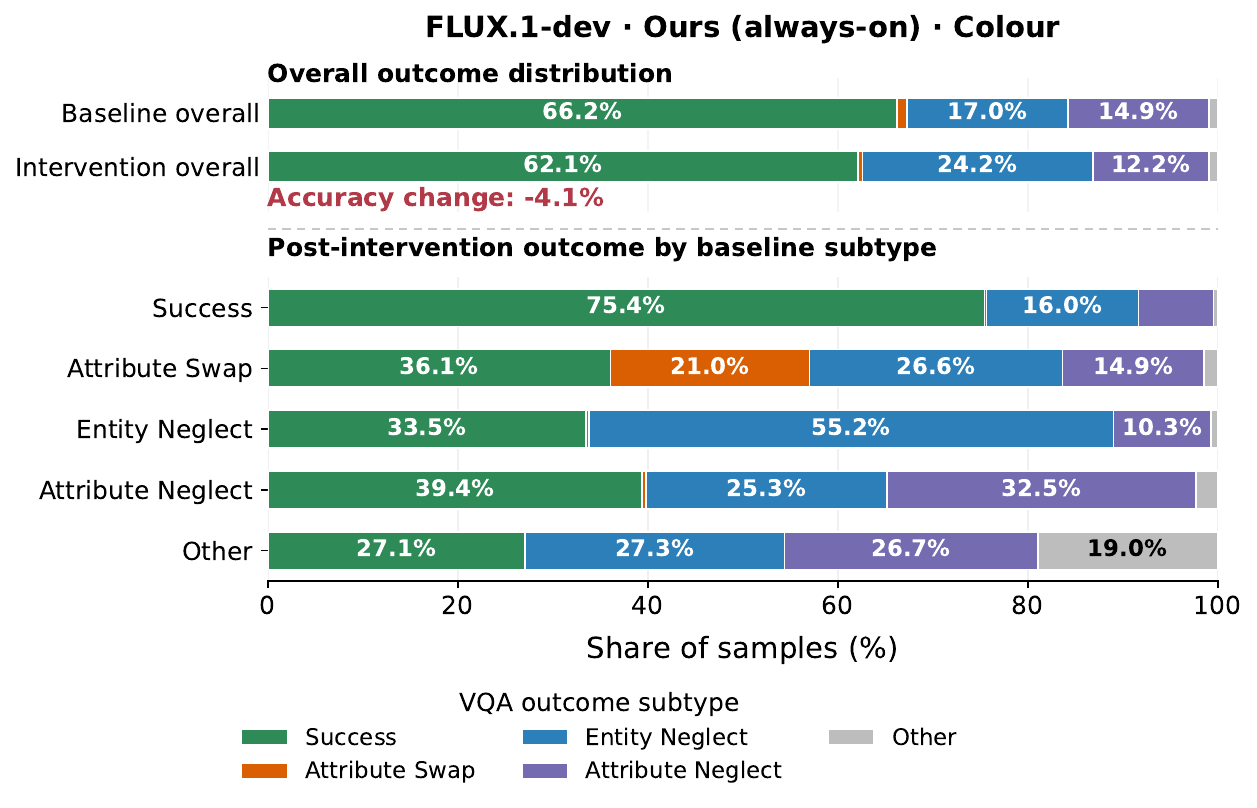}
        &
        \includegraphics[width=0.48\textwidth]
        {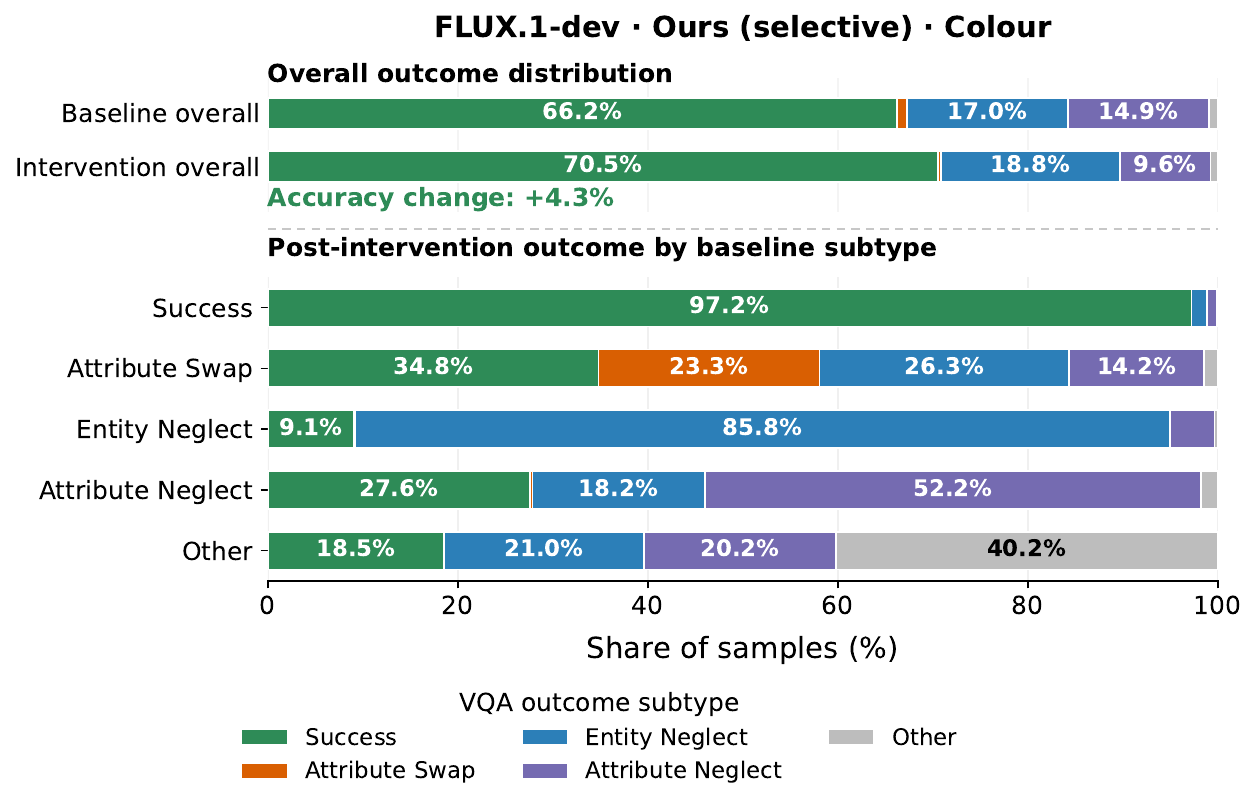}
    \end{tabular}

    \caption{
    \textbf{Always-on steering versus scout-and-replay on
    controlled colour.}
    Rows show SD3.5 Medium and FLUX.1-dev.
    Left: steering is applied to every generation with the scout
    disabled. Right: the detector selects which
    generations receive the same steering procedure.
    Within each model, both strategies are evaluated on the same
    53,400 prompt--seed cases.
    Each panel shows the overall outcome distributions above
    and post-intervention outcomes grouped by the baseline VQA
    category below.
    Each lower row is normalized separately to 100\%.
    Its success segment measures preservation for baseline
    successes and repair for baseline failures.
    Other includes unscorable outcomes.
    Scout-and-replay preserves more baseline successes while
    repairing fewer failures in several categories.
    }
    \label{fig:c5-always-on-vs-selective}
\end{figure*}

\begin{figure*}[p]
    \centering
    \begin{tabular}{@{}cc@{}}


        \includegraphics[width=0.48\textwidth]
        {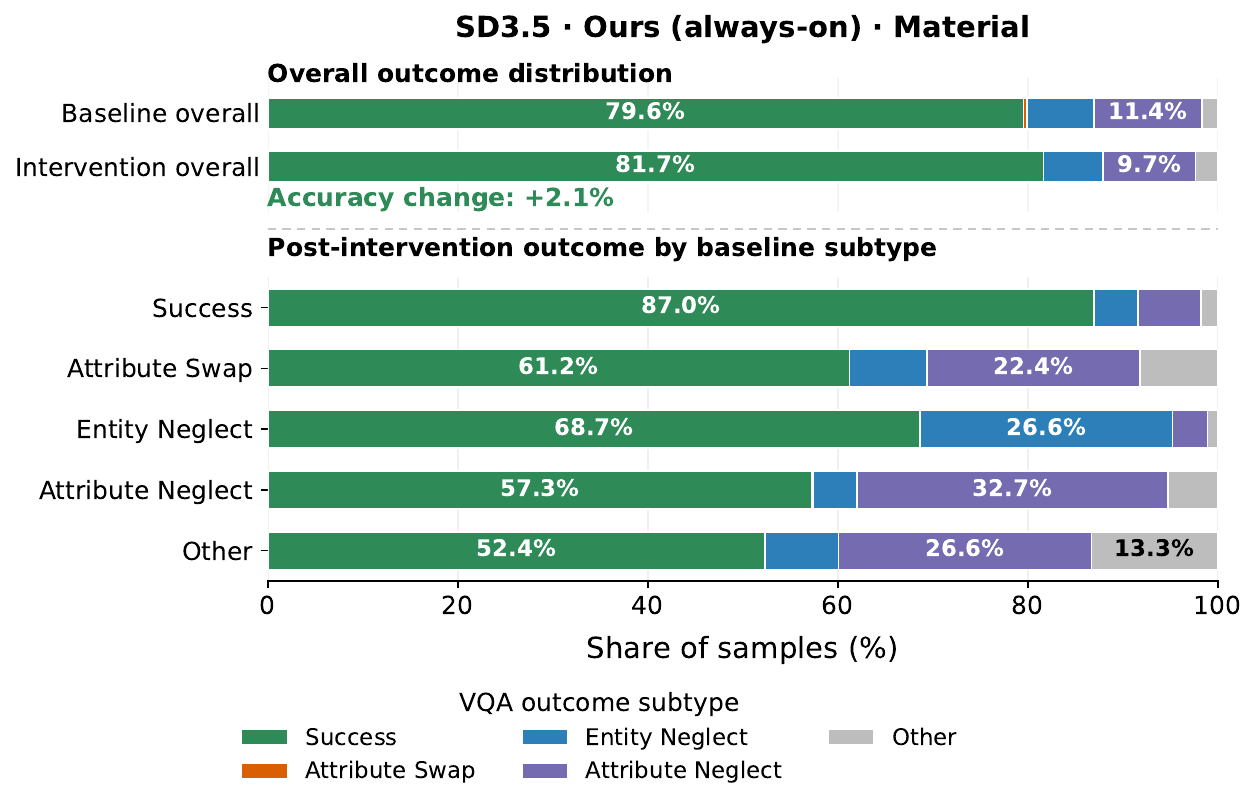}
        &
        \includegraphics[width=0.48\textwidth]
        {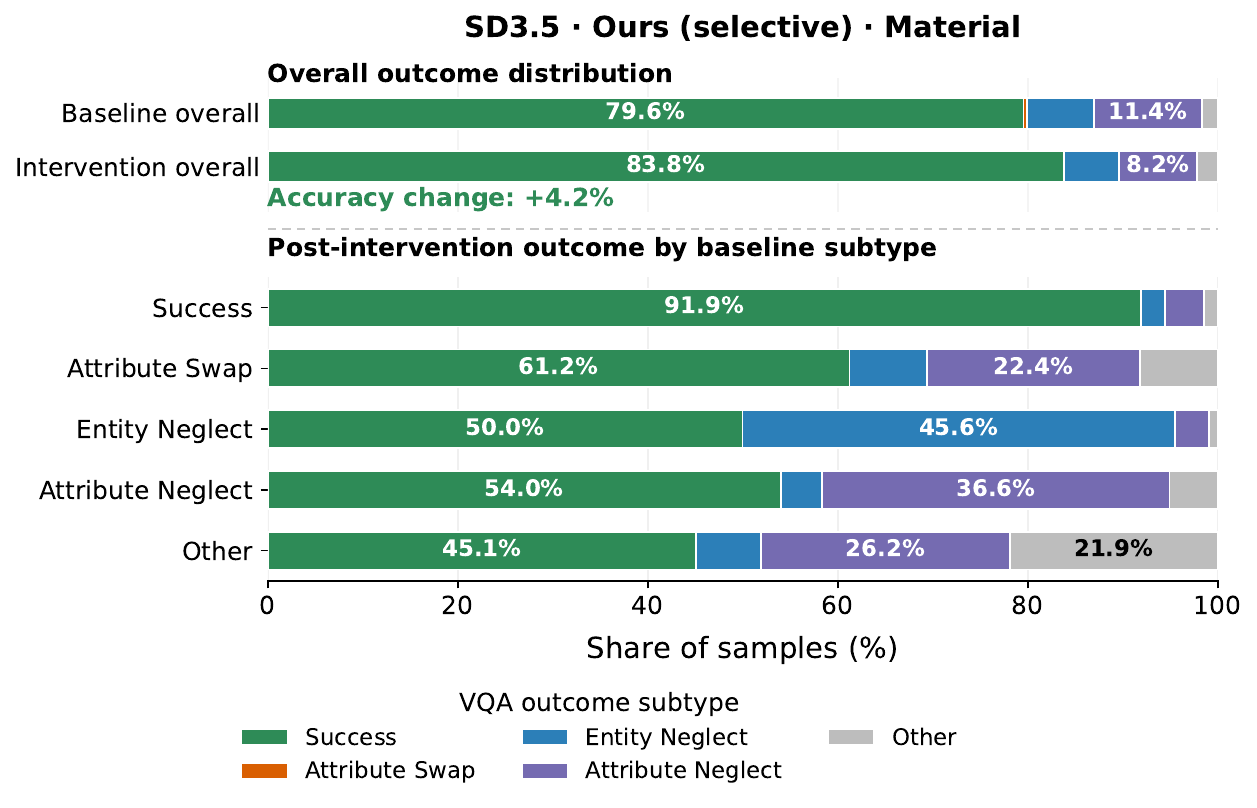}
        \\[12pt]


        \includegraphics[width=0.48\textwidth]
        {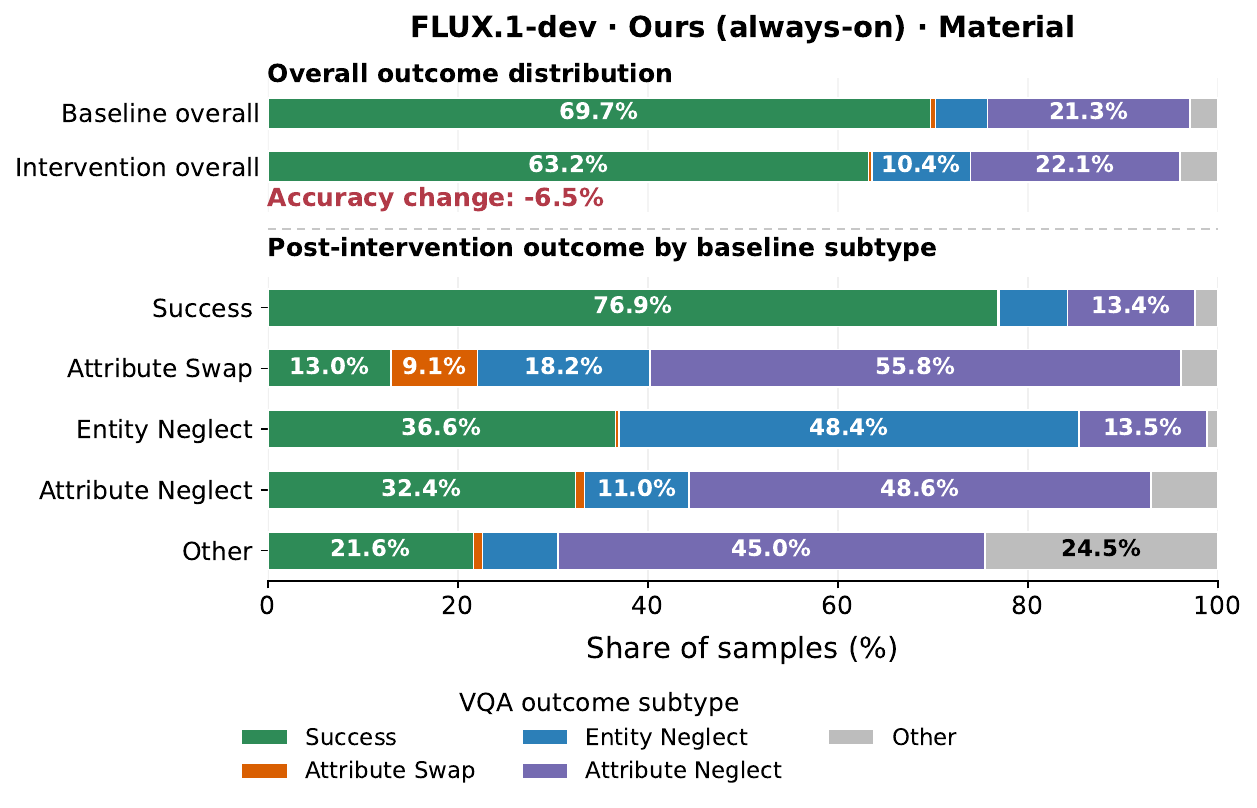}
        &
        \includegraphics[width=0.48\textwidth]
        {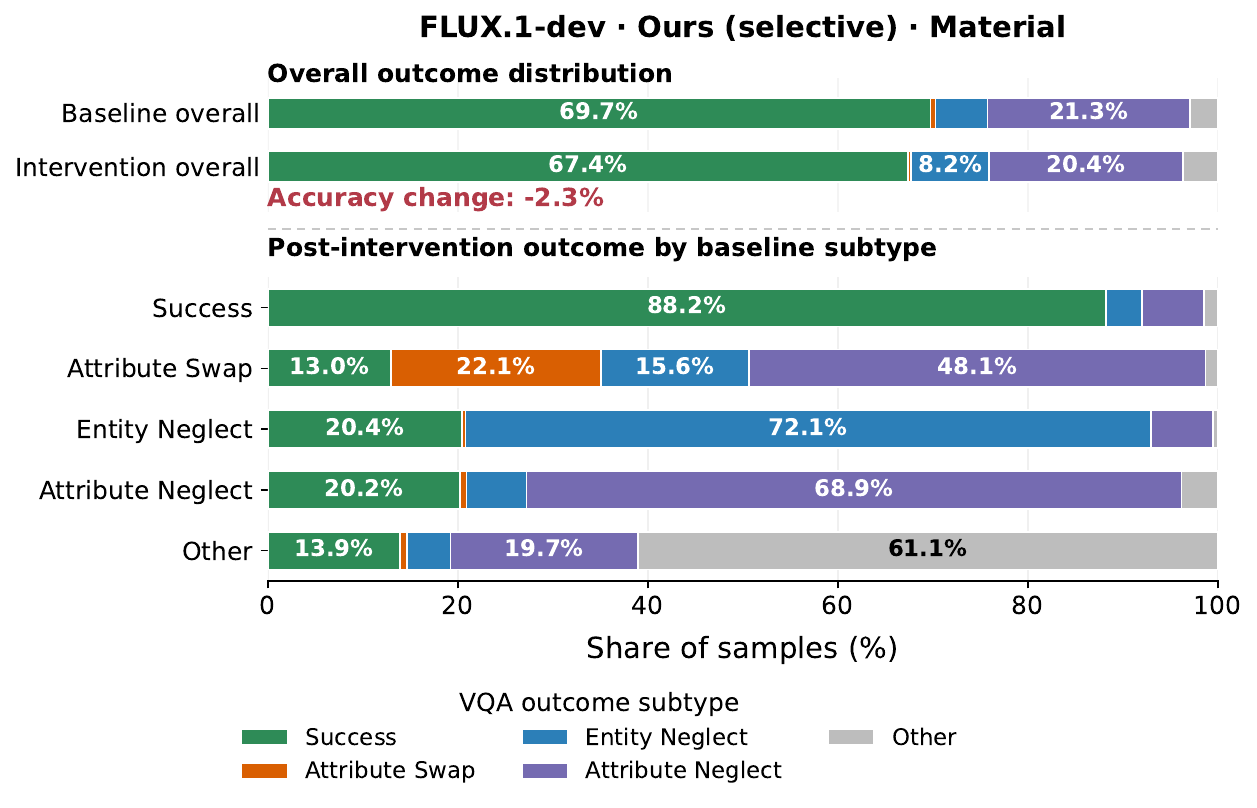}
    \end{tabular}

    \caption{
    \textbf{Always-on steering versus scout-and-replay on
    controlled material.}
    Rows show SD3.5 Medium and FLUX.1-dev.
    Left: steering is applied to every generation with the scout
    disabled. Right: the detector selects which
    generations receive the same steering procedure.
    Within each model, both strategies are evaluated on the same
    14,200 prompt--seed cases.
    Each panel shows the overall outcome distributions above
    and post-intervention outcomes grouped by the baseline VQA
    category below.
    Each lower row is normalized separately to 100\%.
    Its success segment measures preservation for baseline
    successes and repair for baseline failures.
    Other includes unscorable outcomes.
    Scout-and-replay preserves more baseline successes while
    repairing fewer failures in several categories.
    }
    \label{fig:c5-always-on-vs-selective-mat}
\end{figure*}

\begin{table}[t]
    \centering\small
    \setlength{\tabcolsep}{4pt}
    \caption{FLUX ablations. Each row changes the stated setting while retaining both branches. Capacity additions flag positive loss at step~8 with changing-head weights and are combined with the detector by OR.}
    \label{tab:b4-flux-choices}
    \begin{tabular}{lr}
        \toprule
        Setting & \shortstack{Final success\\(\%)} \\
        \midrule
        Combined detector & 70.54 \\
        \midrule
        \multicolumn{2}{l}{\textit{Additional measurements}} \\
        Add capacity loss: block 10 & 68.14 \\
        Add capacity loss: block 11 & 67.54 \\
        Add capacity loss: block 12 & 67.25 \\
        Add capacity loss: block 13 & 67.72 \\
        Add capacity loss: block 14 & 66.89 \\
        Add capacity loss: block 15 & 65.86 \\
        Add capacity loss: block 16 & 63.14 \\
        Add capacity loss: block 17 & 64.64 \\
        \bottomrule
    \end{tabular}
\end{table}

\vspace{\baselineskip}
\noindent
\textbf{Detection across failure types.}
\cref{tab:b4-detection-by-outcome} reports how often each branch
flags generations in each category. FLUX correspondence is
particularly selective for swaps. The combined SD3.5 detector
covers more entity-neglect failures but also flags more successful
generations. A detection percentage describes selection for
steering; it does not measure the success of that intervention. The combined SD3.5 detector flags 99.75\% of
attribute swaps without requiring an additional
correspondence branch.


\vspace{\baselineskip}
\noindent
\textbf{FLUX: adding noun-capacity loss.}
Adding a positive-capacity-loss alarm at step~8 in blocks~10--17
reduces success to 63.14--68.14\%, compared with 70.54\% for the detector (\cref{tab:b4-flux-choices}). Thus, the temporal
patterns in the selected examples do not translate into an
improvement under these added rules. The two-branch configuration achieves the highest
success among the evaluated alternatives.

\vspace{\baselineskip}
\noindent
\textbf{SD3.5: pooled support versus individual blocks.}
\cref{tab:b4-sd35-native-choices} replaces the attribute pool with
blocks~9, 11, 13, or~22 while retaining the four-route average and
the entity branch. The pooled benchmark reference gives
79.74\% success, compared with 78.93--79.63\% for the individual
blocks. The pooled configuration achieves higher success
than the evaluated single-block alternatives.



  \clearpage
%

\section{Additional Evaluation and Intervention Results}
\label{app:additional-results}



\vspace{\baselineskip}
\noindent
\textbf{Datasets and generation.}
We evaluate all 534 controlled-colour prompts and 142
controlled-material prompts, with 100 seeds per prompt and model.
This gives 53,400 colour images and 14,200 material images per
method. Both constituent orders and all four regimes are included.
For T2I-CompBench++, we use the provided colour and texture sets:
793 colour prompts and 800 texture prompts, with ten seeds each, as denoted in their original comparison protocol.

\vspace{\baselineskip}
\noindent
\textbf{Comparison methods.}
On SD3.5, we evaluate the implementations of Attend-and-Excite
(A\&E), SynGen, InitNO, and ISAC supplied through the ISAC codebase
\citep{chefer2023attend,rassin2023linguistic,guo2024initno,jo2026isac}.
All methods use the same pretrained backbone
and base generation settings, while retaining
their respective optimization objectives and
intervention procedures. Object and
attribute groups are supplied from the benchmark annotations.
For FLUX, the available comparison is between unmodified,
unconditional, and selective steering.


\subsection{Controlled Benchmark Results}
\label{app:controlled-results}

\vspace{\baselineskip}
\noindent
\textbf{Overall success and selective steering.}
\cref{tab:d-controlled-success} reports success on colour and
material. On SD3.5, selective steering improves colour success
from 66.92\% to 79.74\% and material success from 79.56\% to
83.77\%. The colour gain over the strongest comparison method,
ISAC, is 6.99 percentage points. The material results of our
method and ISAC are nearly equal: 83.77\% and 83.73\%, respectively.

Selectivity improves on unconditional steering in all four
model--attribute settings. However, improving on unconditional
steering does not guarantee an improvement over the baseline.
For FLUX, selective steering raises colour success from 66.20\%
to 70.54\%, but reduces material success from 69.74\% to 67.42\%.
The benefit therefore depends on both the model and the attribute.

\begin{table}[t]
    \centering
    \small
    \caption{Controlled-benchmark success (\%). Each column uses
    the full dataset: 53,400 colour or 14,200 material generations
    per model and method. Unconditional and selective steering
    share the steering settings in \cref{app:intervention-settings}.}
    \label{tab:d-controlled-success}
    \begin{tabular}{lrr}
        \toprule
        Method & Colour & Material \\
        \midrule
        \multicolumn{3}{l}{\textbf{SD3.5 Medium}} \\
        Baseline & 66.92 & 79.56 \\
        A\&E & 66.96 & 79.42 \\
        SynGen & 66.99 & 79.58 \\
        InitNO & 68.36 & 80.73 \\
        ISAC & 72.75 & 83.73 \\
        Ours, unconditional & 78.65 & 81.65 \\
        Ours, selective & 79.74 & 83.77 \\
        \midrule
        \multicolumn{3}{l}{\textbf{FLUX.1-dev}} \\
        Baseline & 66.20 & 69.74 \\
        Ours, unconditional & 62.10 & 63.23 \\
        Ours, selective & 70.54 & 67.42 \\
        \bottomrule
    \end{tabular}
\end{table}

\vspace{\baselineskip}
\noindent
\textbf{Do improvements extend across object pairs?}
The overall success rate does not show whether improvements
occur across many compositions or are concentrated in a few.
We therefore compare success separately for each of the
27 object pairs in the controlled-colour benchmark.
For each pair, we include all evaluated regimes, both word
orders, and all seeds. This analysis uses the full
53,400 generations per model.

\cref{fig:d-object-pair-consistency} shows the success change
under selective steering relative to the baseline and
unconditional steering. Positive values indicate higher
success under selective steering; negative values indicate
lower success.
Compared with the baseline, selective steering improves
23 of 27 pairs in SD3.5 (85.2\%) and 26 of 27 pairs in
FLUX (96.3\%).
Compared with unconditional steering, it improves
23 of 27 pairs in SD3.5 (85.2\%) and all 27 pairs in FLUX.
Thus, the benefits occur across most evaluated object pairs,
although some pairs still perform worse.

The size of the improvement varies substantially.
For example, the five SD3.5 pairs containing strawberry
account for 49.0\% of the total net increase in successful
images over the baseline.
Improvements therefore extend across many pairs, while
some pairs contribute much more to the overall gain.
The figure also reports uncertainty in the overall gains
by resampling whole object pairs, keeping their generations
and matched method outcomes together.
These results describe consistency within the evaluated
benchmark.

\begin{figure*}[t]
    \centering

    \includegraphics[width=.7\textwidth]
    {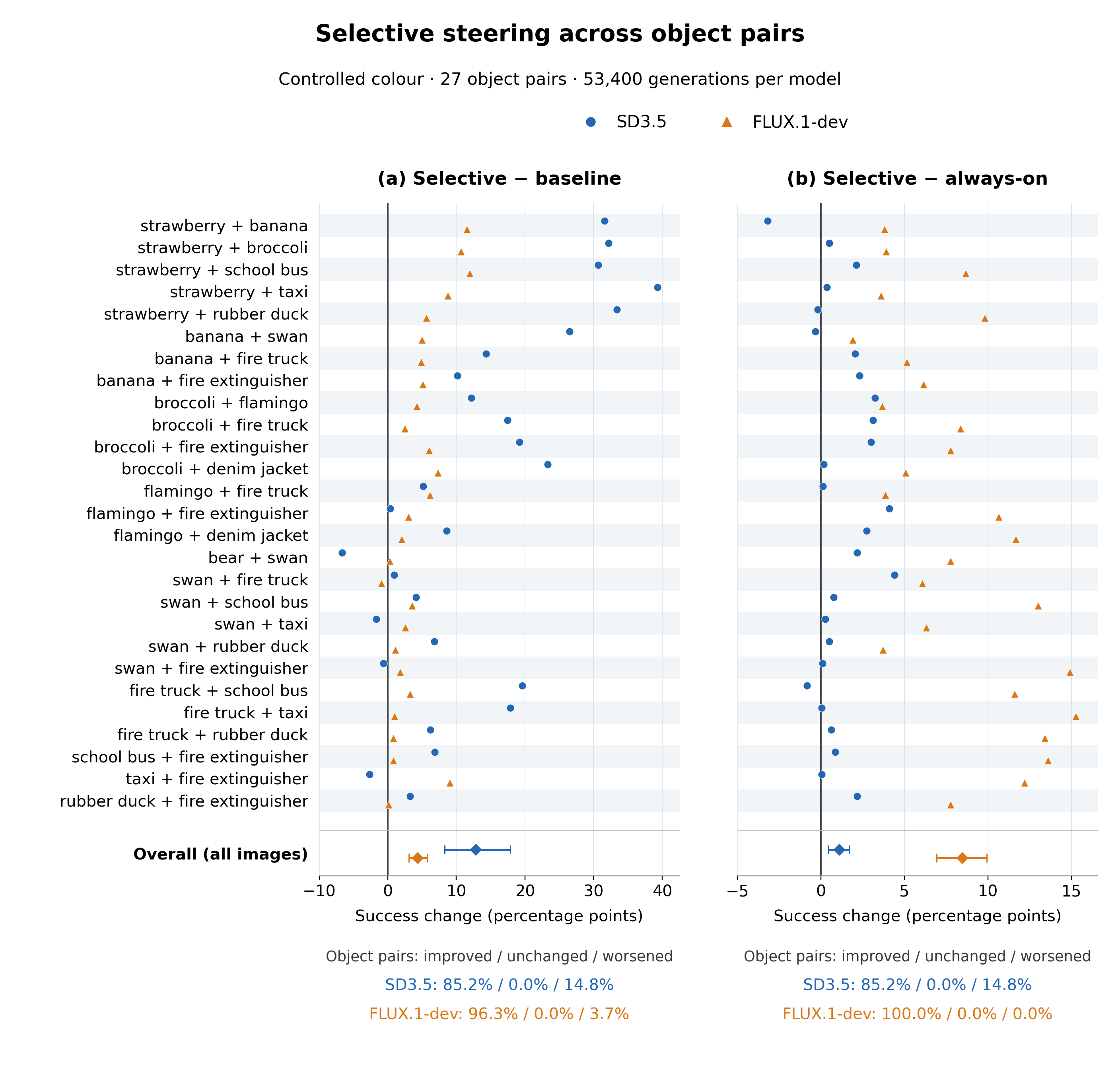}

    \caption{%
    \textbf{Selective steering across object pairs.}
    Each row represents one object pair, pooling all evaluated
    colour regimes, both word orders, and all seeds.
    The analysis includes all 53,400 generations per model.
    Blue circles denote SD3.5; orange triangles denote FLUX.1-dev.
    Panel~(a) compares selective steering with the baseline;
    panel~(b) compares it with unconditional steering.
    Values are success-rate differences in percentage points:
    positive values favour selective steering, while negative
    values favour the comparison method.
    The panels use different horizontal scales.
    Diamonds in the overall row show the success change across
    all images, rather than an equally weighted average of
    pair-level changes.
    Whiskers show 95\% percentile intervals from 10,000 bootstrap
    resamples of the 27 object pairs, sampled with replacement.
    Each sampled pair retains all its generations and matched
    method outcomes, and the overall success difference is
    recomputed for each resample.
    The percentages below the panels count pairs whose observed
    success increases, stays exactly equal, or decreases.
    Other and unscorable outcomes remain in the denominator
    as non-successes.
    }
    \label{fig:d-object-pair-consistency}
\end{figure*}

\vspace{\baselineskip}
\noindent
\textbf{Differences across regimes.}
\cref{fig:d-sd35-regimes,fig:d-flux-regimes} show the outcome
distributions before and after selective steering in each
construction regime. SD3.5's colour gains are largest for reciprocal and
homogeneous assignments. Aligned colour starts close to ceiling
and declines after steering. On material, the reciprocal regime
improves substantially, while counter-prior performance declines
slightly. Thus, the overall gain does not mean that every
composition benefits.

FLUX shows the same need to distinguish regimes. Selective
steering improves counter-prior, reciprocal, and homogeneous
colour, with little change in aligned colour. On material, only
the reciprocal regime improves; the other three decline. These differences limit the extent to which steering settings can be transferred directly from colour to material, motivating further investigation in future work.

\begin{figure*}[p]
    \centering
    \includegraphics[width=0.49\textwidth]{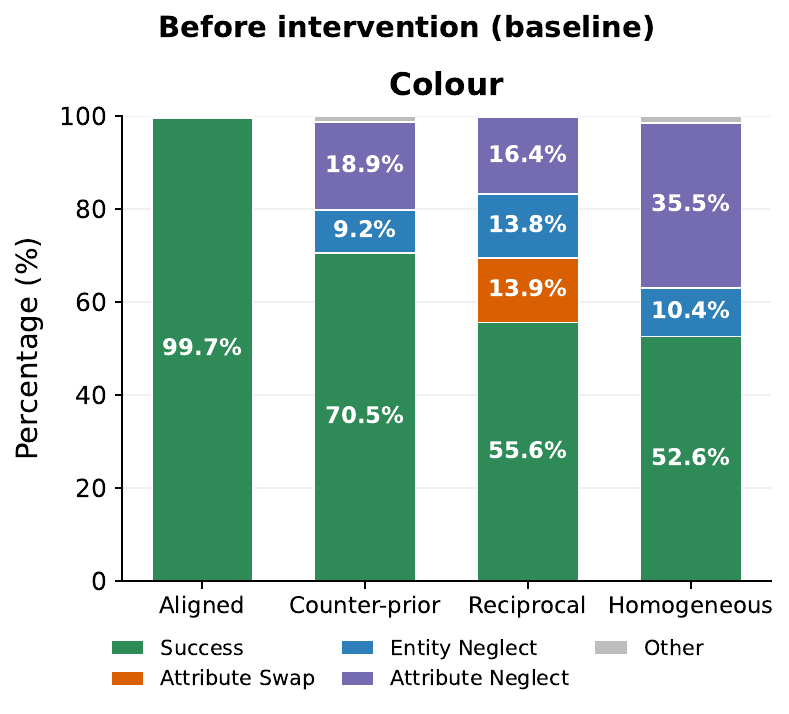}
    \includegraphics[width=0.49\textwidth]{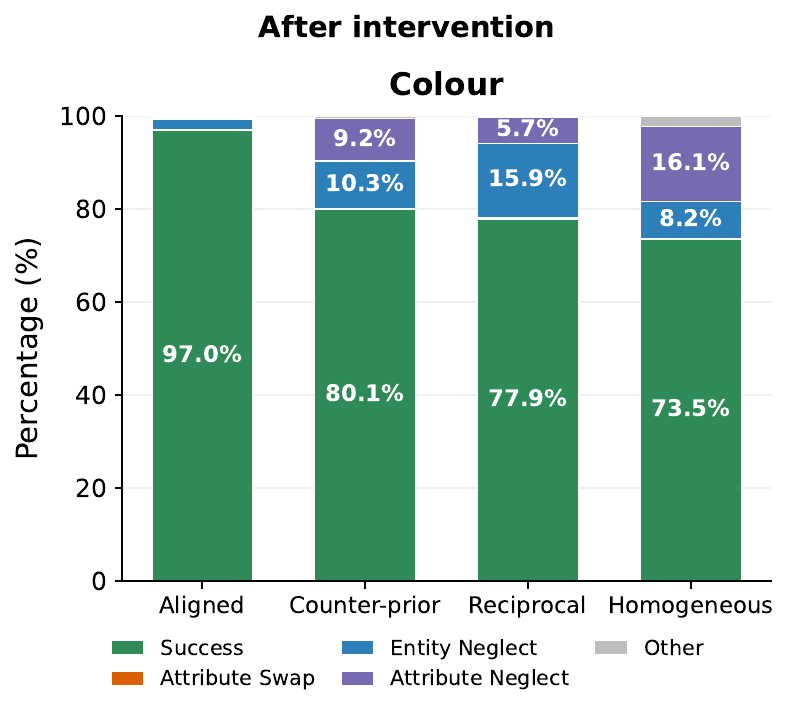}
    \includegraphics[width=0.49\textwidth]{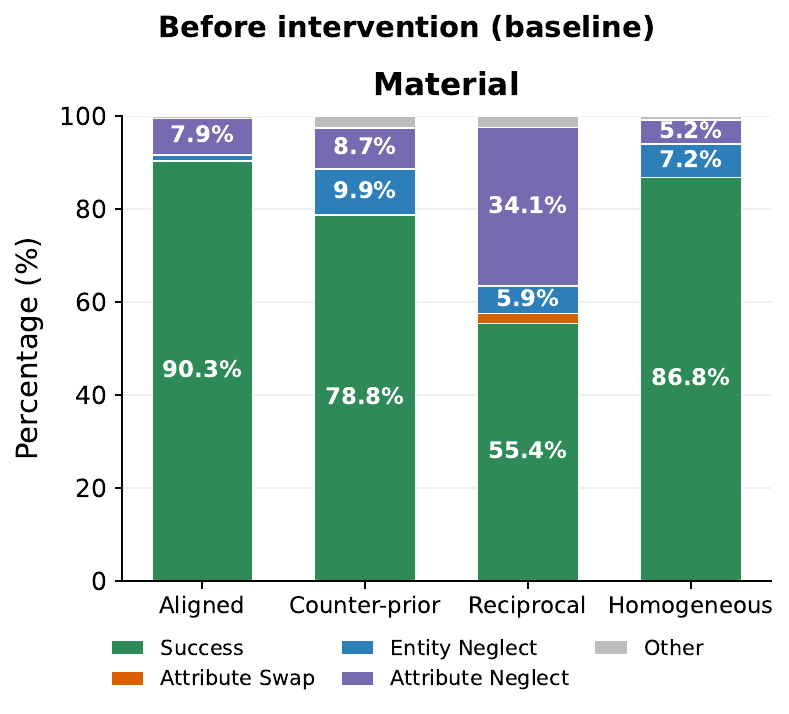}
    \includegraphics[width=0.49\textwidth]{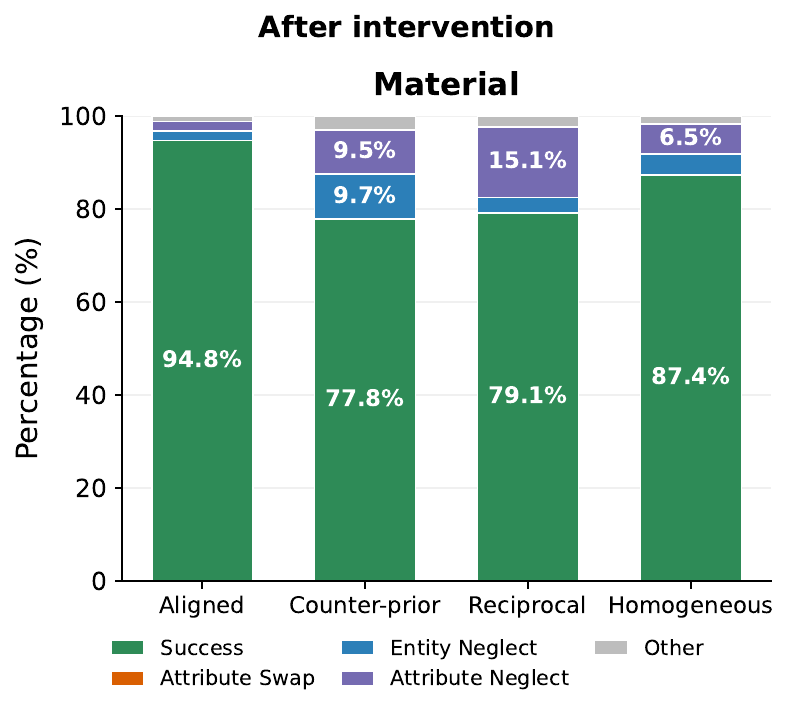}
    \caption{\textbf{Outcome distributions by regime in SD3.5.} Rows compare controlled colour and material; columns compare the baseline with selective steering. Each stacked bar sums to 100\% within one regime and includes all evaluated generations in that regime. Colours identify success, attribute swap, entity neglect, attribute neglect, and other outcomes, including unscorable cases. Regime definitions are given in \cref{app:benchmark-construction}.}
    \label{fig:d-sd35-regimes}
\end{figure*}

\begin{figure*}[p]
    \centering
    \includegraphics[width=0.49\textwidth]{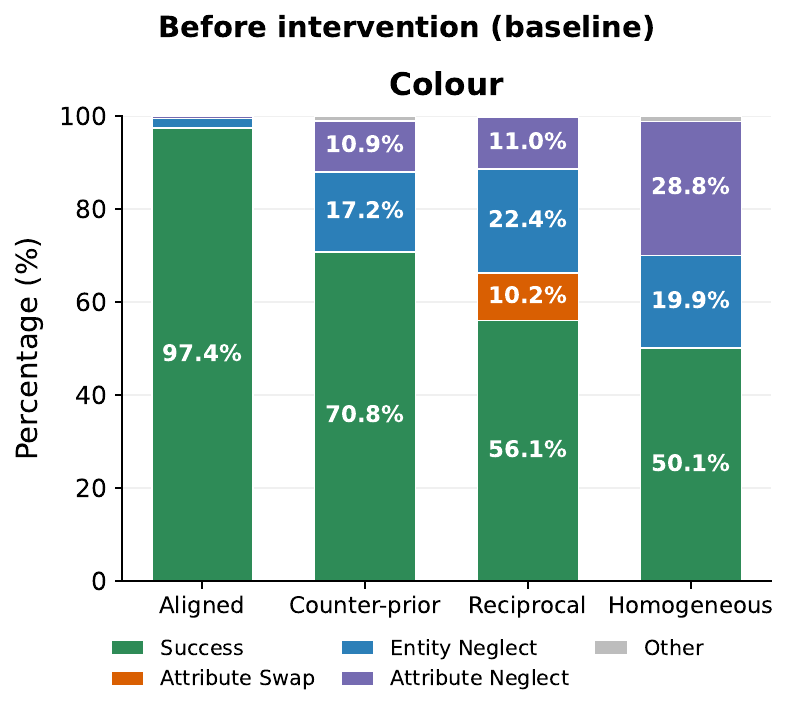}
    \includegraphics[width=0.49\textwidth]{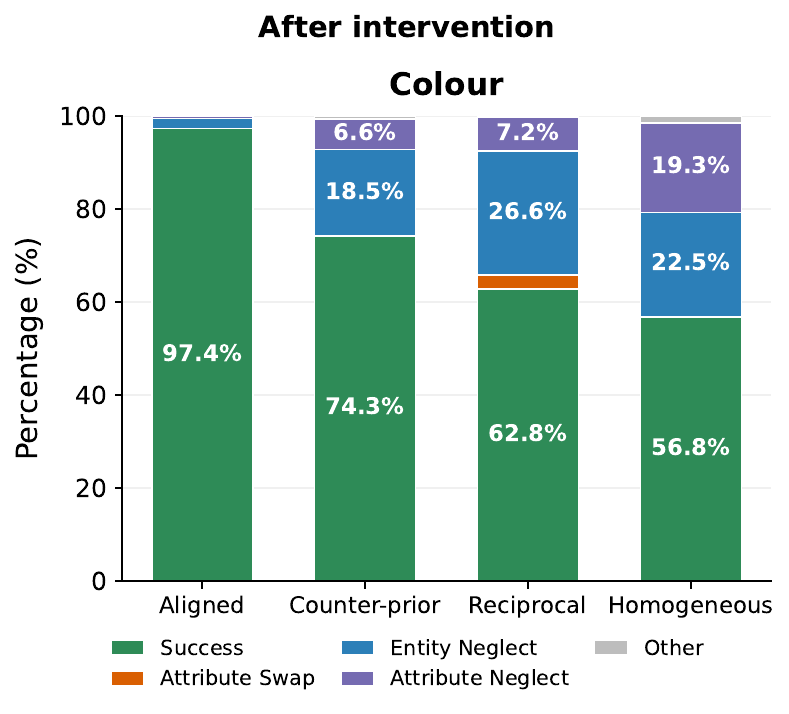}
    \includegraphics[width=0.49\textwidth]{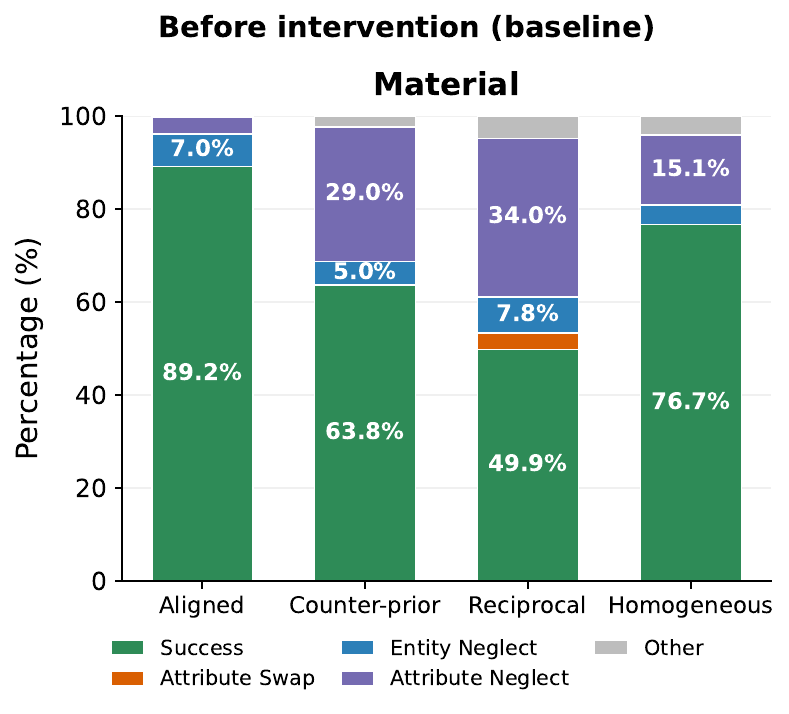}
    \includegraphics[width=0.49\textwidth]{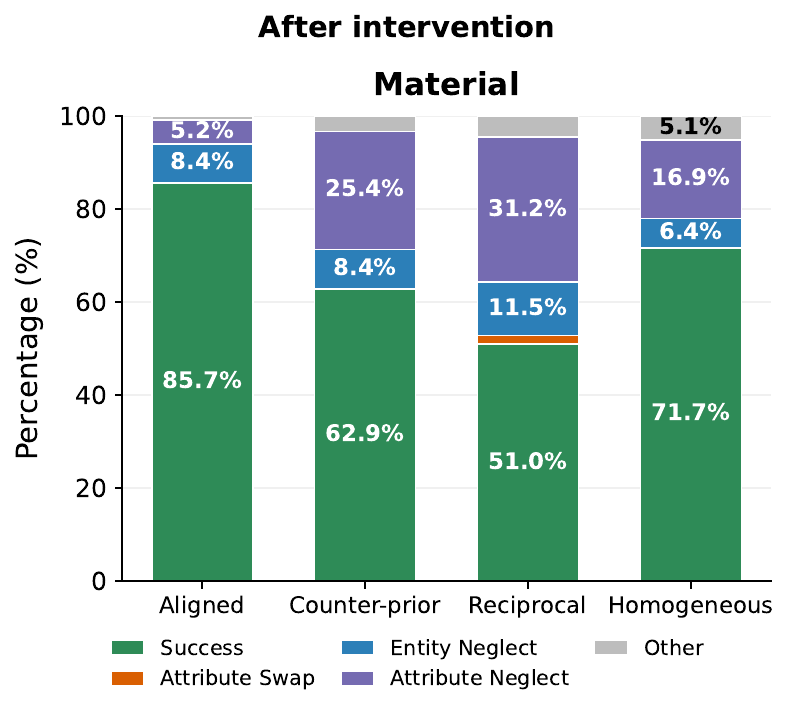}
    \caption{\textbf{Outcome distributions by regime in FLUX.1-dev.} Rows compare controlled colour and material; columns compare the baseline with selective steering. Each stacked bar sums to 100\% within one regime and includes all evaluated generations in that regime. Colours identify success, attribute swap, entity neglect, attribute neglect, and other outcomes, including unscorable cases. Regime definitions are given in \cref{app:benchmark-construction}.}
    \label{fig:d-flux-regimes}
\end{figure*}

\vspace{\baselineskip}
\noindent
\textbf{What happens to each initial outcome?}
\cref{fig:d-sd35-transitions,fig:d-sd35-material-transitions}
compare A\&E, SynGen, InitNO, ISAC, and our selective steering on our colour and material benchmarks, respectively. For our method, 74.3\% of baseline swaps, 56.6\% of
attribute-neglect failures, and 57.4\% of entity-neglect failures
become successful. At the same time, 90.8\% of baseline successes
remain successful. ISAC repairs 31.4\% of swaps, 29.0\% of
attribute-neglect failures, and 49.7\% of entity-neglect failures,
while retaining 91.6\% of baseline successes. A\&E and SynGen
retain about 93.3\% of baseline successes but repair only 1.8\%
of swaps; InitNO repairs 12.4\% of swaps. 

On material, our method and ISAC have nearly equal overall
success but different transitions. Our method repairs 54.0\%
of attribute-neglect failures, compared with 37.1\% for ISAC,
while retaining 91.9\% of baseline successes, compared with
94.9\% for ISAC. 


\vspace{\baselineskip}
\noindent
\textbf{Why steering may also repair neglect.}
The intervention was motivated by attribute swaps, but its
objective does not require a complete exchange before becoming
active. A noun is also penalized when it remains on its requested
side but falls within the target margin. Steering can therefore
reinforce a weakened assignment even when only one noun's
relationship to its attribute deteriorates.

One possible explanation for the neglect repairs is that
maintaining two distinct noun--attribute relationships also helps
retain the requested objects and their attributes during generation.
The update acts on the image latent and influences the subsequent
joint evolution of text and image representations, so its effects
can extend beyond the measured assignment geometry. The observed
repairs support this broader usefulness, although they do not
establish that steering works by restoring the particular support
or capacity measurements used by the detector.

\begin{figure*}[p]
    \centering
    \includegraphics[width=0.49\textwidth]{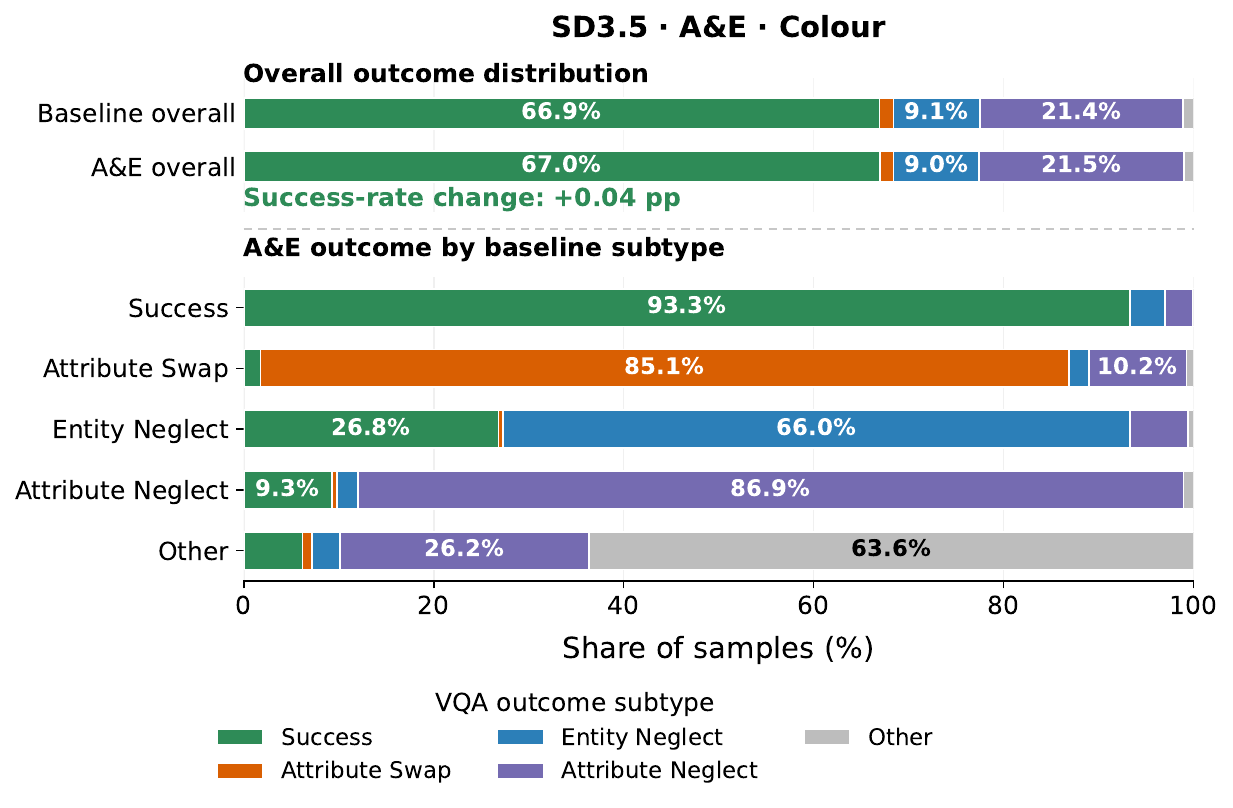}
    \includegraphics[width=0.49\textwidth]{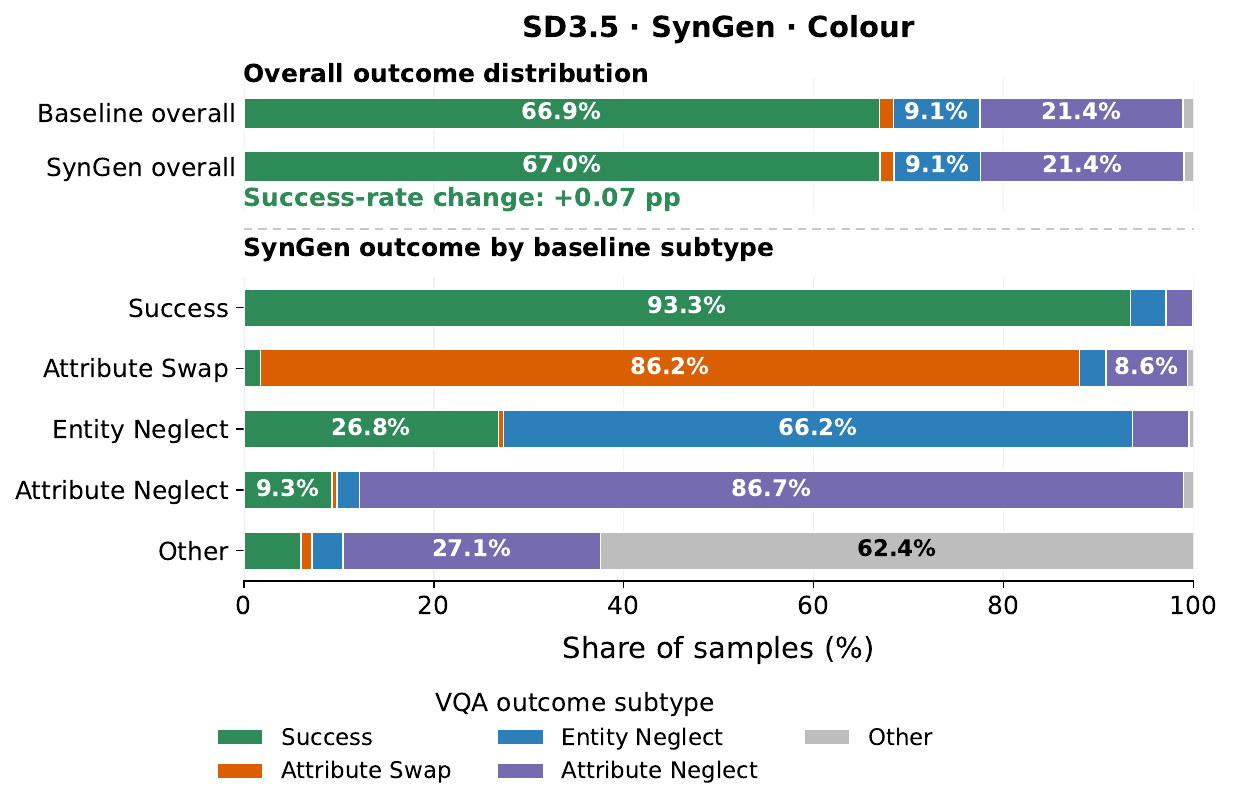}
    \includegraphics[width=0.49\textwidth]{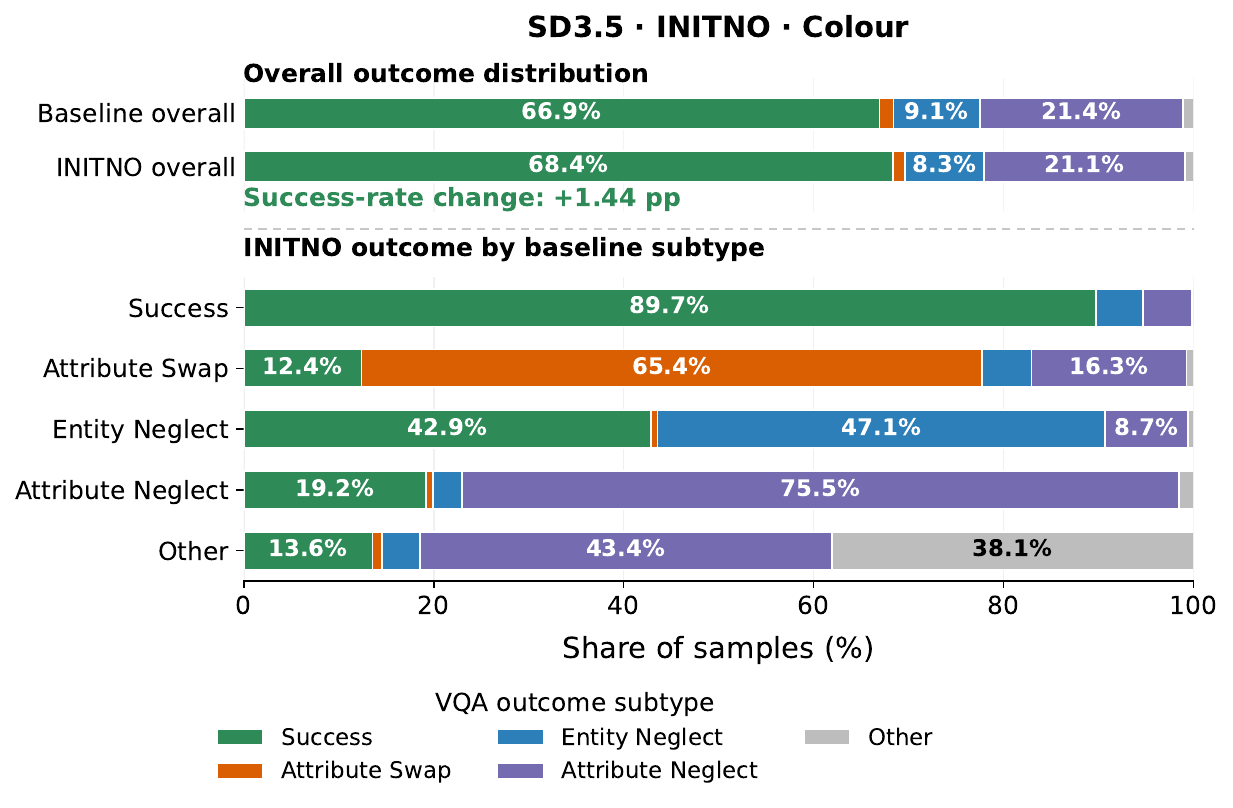}
    \includegraphics[width=0.49\textwidth]{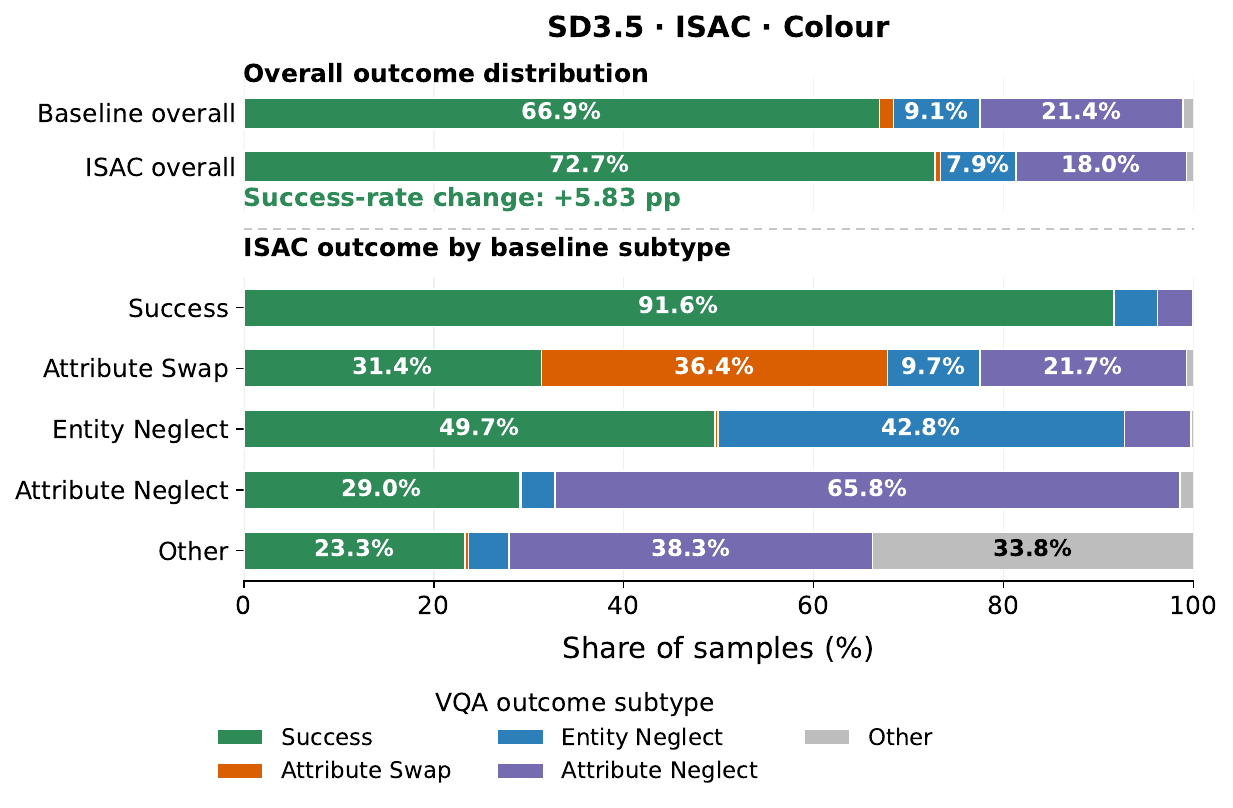}
    \includegraphics[width=0.49\textwidth]{figures/appendix/vqa_transition/SD3.5/True/colour/controlled_with_accuracy_summary.pdf}
    \caption{\textbf{SD3.5 controlled-colour transitions across methods.} Panels compare A\&E, SynGen, InitNO, ISAC, and our selective steering against the same unmodified SD3.5 generations. Each method uses the same 53,400 prompt--seed cases. Overall bars show the complete outcome distribution. Each baseline-outcome row is separately normalized to 100\%, so the success segment measures preservation for baseline successes and repair for baseline failures. The remaining segments show which failures persist or replace the original failure. Other includes unscorable outcomes.}
    \label{fig:d-sd35-transitions}
\end{figure*}

\begin{figure*}[p]
    \centering
    \includegraphics[width=0.49\textwidth]{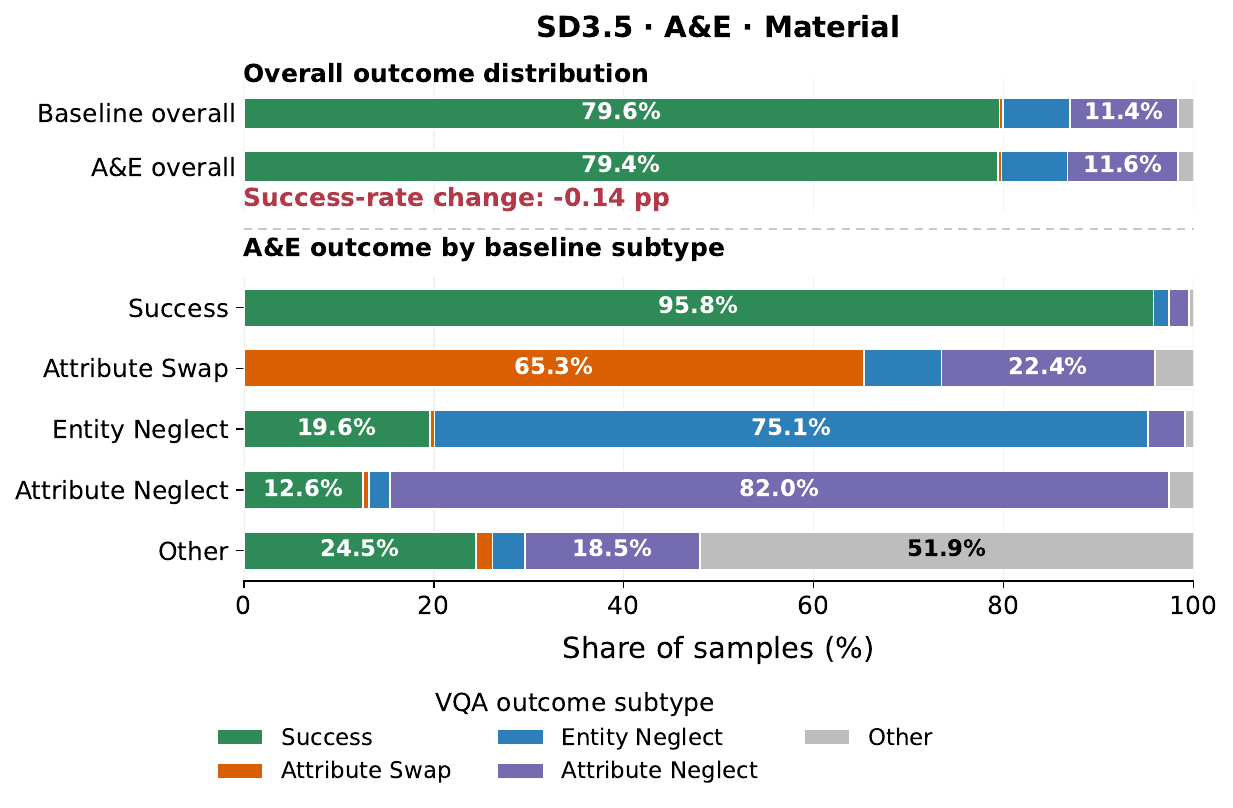}
    \includegraphics[width=0.49\textwidth]{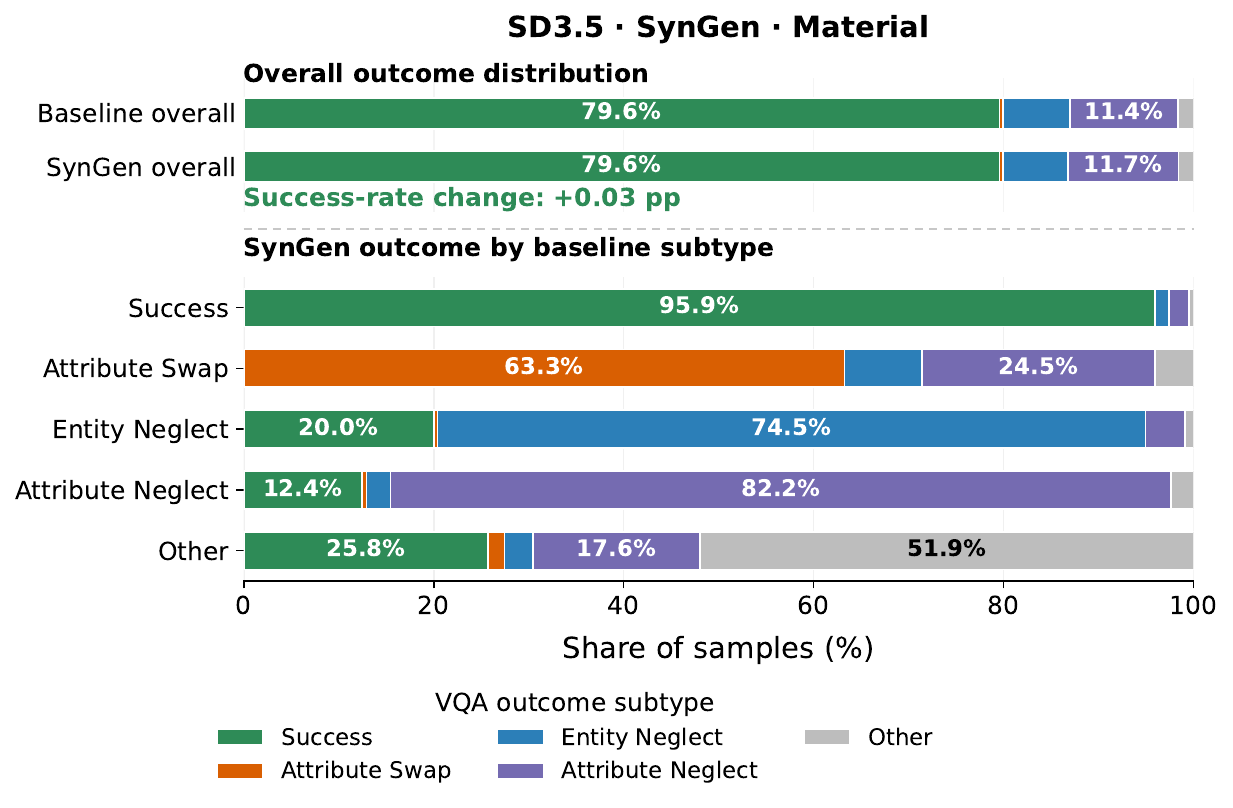}
    \includegraphics[width=0.49\textwidth]{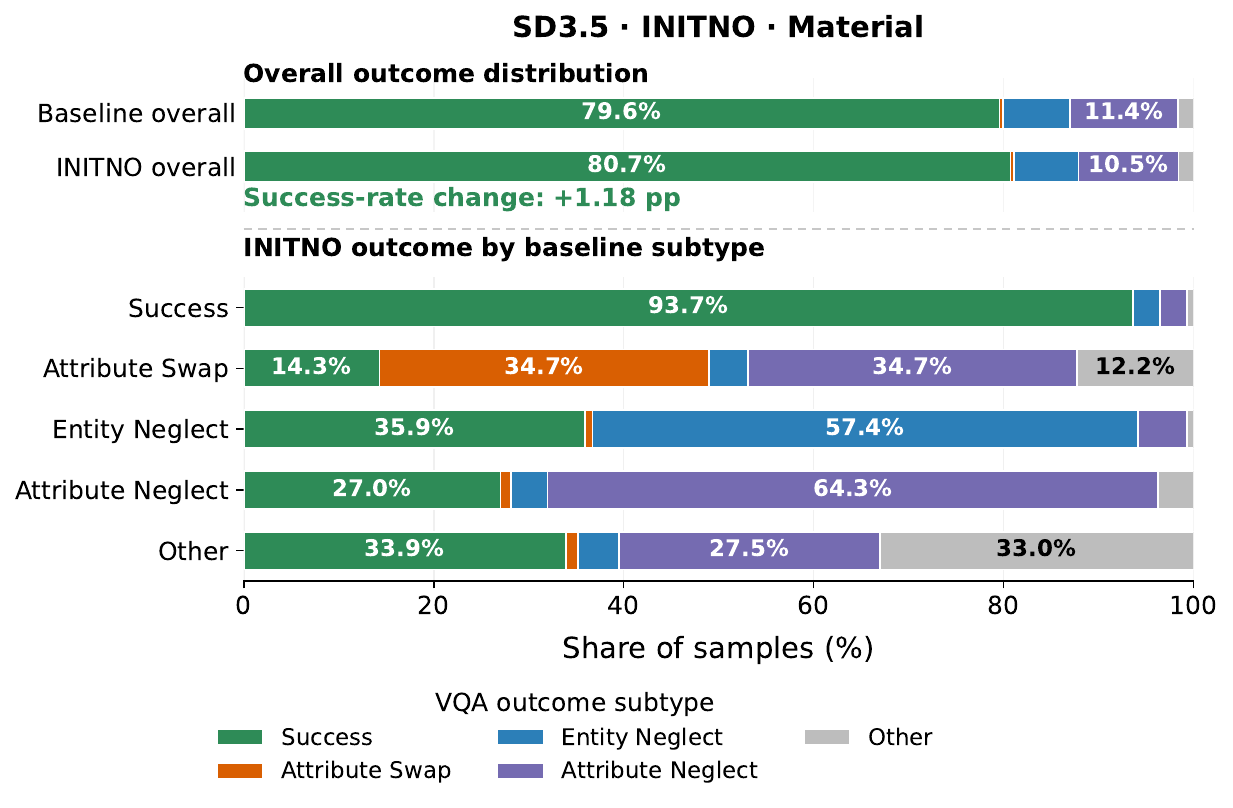}
    \includegraphics[width=0.49\textwidth]{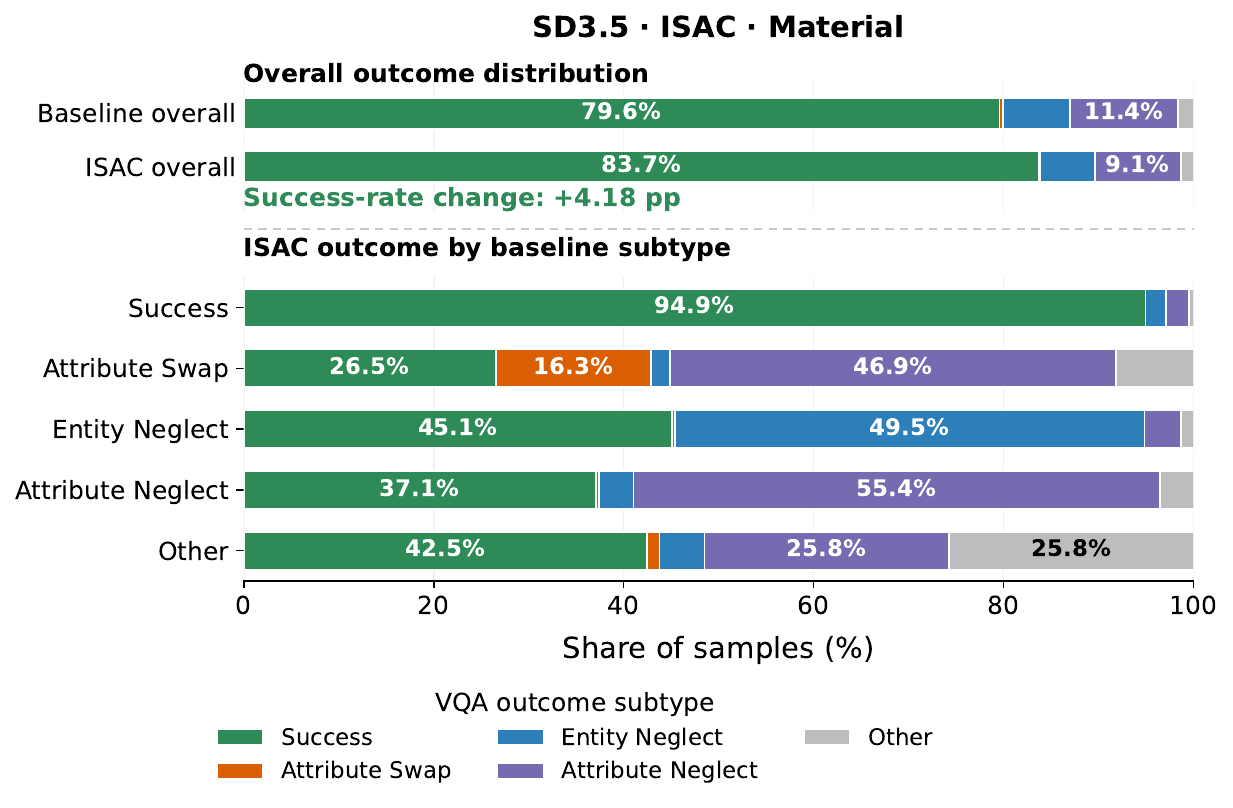}
    \includegraphics[width=0.49\textwidth]{figures/appendix/vqa_transition/SD3.5/True/material/controlled_with_accuracy_summary.pdf}
    \caption{\textbf{SD3.5 controlled-material transitions across methods.} Panels compare A\&E, SynGen, InitNO, ISAC, and our selective steering against the same unmodified SD3.5 generations. Each method uses the same 14,200 prompt--seed cases. Overall bars show the complete outcome distribution. Each baseline-outcome row is separately normalized to 100\%, so the success segment measures preservation for baseline successes and repair for baseline failures. The remaining segments show which failures persist or replace the original failure. Other includes unscorable outcomes.}
    \label{fig:d-sd35-material-transitions}
\end{figure*}

\begin{figure*}[p]
    \centering

    \includegraphics[width=0.49\textwidth]
    {figures/appendix/vqa_transition/FLUX/True/colour/controlled_with_accuracy_summary.pdf}%
    \hfill
    \includegraphics[width=0.49\textwidth]
    {figures/appendix/vqa_transition/FLUX/True/material/controlled_with_accuracy_summary.pdf}

    \par\vspace{12pt}

    \includegraphics[width=0.49\textwidth]
    {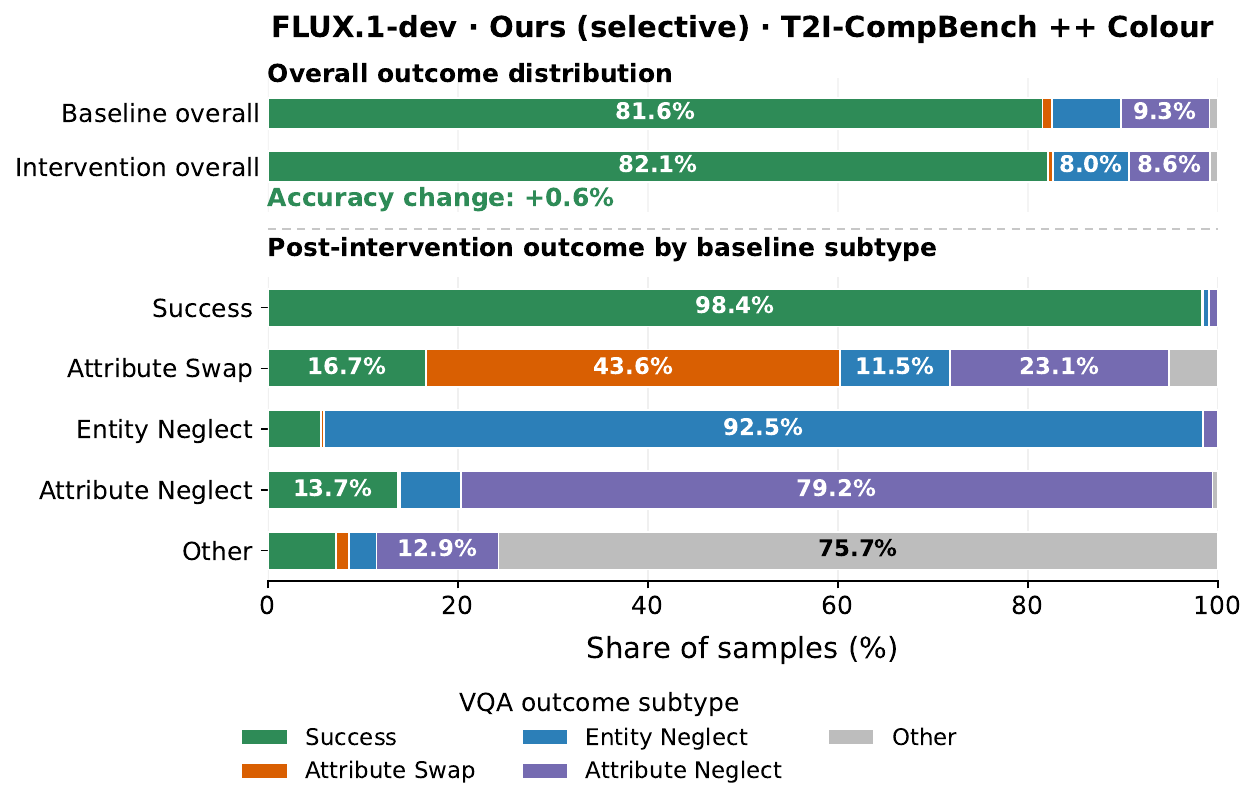}%
    \hfill
    \includegraphics[width=0.49\textwidth]
    {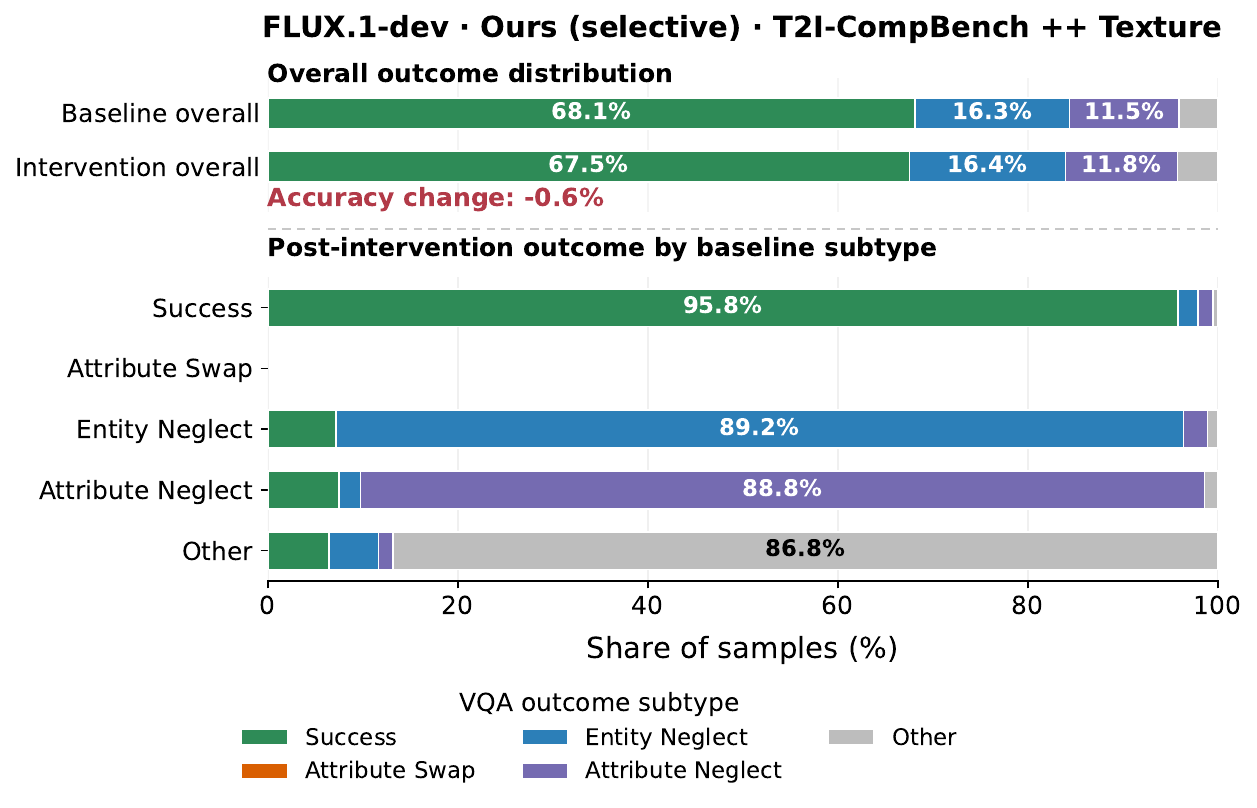}

    \caption{
    \textbf{Outcome transitions under selective steering
    in FLUX.1-dev.}
    The upper row shows controlled colour (left; 53,400 cases)
    and material (right; 14,200 cases).
    The lower row shows T2I-CompBench++ colour
    (left; 7,930 cases) and texture (right; 8,000 cases).
    Each panel compares baseline and selective steering on
    the same prompt--seed cases.
    Overall bars use the complete evaluation set.
    Each transition row is normalized within its baseline
    outcome category, so its success segment measures
    preservation for baseline successes and repair for failures.
    Other includes unscorable outcomes.
    An empty category contains no baseline cases and has
    no defined conditional percentage.
    }
    \label{fig:d-flux-transitions}
\end{figure*}

\subsection{Transfer to T2I-CompBench++}
\label{app:compbench-results}

\cref{tab:d-compbench-success} reports results on colour and
texture prompts using the same backbone-specific steering settings.
On SD3.5, selective steering changes colour success from 87.02\%
to 87.15\% and texture success from 82.11\% to 82.16\%.
These gains are small, and both InitNO and ISAC achieve higher
success on these sets. On FLUX, colour improves from 81.55\%
to 82.12\%, while texture decreases from 68.13\% to 67.54\%.
Selectivity consistently performs better than unconditional
steering, but the controlled-colour improvements do not carry
over at the same scale.

\begin{table}[t]
    \centering
    \small
    \caption{T2I-CompBench++ compositional success (\%) under our
    common Qwen-based evaluation. Colour uses 7,930 images and
    texture uses 8,000 images per method and model. These are not
    official BLIP-based T2I-CompBench++ scores.}
    \label{tab:d-compbench-success}
    \begin{tabular}{lrr}
        \toprule
        Method & Colour & Texture \\
        \midrule
        \multicolumn{3}{l}{\textbf{SD3.5 Medium}} \\
        Baseline & 87.02 & 82.11 \\
        A\&E & 86.61 & 82.43 \\
        SynGen & 87.12 & 82.09 \\
        InitNO & 87.92 & 83.11 \\
        ISAC & 88.89 & 84.25 \\
        Ours, unconditional & 85.07 & 81.03 \\
        Ours, selective & 87.15 & 82.16 \\
        \midrule
        \multicolumn{3}{l}{\textbf{FLUX.1-dev}} \\
        Baseline & 81.55 & 68.13 \\
        Ours, unconditional & 76.25 & 65.13 \\
        Ours, selective & 82.12 & 67.54 \\
        \bottomrule
    \end{tabular}
\end{table}

\cref{fig:d-compbench-transitions,fig:d-compbench-texture-methods}
compare the five SD3.5 methods on colour and texture using the
same transition layout as the controlled benchmark.
The lower row of \cref{fig:d-flux-transitions} shows selective
steering in FLUX on T2I-CompBench++. In SD3.5 colour, selective
steering repairs 43.6\% of baseline attribute-neglect failures,
compared with 38.7\% for ISAC, but retains only 93.8\% of
baseline successes, compared with 96.8\% for ISAC. The same
trade-off appears on texture: our method repairs 50.6\% of
entity-neglect failures versus 44.6\% for ISAC, but retains
89.5\% of baseline successes versus 93.1\%. Because the baseline
already succeeds on most images, losing a relatively small
fraction of those successes can offset many repairs. This
explains why visible corrections need not produce a large
overall improvement.

\begin{figure*}[p]
    \centering
    \includegraphics[width=0.49\textwidth]{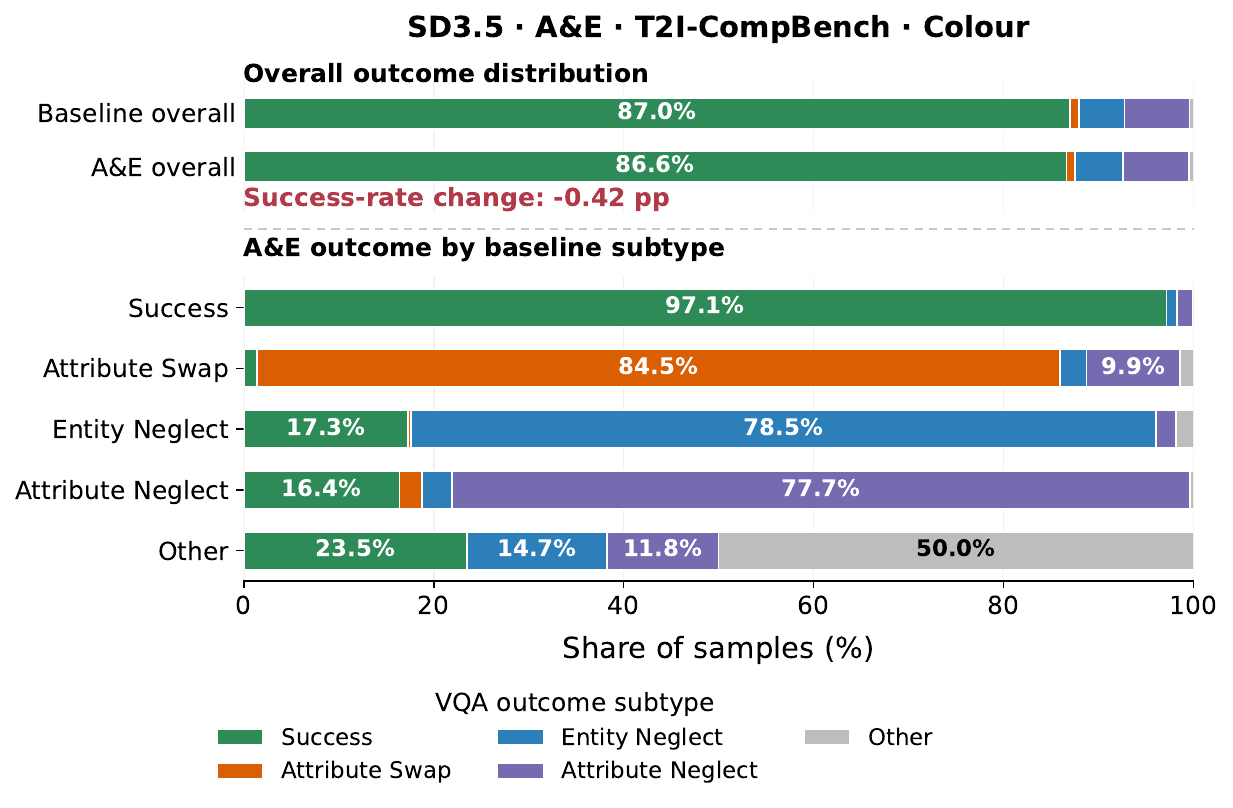}
    \includegraphics[width=0.49\textwidth]{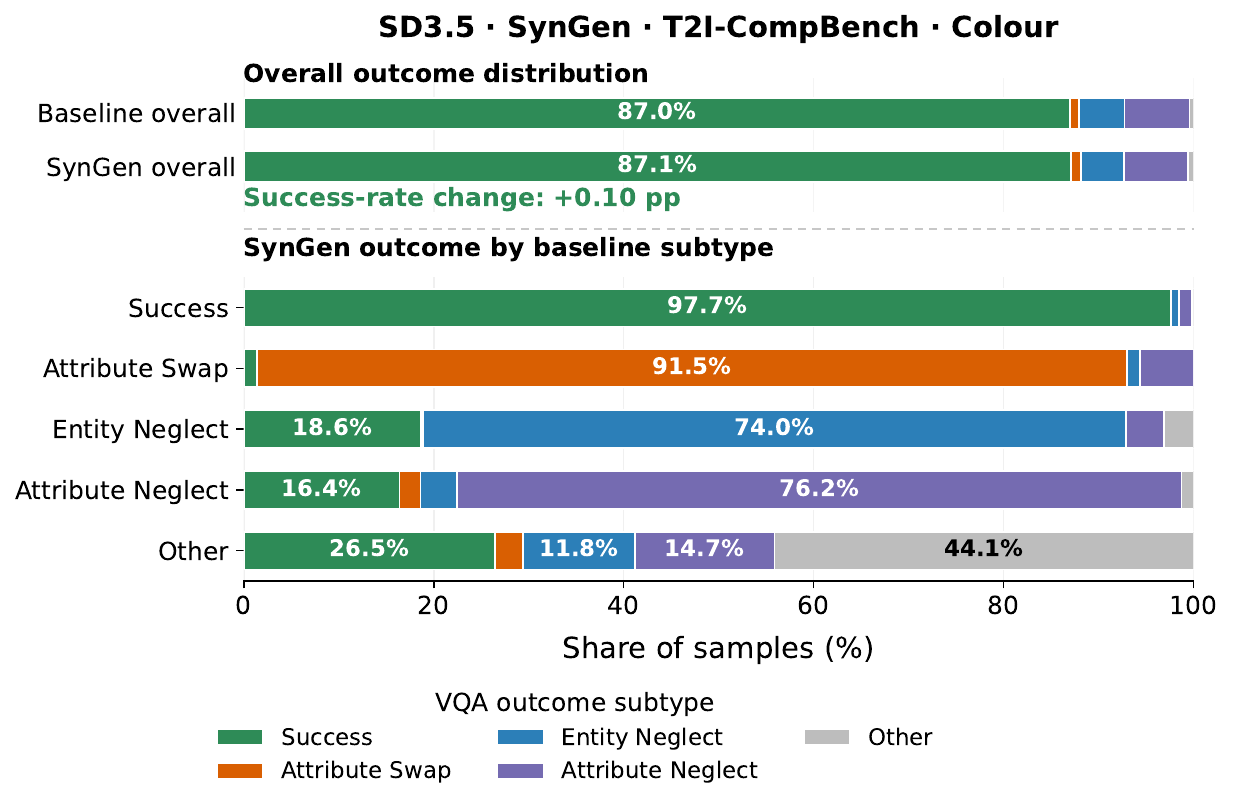}
    \includegraphics[width=0.49\textwidth]{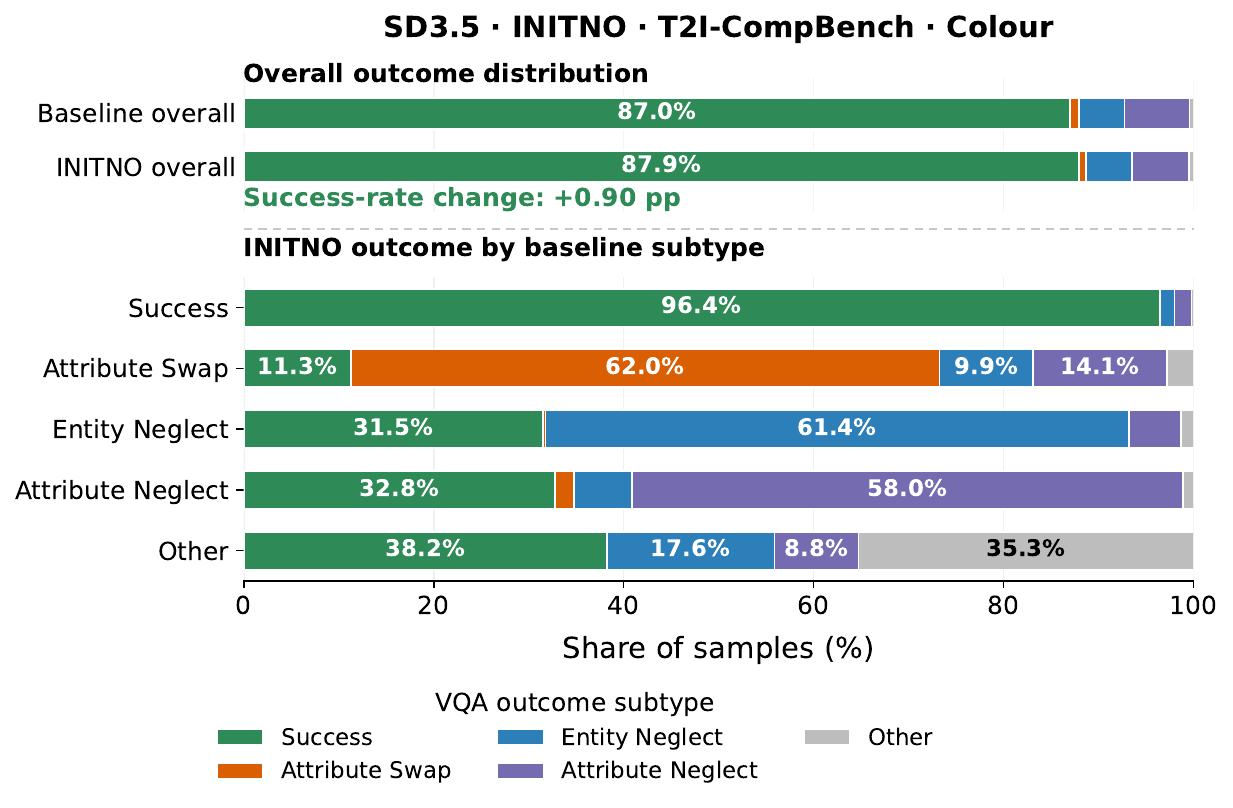}
    \includegraphics[width=0.49\textwidth]{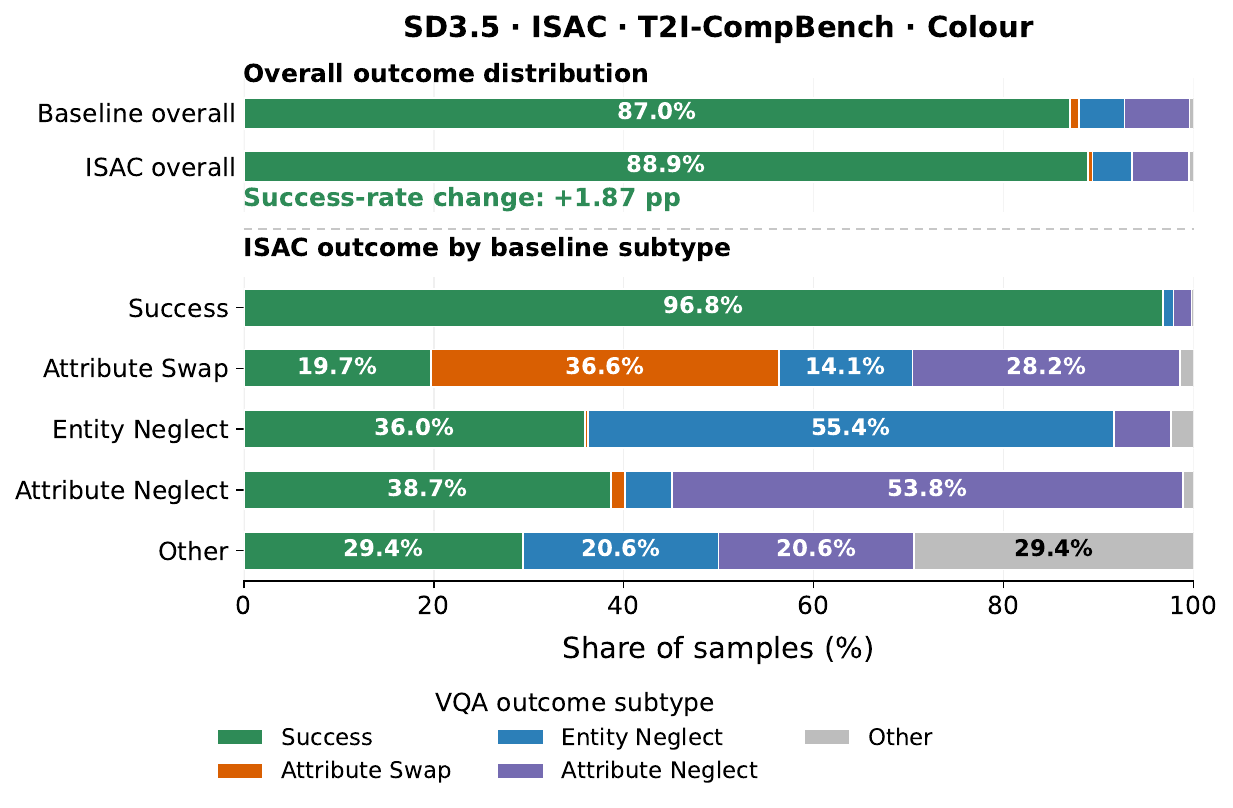}
    \includegraphics[width=0.49\textwidth]{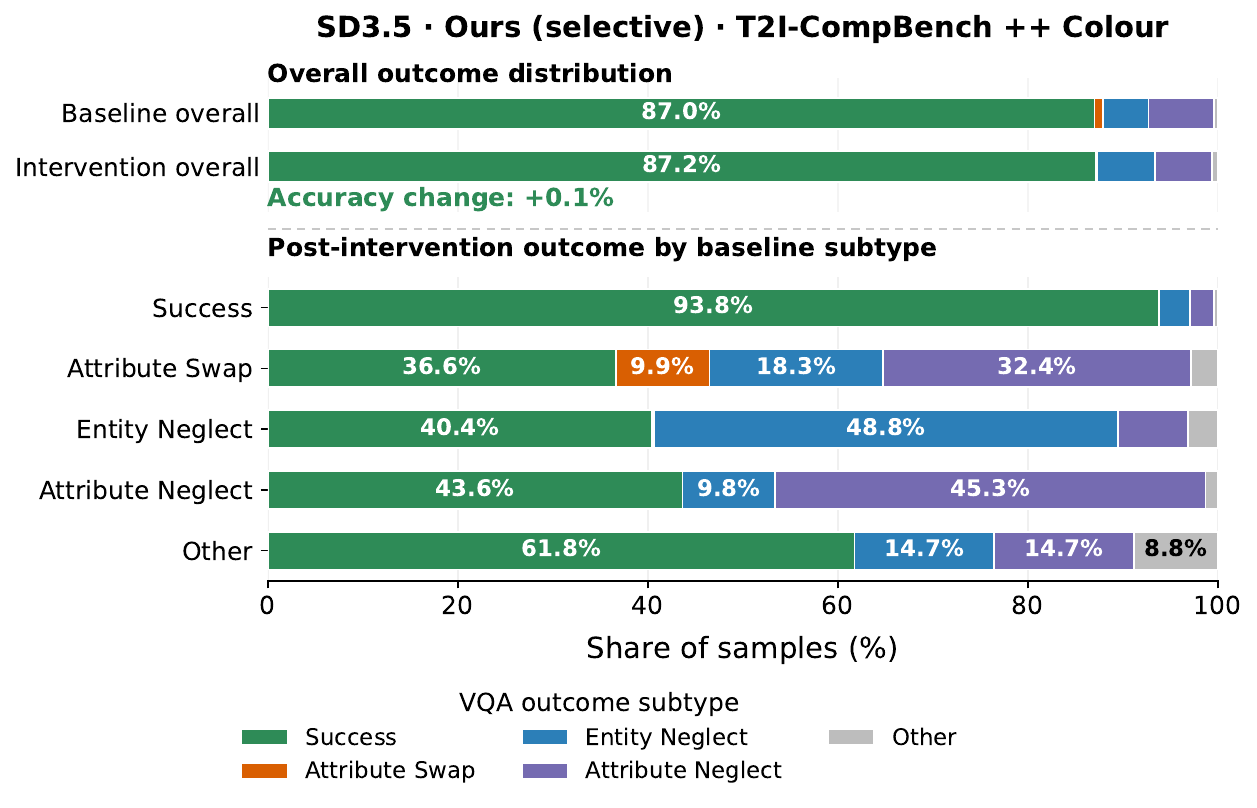}
    \caption{\textbf{SD3.5 T2I-CompBench++ colour transitions across methods.} Panels compare A\&E, SynGen, InitNO, ISAC, and our selective steering against the same unmodified SD3.5 generations. Each method uses the same 7,930 prompt--seed cases. Overall bars show the complete outcome distribution. Each baseline-outcome row is separately normalized to 100\%, so the success segment measures preservation for baseline successes and repair for baseline failures. The remaining segments show which failures persist or replace the original failure. Other includes unscorable outcomes.}
    \label{fig:d-compbench-transitions}
\end{figure*}

\begin{figure*}[p]
    \centering
    \includegraphics[width=0.49\textwidth]{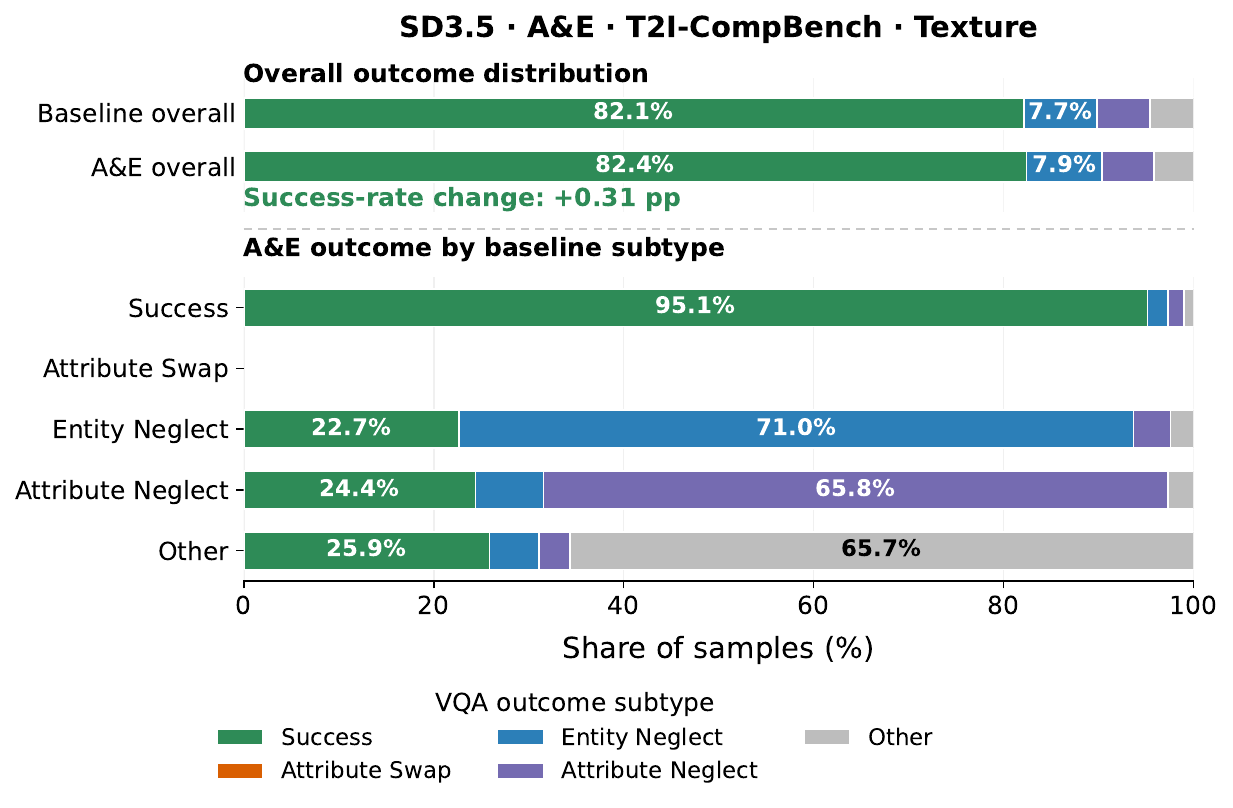}
    \includegraphics[width=0.49\textwidth]{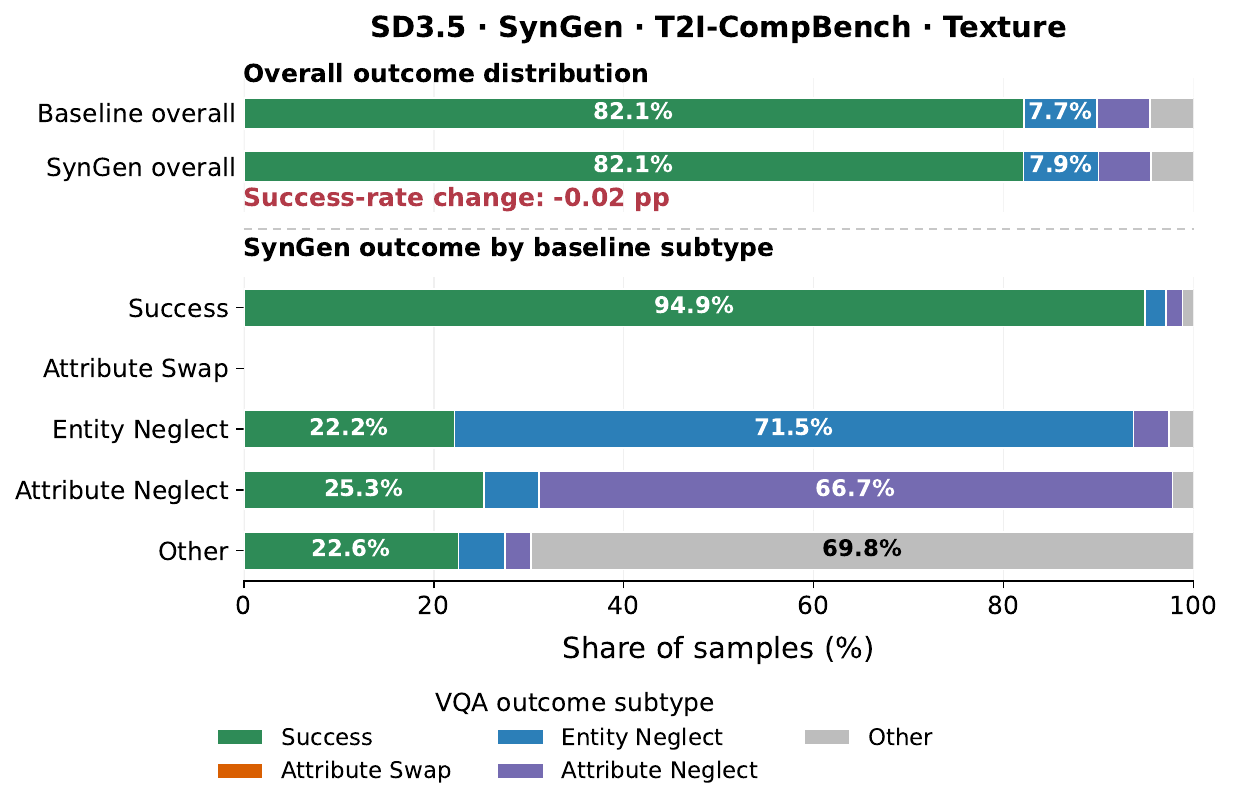}
    \includegraphics[width=0.49\textwidth]{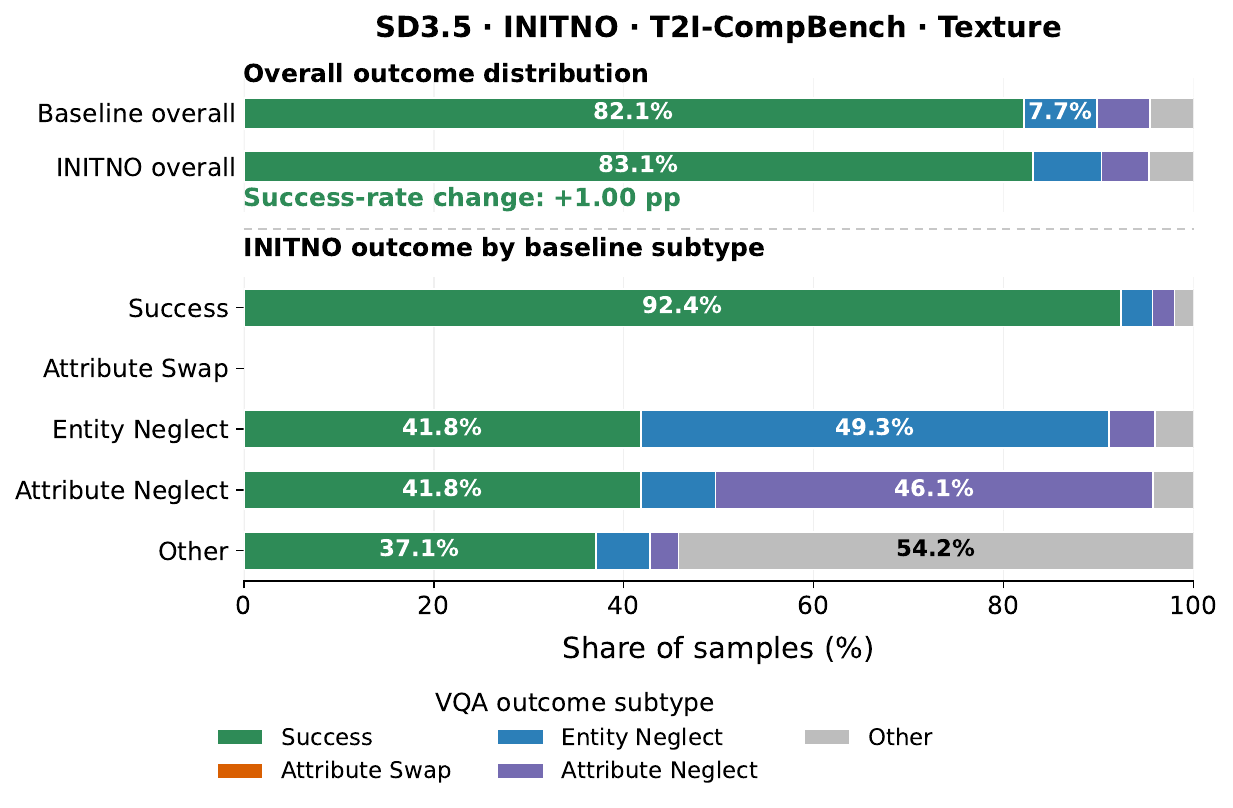}
    \includegraphics[width=0.49\textwidth]{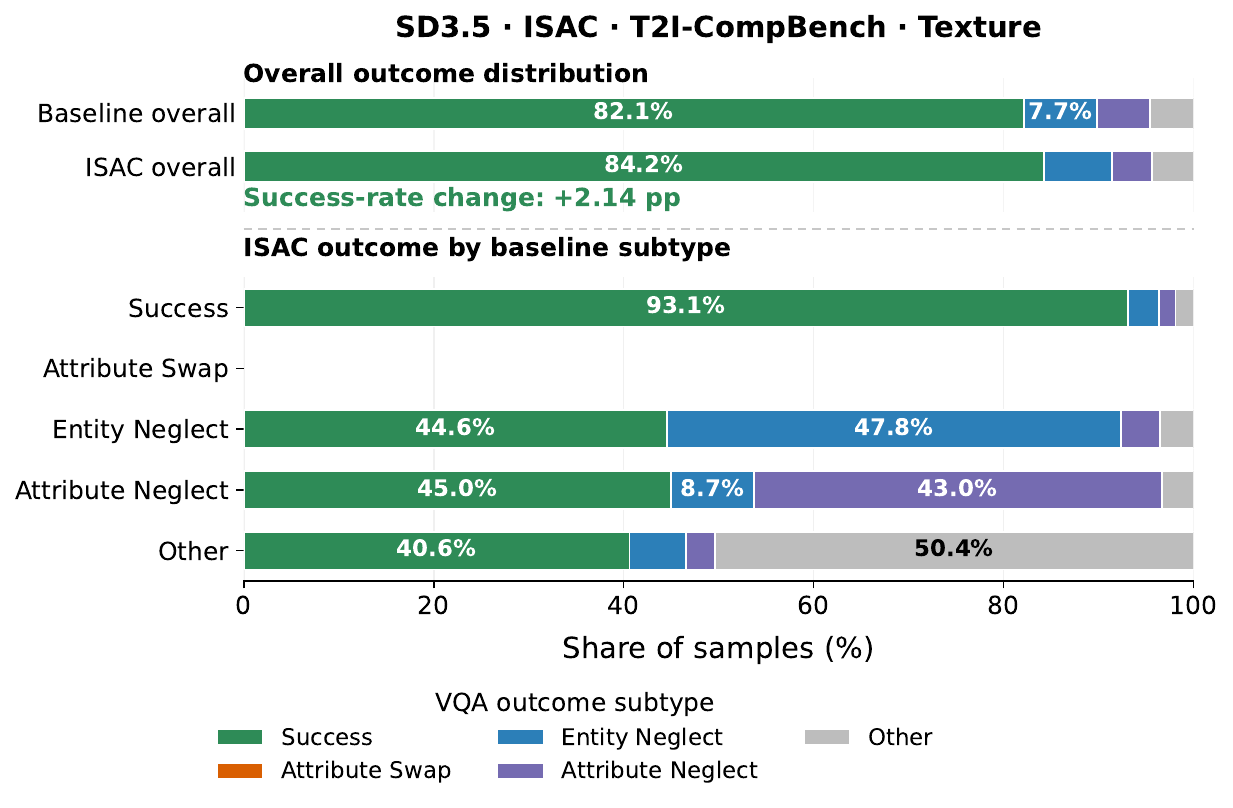}
    \includegraphics[width=0.49\textwidth]{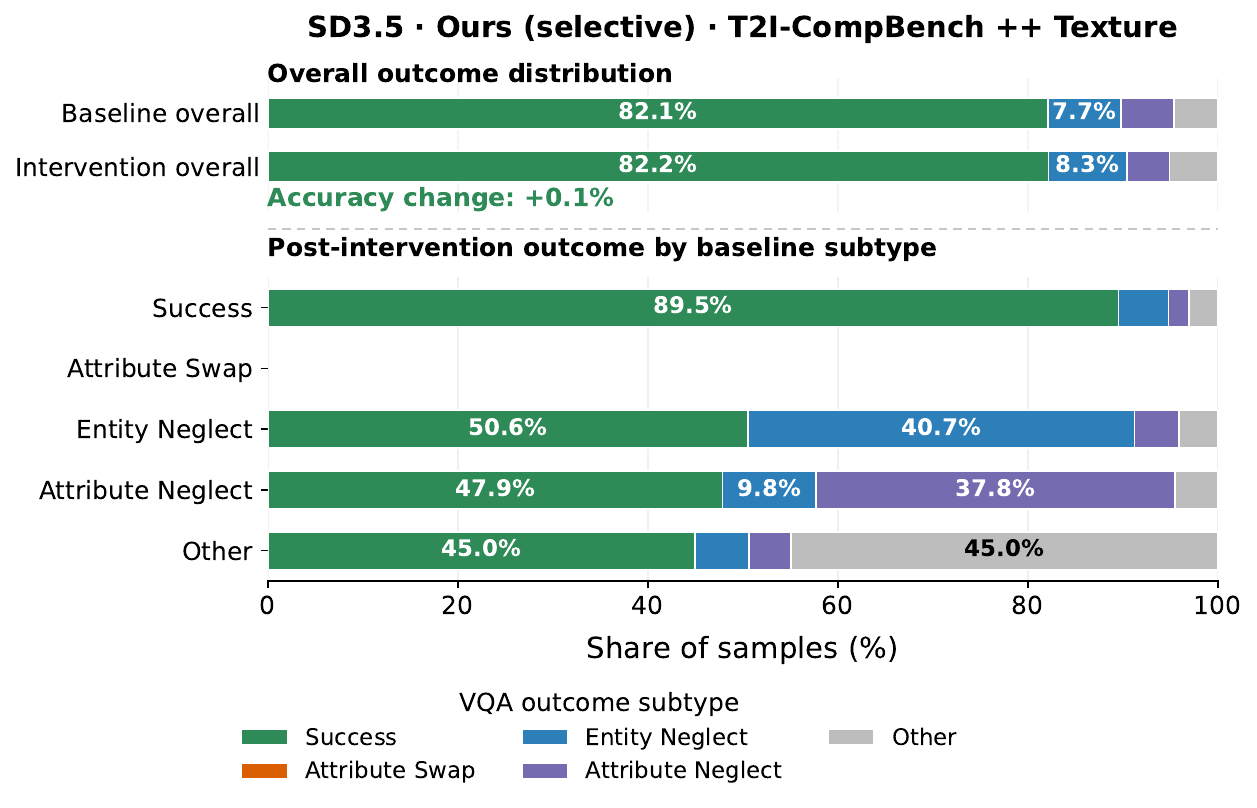}
    \caption{\textbf{SD3.5 T2I-CompBench++ texture transitions across methods.} Panels compare A\&E, SynGen, InitNO, ISAC, and our selective steering against the same unmodified SD3.5 generations. Each method uses the same 8,000 prompt--seed cases. Overall bars show the complete outcome distribution. Each baseline-outcome row is separately normalized to 100\%, so the success segment measures preservation for baseline successes and repair for baseline failures. The remaining segments show which failures persist or replace the original failure. Other includes unscorable outcomes. An empty category contains no baseline cases and has no defined conditional percentage.}
    \label{fig:d-compbench-texture-methods}
\end{figure*}

\subsection{Directional Intervention Controls}
\label{app:directional-controls}

The transition results show that steering changes final outcomes.
We also test whether the direction of the change matters.
Using SD3.5 colour, we take all 3,003
baseline-successful generations from the
reciprocal regime, covering the 53 prompts
with at least one successful generation. The prompt and seed remain
fixed, and the detector is disabled for this experiment.

\vspace{\baselineskip}
\noindent
\textbf{Crossed target and random direction.}
The crossed-target control reverses the requested sides of the
two nouns: for ``a yellow strawberry and a red banana,'' it
encourages strawberry toward red and banana toward yellow.
The comparison uses a random axis orthogonal to the attribute
axis and matched to its norm. We compare update strengths
$\alpha\in\{1,3,5\}$ for both controls on the same generations.
All settings use step-0 anchors, intervention steps~1--10, and
margin fraction~0.8. 

\cref{tab:d-directional-controls} reports the final outcomes at
each strength. Stronger steering reduces the fraction of retained
successes in both controls, but the resulting failures differ.
For the crossed target, the swap rate rises from 26.57\% at
$\alpha=1$ to 56.31\% at $\alpha=3$ and 62.10\% at $\alpha=5$.
The random-axis swap rates are 4.60\%, 8.03\%, and 8.79\%,
respectively; entity and attribute neglect are more common than
swaps at every tested strength. Thus, crossed-target steering produces more swaps than the
random-axis control at each matched strength. This supports a
directional connection between the manipulated assignment
geometry and the final binding, beyond showing that stronger
latent perturbations disrupt more images. The controls also
produce other failures, so reversing the target does not always
yield a clean swap.

\begin{table*}[t]
    \centering
    \small
    \caption{Final outcomes (\%) when intervening on the same
    3,003 baseline-successful reciprocal colour generations in
    SD3.5, comparing crossed-target and random-axis steering at
    each update strength $\alpha$. Steering times and margin
    fraction are fixed. Percentages use all 3,003 generations
    in each row. Other includes unscorable outcomes.}
    \label{tab:d-directional-controls}
    \begin{tabular}{rlrrrrr}
        \toprule
        $\alpha$ & Control & Success & Attribute swap & Attribute neglect & Entity neglect & Other \\
        \midrule
        1 & Crossed target & 42.52 & 26.57 & 23.08 & 7.39 & 0.43 \\
        1 & Random axis & 75.69 & 4.60 & 8.69 & 10.76 & 0.27 \\
        \midrule
        3 & Crossed target & 15.55 & 56.31 & 20.21 & 6.86 & 1.07 \\
        3 & Random axis & 60.51 & 8.03 & 13.79 & 17.32 & 0.37 \\
        \midrule
        5 & Crossed target & 10.89 & 62.10 & 15.88 & 9.66 & 1.47 \\
        5 & Random axis & 50.65 & 8.79 & 14.95 & 25.04 & 0.57 \\
        \bottomrule
    \end{tabular}
\end{table*}


\vspace{\baselineskip}
\noindent
\textbf{Does steering help more than generating another sample?}
A failed generation may improve simply because a different seed
produces a more suitable image. We therefore compare selective
steering with retrying the same prompt in SD3.5, while keeping
the current scout and its decisions fixed.

For \emph{scout-and-reseed}, an unflagged generation keeps its
original outcome. A flagged generation is replaced by a
uniformly selected different seed of the same prompt.
We also consider up to $k$ attempts: accept the first generation
that the scout does not flag, or accept the final attempt if
all attempts are flagged. Here, $k$ includes the original
generation, so $k=2$ is the same as reseeding once.
Replacement seeds are drawn without replacement within each
sequence. The scout alone determines acceptance; VQA labels
are used only to evaluate the accepted image.

We use all 53,400 controlled-colour and 14,200 controlled-material
generations, including homogeneous prompts, with 100 seeds
per prompt. Retry success is calculated exactly over the
available alternative seeds, rather than estimated through
random simulations. These values report the expected performance of
the retry policies over the available seed pools. Other and unscorable outcomes count as non-successes. This comparison evaluates compositional success
rather than performance under matched inference cost.

\cref{tab:d-sd35-reseed-success} shows that selective steering
achieves higher overall success than up to four scout-filtered
attempts on both attributes: 79.74\% versus 72.91\% for colour,
and 83.77\% versus 81.86\% for material. These results support the
practical value of steering beyond using the scout to request
another sample.

\begin{table}[t]
    \centering
    \small
    \setlength{\tabcolsep}{5pt}
    \caption{
    \textbf{Selective steering versus retrying in SD3.5.}
    Entries are success percentages on the full controlled
    benchmarks. Retry policies use the same scout as selective
    steering. The attempt limit includes the original generation;
    reseeding once is therefore $k=2$.
    Retry entries are exact expectations over the saved
    same-prompt seed pools.
    }
    \label{tab:d-sd35-reseed-success}
    \begin{tabular}{lrr}
        \toprule
        Method & Colour & Material \\
        \midrule
        Baseline                    & 66.92 & 79.56 \\
        ISAC                        & 72.75 & 83.73 \\
        Ours, selective             & \textbf{79.74} & \textbf{83.77} \\
        \midrule
        Scout-and-reseed ($k=2$)     & 69.83 & 80.75 \\
        Scout-filtered retry ($k=3$) & 71.65 & 81.42 \\
        Scout-filtered retry ($k=4$) & 72.91 & 81.86 \\
        \bottomrule
    \end{tabular}
\end{table}

\subsection{Qualitative Comparisons}
\label{app:qualitative-results}

We compare visually inspected examples using the same prompt and
seed across methods. Each row corresponds to one prompt, and
matching grid positions use the same seed in every method column.
SD3.5 comparisons include the baseline, A\&E, SynGen, InitNO,
ISAC, and our intervention; FLUX comparisons include the baseline
and our intervention. The examples therefore illustrate the effect of steering on
individual generations. 

\vspace{\baselineskip}
\noindent
\textbf{SD3.5: controlled colour and material.}
\cref{fig:d-qualitative-sd35-colour,fig:d-qualitative-sd35-material}
show four prompts per attribute, with four matched seeds per
prompt. The colour examples illustrate corrections to attribute
assignments and recovery of omitted objects. For example,
steering changes the familiar red strawberry and yellow banana
into the requested yellow strawberry and red banana.
The material examples show more distinct requested surface
appearances. Comparison methods also improve some examples,
and their relative benefit varies across seeds.

\begin{figure*}[p]
    \centering
    \includegraphics[
        width=\textwidth,
        height=0.80\textheight,
        keepaspectratio
    ]{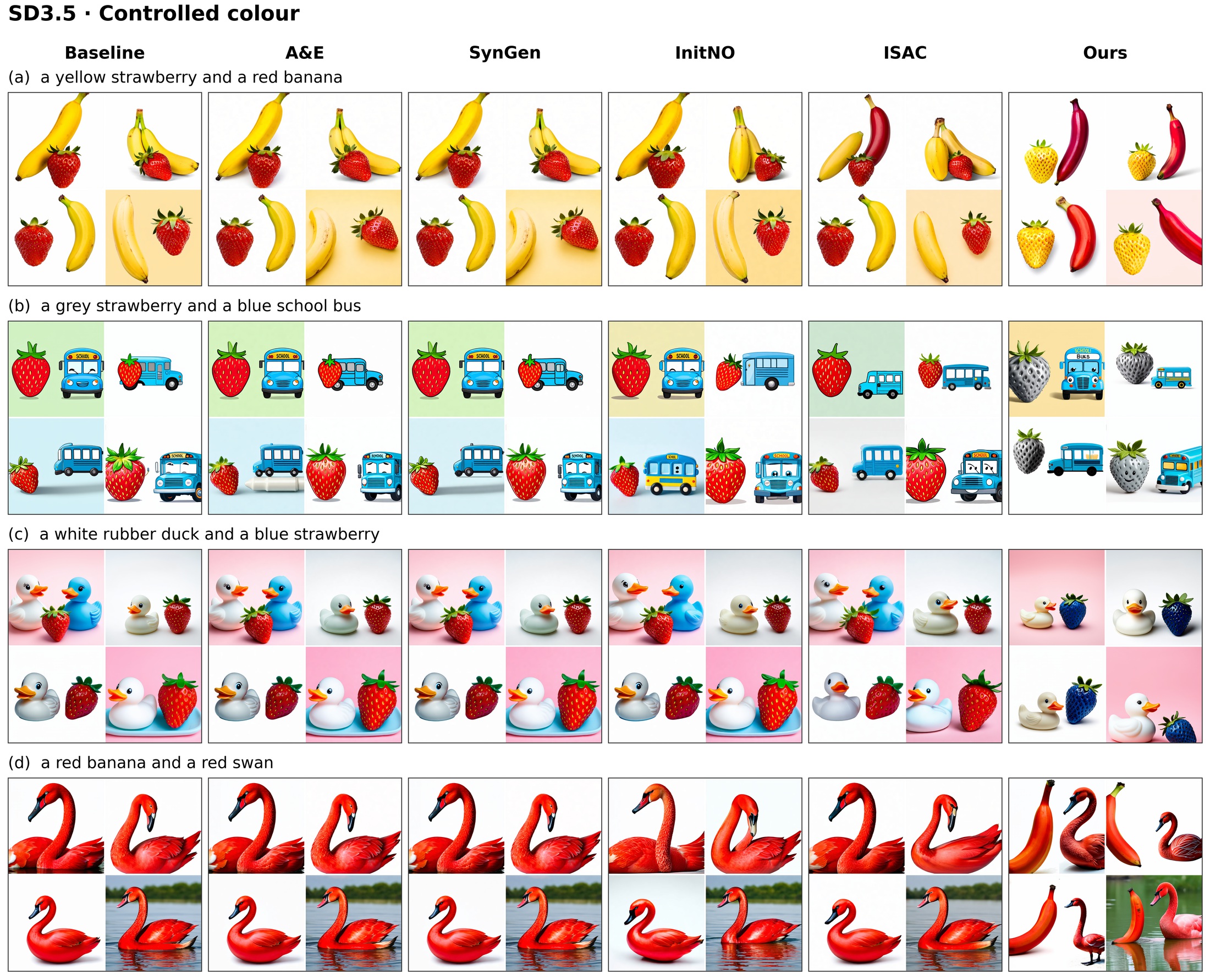}
    \caption{\textbf{SD3.5 controlled-colour examples.}
    Rows show four prompts; columns compare the baseline,
    A\&E, SynGen, InitNO, ISAC, and our selective steering.
    Each bordered $2\times2$ grid contains four seeds, matched
    by position across methods. Examples include corrected
    colour assignments and recovery of a missing object.}
    \label{fig:d-qualitative-sd35-colour}
    \label{fig:d-qualitative-methods}
\end{figure*}

\begin{figure*}[p]
    \centering
    \includegraphics[
        width=\textwidth,
        height=0.80\textheight,
        keepaspectratio
    ]{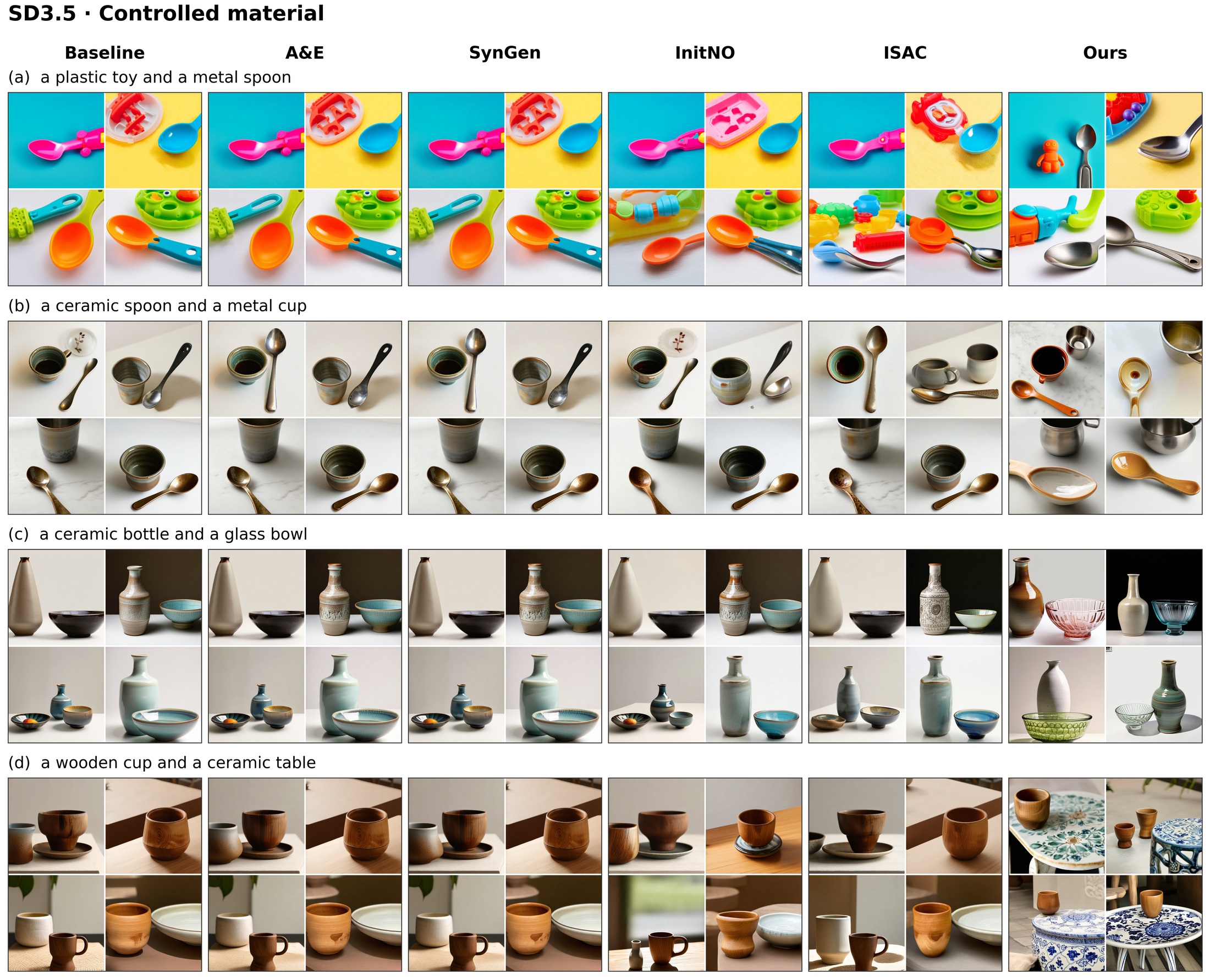}
    \caption{\textbf{SD3.5 controlled-material examples.}
    Four prompts are compared across the same six methods as
    in \cref{fig:d-qualitative-sd35-colour}. Each $2\times2$
    grid contains four matched seeds. Ours uses selective
    steering. The examples show changes in material appearance
    for objects including spoons, vessels, and tables.}
    \label{fig:d-qualitative-sd35-material}
\end{figure*}

\vspace{\baselineskip}
\noindent
\textbf{FLUX: controlled colour and material.}
\cref{fig:d-qualitative-flux-colour,fig:d-qualitative-flux-material}
show six colour prompts and five material prompts, each with
eight matched seeds. The examples illustrate corrections to
colour, object presence, and material appearance.
These selected repairs coexist with the lower overall FLUX
material success in \cref{tab:d-controlled-success}: they show
cases where steering helps, while the full evaluation measures
its net effect.

\begin{figure*}[p]
    \centering
    \includegraphics[
        width=\textwidth,
        height=0.80\textheight,
        keepaspectratio
    ]{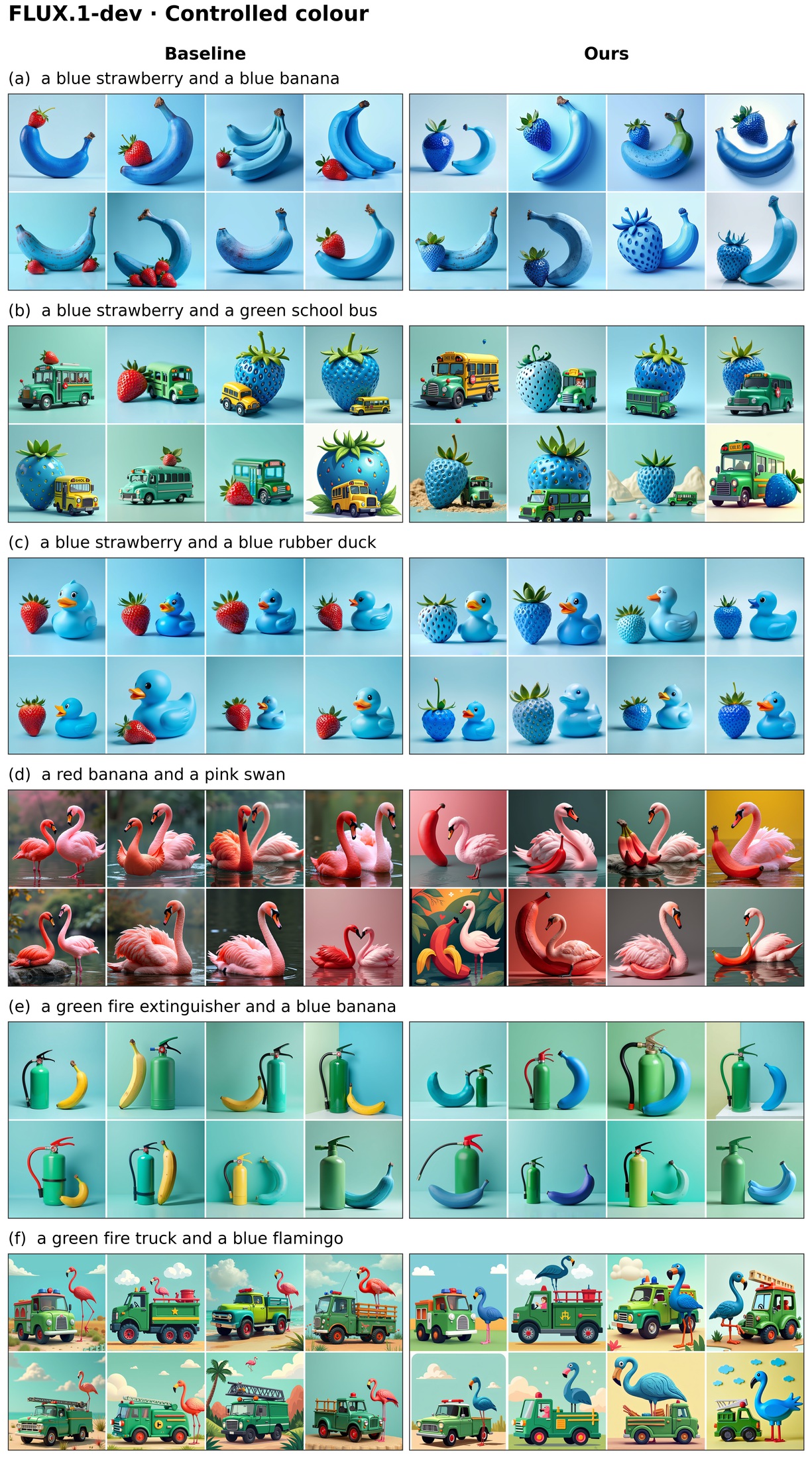}
    \caption{\textbf{FLUX controlled-colour examples.}
    Six prompts compare the baseline on the left with
    selective steering on the right. Each bordered
    $2\times4$ grid contains eight matched seeds, arranged
    from left to right across the top row and then the bottom
    row. The examples include changes to requested colours
    and object presence.}
    \label{fig:d-qualitative-flux-colour}
    \label{fig:d-qualitative-transfer}
\end{figure*}

\begin{figure*}[p]
    \centering
    \includegraphics[
        width=\textwidth,
        height=0.80\textheight,
        keepaspectratio
    ]{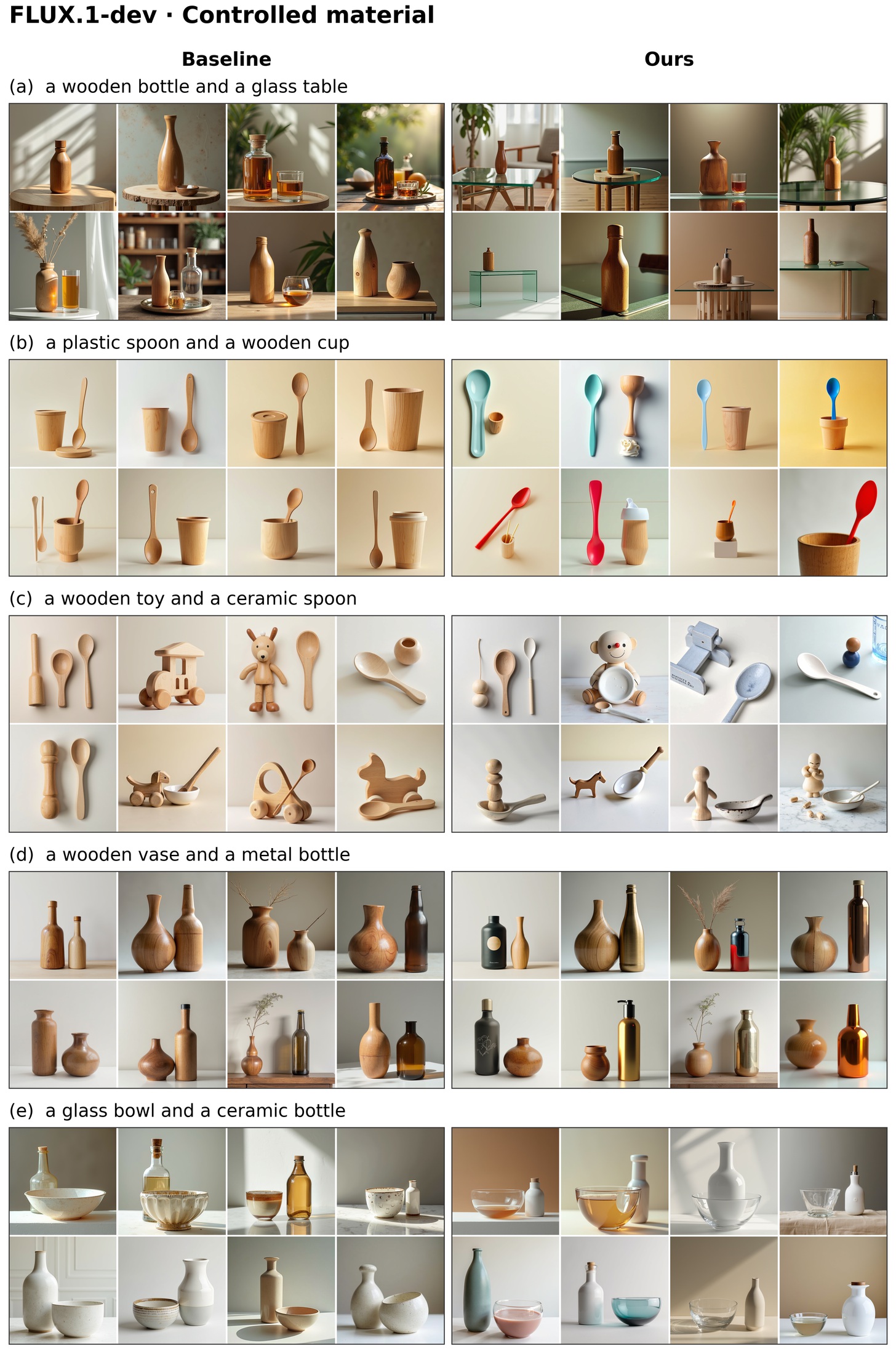}
    \caption{\textbf{FLUX controlled-material examples.}
    Five prompts compare the baseline with selective
    steering. Each $2\times4$ grid contains eight matched
    seeds, using the ordering in
    \cref{fig:d-qualitative-flux-colour}. The examples show
    changes to requested material combinations across
    vessels, utensils, toys, and furniture.}
    \label{fig:d-qualitative-flux-material}
\end{figure*}

\vspace{\baselineskip}
\noindent
\textbf{SD3.5: T2I-CompBench++ colour and texture.}
\cref{fig:d-qualitative-sd35-compbench-colour,fig:d-qualitative-sd35-compbench-texture}
show four colour prompts and three texture prompts, with four
matched seeds each. Corrections can involve object identity
as well as colour: a requested kiwi becomes more recognisable
instead of resembling a second apple. The texture examples
show separation of requested wooden and plastic appearances
where the baseline gives both objects a plastic appearance.
The overall method comparison is reported in
\cref{tab:d-compbench-success}.

\begin{figure*}[p]
    \centering
    \includegraphics[
        width=\textwidth,
        height=0.80\textheight,
        keepaspectratio
    ]{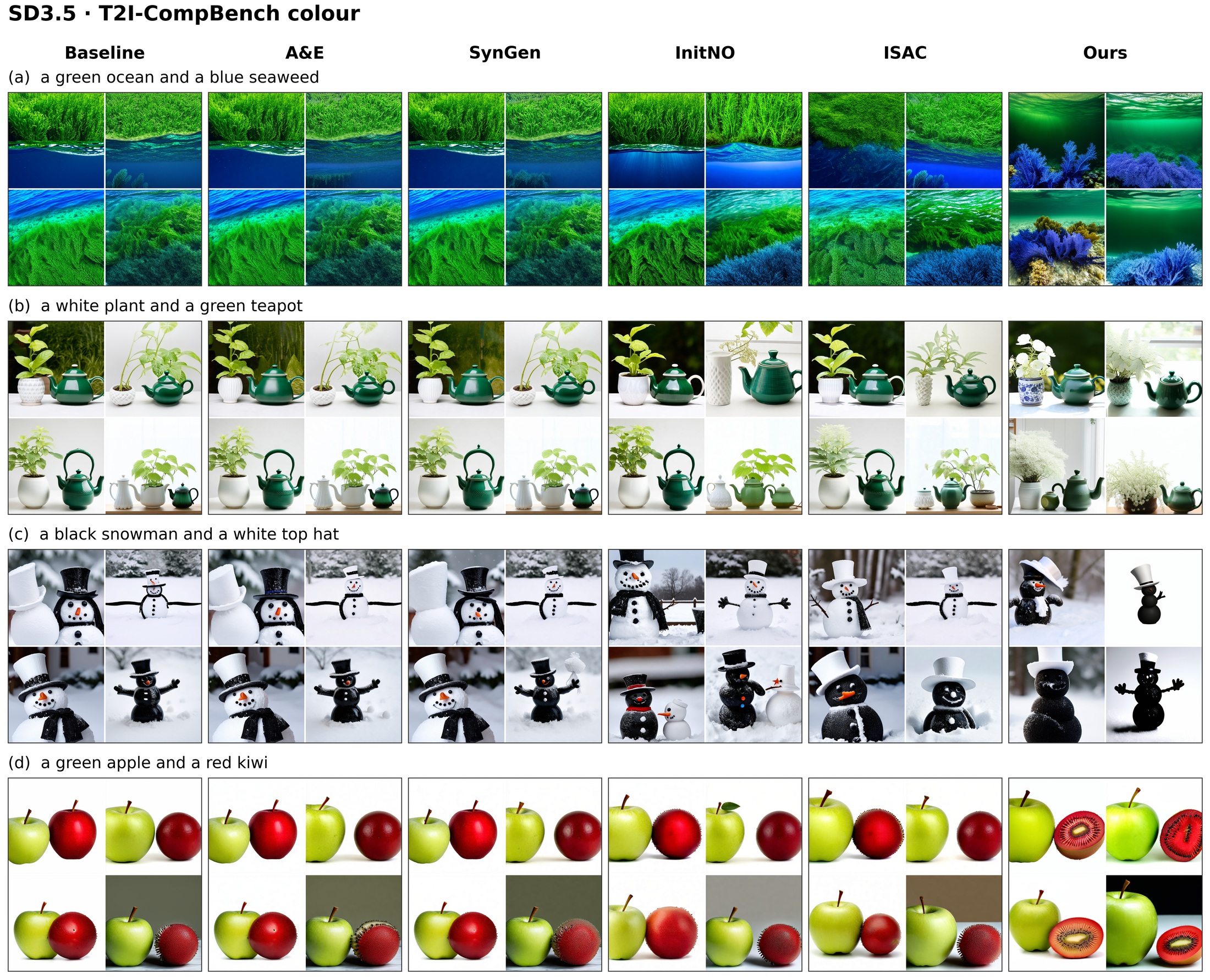}
    \caption{\textbf{SD3.5 T2I-CompBench++ colour examples.}
    Four prompts compare the baseline, A\&E, SynGen, InitNO,
    ISAC, and our selective steering. Each $2\times2$
    grid uses four matched seeds. The examples show changes
    in colour assignment and object appearance under the
    same steering settings used on the controlled benchmark.}
    \label{fig:d-qualitative-sd35-compbench-colour}
\end{figure*}

\begin{figure*}[p]
    \centering
    \includegraphics[
        width=\textwidth,
        height=0.80\textheight,
        keepaspectratio
    ]{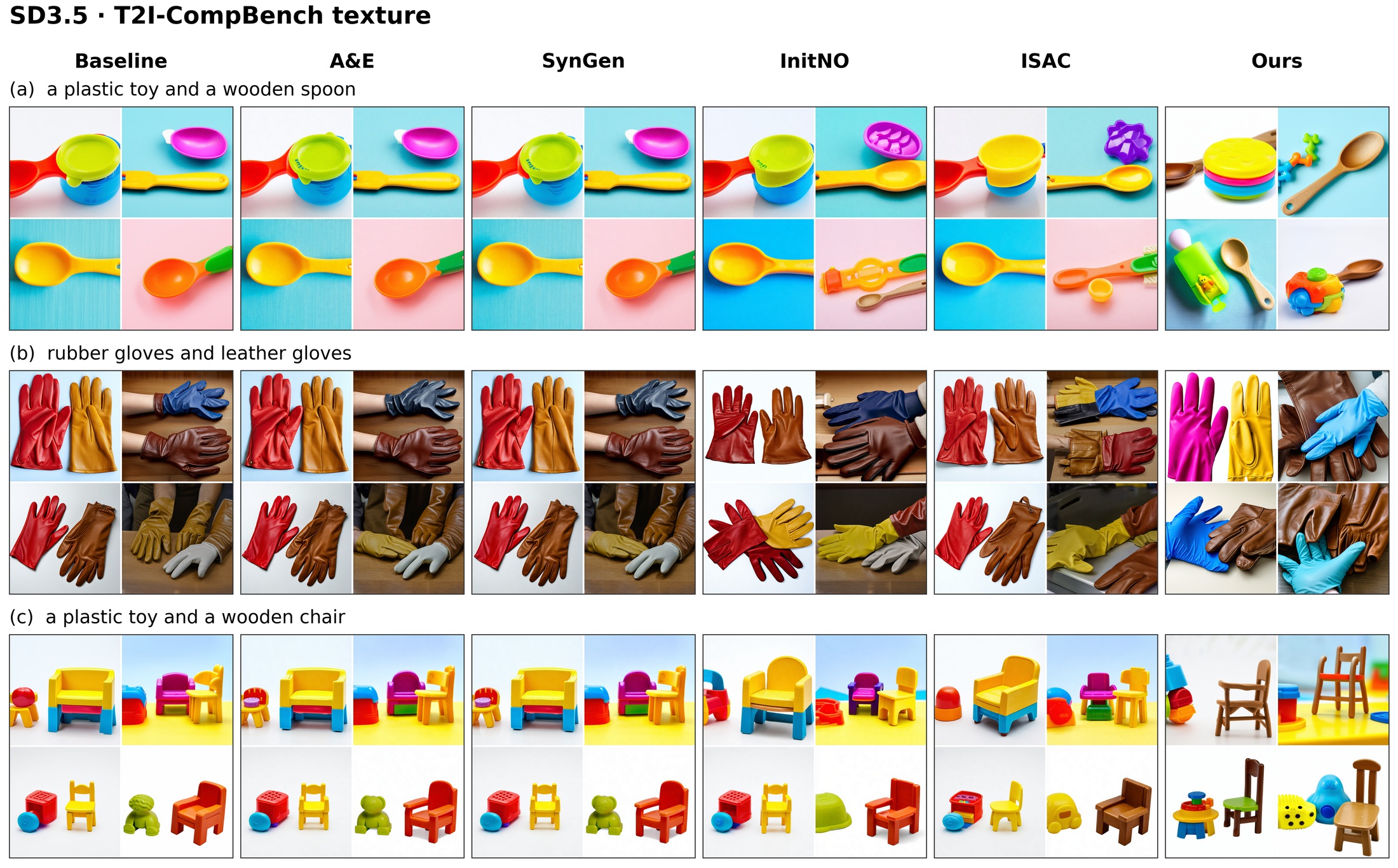}
    \caption{\textbf{SD3.5 T2I-CompBench++ texture examples.}
    Three prompts compare the same six methods, using four
    matched seeds in each $2\times2$ grid. Ours uses
    selective steering. The selected prompts concern
    plastic and wooden objects, and rubber and leather gloves.}
    \label{fig:d-qualitative-sd35-compbench-texture}
\end{figure*}

\vspace{\baselineskip}
\noindent
\textbf{FLUX: T2I-CompBench++ colour and texture.}
\cref{fig:d-qualitative-flux-compbench-colour,fig:d-qualitative-flux-compbench-texture}
show three prompts per attribute, with six matched seeds for
colour and four for texture. Some colour corrections also
substantially change visual style. The texture examples show
plastic utensils alongside metallic jewellery and improved
visibility of requested blankets or desks, although some views
remain tightly cropped. These examples illustrate changes in
binding, object presence, and overall appearance.

\begin{figure*}[p]
    \centering
    \includegraphics[
        width=\textwidth,
        height=0.80\textheight,
        keepaspectratio
    ]{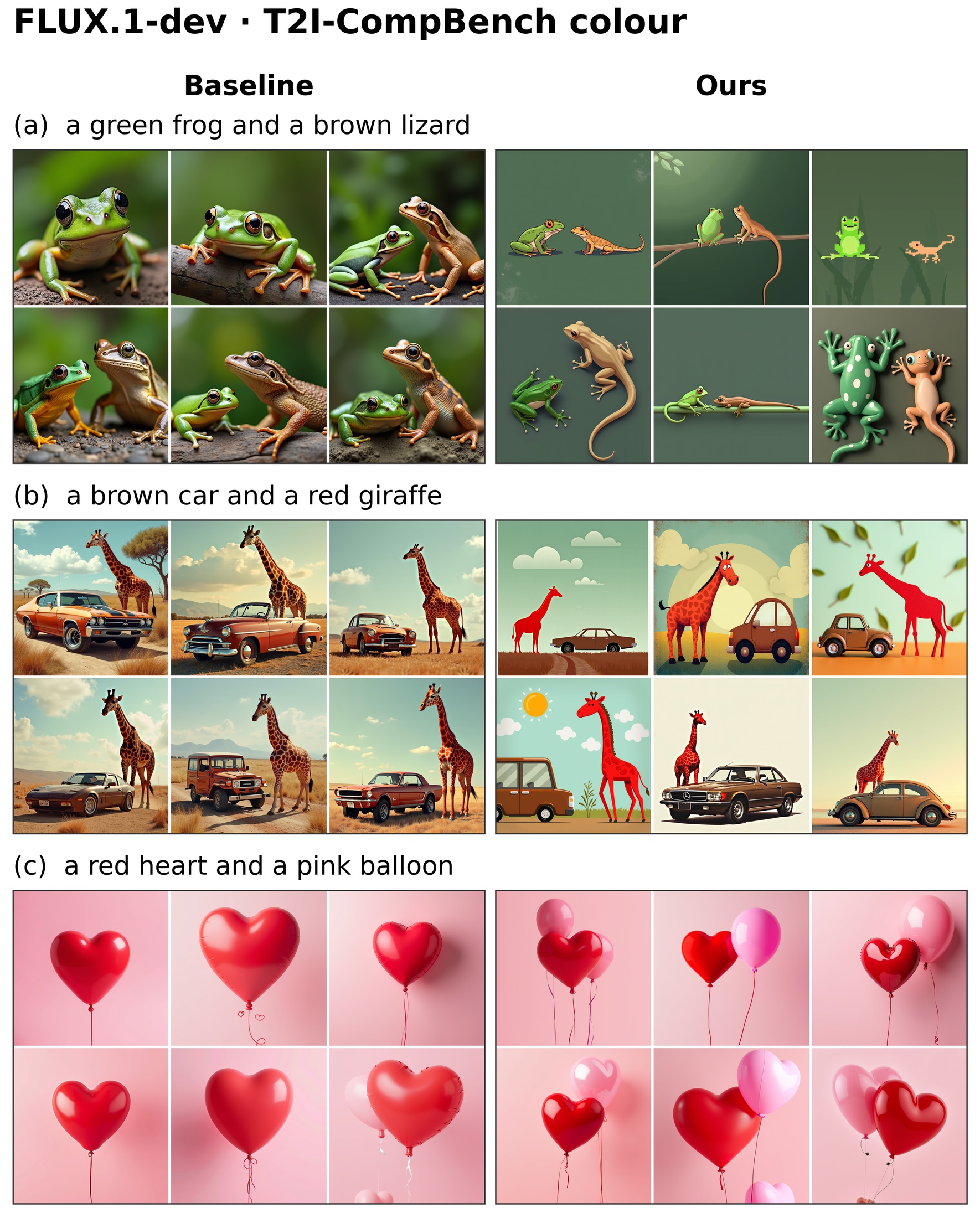}
    \caption{\textbf{FLUX T2I-CompBench++ colour examples.}
    Three prompts compare the baseline with selective
    steering, using six matched seeds in each $2\times3$
    grid. Matching positions identify the same seed.
    The final pair in the heart-and-balloon row is successful
    in both versions.}
    \label{fig:d-qualitative-flux-compbench-colour}
\end{figure*}

\begin{figure*}[p]
    \centering
    \includegraphics[
        width=\textwidth,
        height=0.80\textheight,
        keepaspectratio
    ]{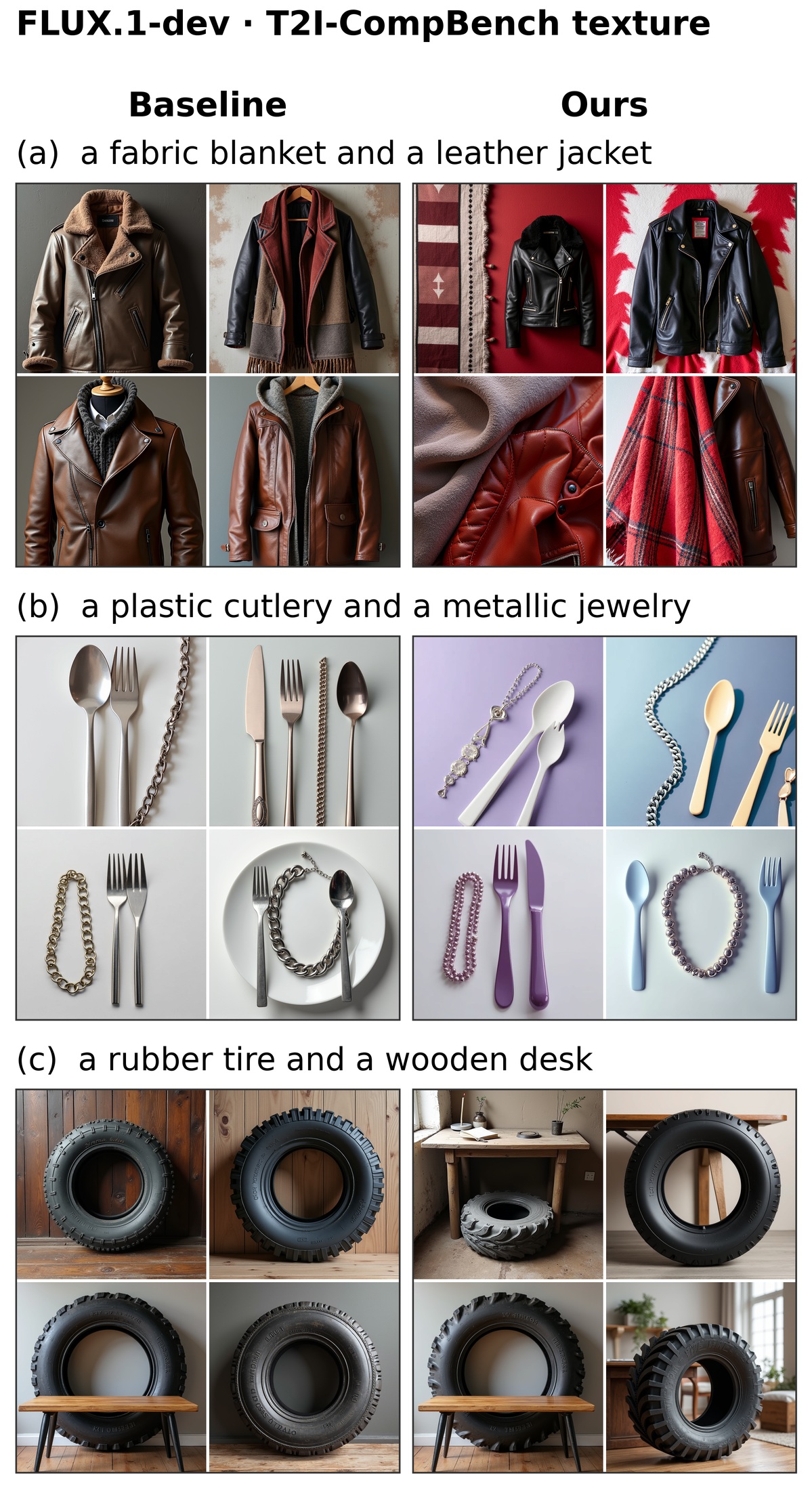}
    \caption{\textbf{FLUX T2I-CompBench++ texture examples.}
    Three prompts compare the baseline with selective
    steering, using four matched seeds in each $2\times2$
    grid. Examples concern a fabric blanket and leather
    jacket, plastic cutlery and metallic jewellery, and a
    rubber tire and wooden desk.}
    \label{fig:d-qualitative-flux-compbench-texture}
\end{figure*}

  \clearpage
  \section{Limitations}
\label{app:limitations}

\vspace{\baselineskip}
\noindent
\textbf{Scope of the evaluated compositions.}
Our controlled benchmark studies two-object compositions with
colour or material attributes, complemented by the colour and
texture sets of T2I-CompBench++. This setting allows us to examine
specific binding errors, but does not establish that the same
measurements and intervention apply to longer descriptions,
larger numbers of objects, spatial relations, or counting.
Our conclusions are also limited to the two evaluated backbones,
SD3.5 Medium and FLUX.1-dev.


\vspace{\baselineskip}
\noindent
\textbf{Incomplete preservation and uneven transfer.}
Steering can correct an incorrect composition while disrupting
another generation that would otherwise succeed. Selective
steering reduces this cost relative to applying the intervention
unconditionally, but does not eliminate it. The strongest gains
occur on controlled colour. Transfer to T2I-CompBench++ is more
limited, and FLUX material and texture success remain below
the baseline under the evaluated settings
(\cref{app:controlled-results,app:compbench-results}).


\vspace{\baselineskip}
\noindent
\textbf{Automatic evaluation and selected examples.}
Full-dataset results rely on automatic visual evaluation.
Judgements can be uncertain when objects are partly visible,
their identity is ambiguous, or material differences are subtle.
Visual inspection of the temporal subsets and qualitative
examples helps check those cases, but does not validate every
label in the complete evaluation. The qualitative figures were
selected to illustrate visible changes; their apparent success
should therefore be interpreted alongside the full-dataset
results.


\fi

\end{document}